%% file: main.tex
\pdfoutput=1
\documentclass{article}

\usepackage{microtype}
\usepackage{graphicx}
\usepackage{subcaption}
\usepackage{booktabs}
\usepackage{float}
\usepackage{xcolor}
\usepackage{hyperref}

\usepackage[preprint]{icml2027}
\hypersetup{pdfsubject={Preprint}}

\usepackage{amsmath}
\usepackage{amssymb}
\usepackage{mathtools}
\usepackage{amsthm}
\usepackage[capitalize,noabbrev]{cleveref}
\crefname{assumption}{Assumption}{Assumptions}

\theoremstyle{plain}
\newtheorem{theorem}{Theorem}
\newtheorem{proposition}{Proposition}
\newtheorem{lemma}{Lemma}
\newtheorem{corollary}{Corollary}
\theoremstyle{definition}
\newtheorem{definition}{Definition}
\newtheorem{assumption}{Assumption}
\theoremstyle{remark}
\newtheorem{remark}{Remark}

\newcommand{\kl}{\mathrm{kl}}
\newcommand{\KL}{\mathrm{KL}}
\newcommand{\klinv}{\underline{\mathrm{kl}}^{-1}}
\newcommand{\klinvup}{\overline{\mathrm{kl}}^{-1}}
\newcommand{\E}{\mathbb{E}}
\newcommand{\Hc}{\mathcal{H}}
\newcommand{\Dc}{\mathcal{D}}
\newcommand{\mutask}{\mu_{\rm task}}
\newcommand{\muenv}{\mu_{\rm env}}
\newcommand{\Dtask}{\Delta_{\rm task}}
\newcommand{\Denv}{\Delta_{\rm env}}
\newcommand{\hp}{\hat p}
\newcommand{\Zb}{\bar Z}
\newcommand{\ind}{\mathbb{1}}

\icmltitlerunning{Certifying Agent-Benchmark Progress}

\begin{document}

\twocolumn[
  \icmltitle{How Much of Agent-Benchmark Progress Is Certifiable?}

  \icmlsetsymbol{equal}{*}
  \begin{icmlauthorlist}
    \icmlauthor{Ayan Chatterjee}{bioclarity,iitbbs}
  \end{icmlauthorlist}
  \icmlaffiliation{bioclarity}{BioClarity AI, Inc., Delaware, USA}
  \icmlaffiliation{iitbbs}{School of Electrical and Computer Sciences, IIT Bhubaneswar, India}
  \icmlcorrespondingauthor{Ayan Chatterjee}{ayanchatterjee@iitbbs.ac.in}
  \icmlkeywords{evaluation, adaptive data analysis, e-values, Occam bounds, LLM agents, SWE-bench}
  \vskip 0.3in
]

\printAffiliationsAndNotice{\raggedright Code and data: \href{https://github.com/ChatterjeeAyan/certifiable-agent-progress}{\nolinkurl{github.com/ChatterjeeAyan/certifiable-agent-progress}}. }

\begin{abstract}
Agent benchmarks are used both to build systems and to report them, so a reported gain is a gain after selection. We charge selection in bits and ask which claims survive. A benchmark score can support two claims: that a system does better on new tasks from the benchmark's own environments, and that it does better in new environments. For the second claim selection costs far more. With $n$ environments and $b$ bits of selection, the smallest gain that can be certified when every environment shows it is exactly $c(2^{(b+\log_2(1/\delta))/n}-1)$, where $c$ is the largest loss an environment may suffer. A product e-value attains this limit, and every valid certifier pays the same $b/n$ term on some instance. On SWE-bench Verified the best score rose by 74.8 points. For new tasks the rise is certified: its sign survives 369 bits of selection with no assumption on task difficulty, 61.9 points survive the 15.0 bits that pay for any comparison among the public submissions, and 35.3 survive 100 bits. Adjacent records are not separated at 15.0 bits. For new repositories, Verified's 12 repositories pay for at most 7.7 bits of selection unless one bounds how much a repository can lose. More environments remove the obstacle. On SWE-bench Multilingual (41 repositories) every model gain of 25 points or more is certified for new repositories (11 of 91 pairs, all against the weakest model). In a pre-registered study on 72 ALFWorld scenes, configurations that gained 22 to 32 points were certified in all six runs and held on sealed scenes. Gains near 10 points were not certified, so the registered target of 7 of 9 runs was missed. In an exploratory analysis, spreading the same 72 tasks over more scenes raises the certified fraction from 0 to about 70\%. We release the accounting tool, code and data \href{https://github.com/ChatterjeeAyan/certifiable-agent-progress}{on GitHub}.
\end{abstract}

\section{Introduction}
\label{sec:intro}

Between October 2023 and December 2025 the best reported resolution rate on SWE-bench Verified, a 500-task subset of SWE-bench \citep{jimenez2024swebench}, rose from 4.4\% to 79.2\%. It did so in 32 record-setting submissions with a median step of 1.7 percentage points. The tasks were public throughout, and prompts, tools, retry policies and base models were kept partly because they scored well on them; automated scaffold search makes this selection explicit \citep{zhang2025darwin,hu2025automated,khattab2023dspy}. A binomial interval is valid for a system fixed in advance, not for one kept \emph{because} it scored well. So how much of the rise can a reader rely on, and as evidence of what?

Two claims need to be kept apart. One is that the new system will solve more new issues \emph{in the benchmark's repositories}. The other is that it will solve more issues \emph{in repositories it has not seen}. SWE-bench Verified has 500 tasks for the first claim but only 12 repositories for the second, and one of them supplies 46\% of the tasks.

We charge selection in bits. A system chosen after looking at the data costs $b$ bits, its description length under a prior fixed beforehand, and a claim about it is \emph{certified} if a test rejects at level $\delta2^{-b}$. Equivalently, its evidence, $\log_2$ of one over the $p$-value, is at least $b+\log_2\frac1\delta$. Two examples: choosing one of 16 listed configurations costs 4 bits, and choosing an ordered pair among Verified's 182 public submissions costs 15.0. For claims about new tasks this is a weighted Bonferroni correction \citep{dwork2015generalization,shafer2021testing,vovk2021evalues}. For claims about new environments it is not innocuous. Selection then enters additively, as the charge times the largest loss an environment may suffer, divided by the number of environments. We prove that no valid certifier avoids this term, that a product e-value attains it exactly for gains shared by all environments, and that any valid certifier behaves as if it had charged some prior. The number of environments, not the number of tasks, then decides what a leaderboard can certify.

\begin{figure*}[t]
\centering
\includegraphics[width=\textwidth]{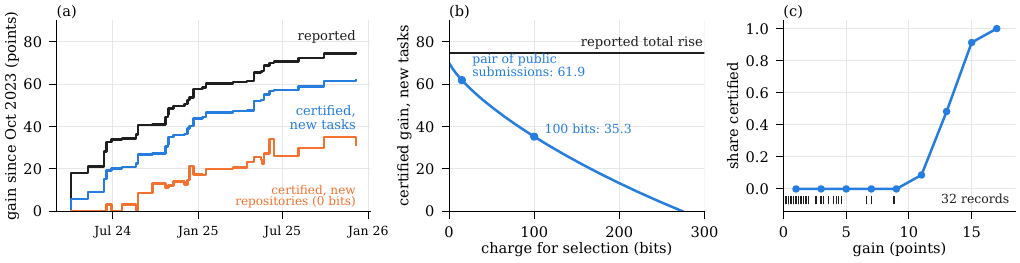}
\caption{SWE-bench Verified. (a)~Gain of each record over the first one (RAG with Claude~2, 4.4\%): reported; certified for new tasks, simultaneously over all ordered pairs of the 182 submissions (15.0 bits); and certified for new repositories with no charge for selection. The last two curves carry different charges: at 8 bits or more the curve for new repositories is zero. (b)~Certified part of the total rise for new tasks, against the charge for selection. (c)~Share of the 528 pairs of records whose gain is certified for new tasks at 15.0 bits, by size of the gain; ticks mark the 32 steps from one record to the next.}
\label{fig:progress}
\end{figure*}

\paragraph{Findings.}
(1)~\emph{For new tasks, the progress on SWE-bench Verified is real and survives very large charges} (\cref{fig:progress}; \cref{sec:retro}). The last record beats the first on 374 tasks and loses on none. Its sign is therefore certified up to 369 bits of selection with no assumption on task difficulty, at least 61.9 of the 74.8 points are certified at 15.0 bits, and 35.3 at 100 bits. The result is the same on single-attempt submissions only. At 15.0 bits records more than 15 points apart are all separated and records less than 11 points apart never are, so the 1.7-point median step is far below what 500 tasks resolve.
(2)~\emph{For new repositories, the number of repositories is the limit} (\cref{sec:limit}). No valid certificate can pay for more than 7.7 bits of selection with 12 repositories unless it assumes a bound on how much a repository can lose. The total rise is certified for new repositories up to 4.7 bits with no assumption, at 8 bits if no repository may lose more than 50 points, and at 15.0 bits if none may lose more than 25. The median record would need about 500 repositories.
(3)~\emph{With enough environments, the same certificates succeed} (\cref{sec:positive}). On SWE-bench Multilingual, with 41 repositories, every model gain of 25 points or more is certified for new repositories after the choice of pair is paid for. On 72 ALFWorld scenes, configurations selected from 16 gained 22 to 32 points and were certified for new scenes in all six runs of two agents (lower bounds 7.6 to 17.3 points), and every one met its bound on 36 sealed scenes. A third agent gained about 10 points and was not certified, so 6 of 9 runs certified against a registered target of 7. In an exploratory analysis that holds the number of tasks at 72 and spreads them over more scenes, the environment-level certified fraction rises from 0 to about 70\% while the task-level fraction stays flat.

\paragraph{Contributions.}
\begin{itemize}
\item \emph{The price of environments.} Every valid certifier pays a term of order $b/n$ on some instance, and every valid certifier is implicitly an Occam certifier with some prior (\cref{thm:anycert,cor:implied}). The smallest gain shared by all environments that $n$ environments certify after $b$ bits is exactly $c(2^{(b+\log_2(1/\delta))/n}-1)$, attained by a product e-value (\cref{thm:sharp}). Gains that vary need about $(b+\log_2\frac1\delta)/\kappa$ environments, with $\kappa$ the information per environment, and the product bet is within $\frac12\log_2n+O(1)$ bits of every valid test (\cref{thm:hetero}).
\item \emph{Paired tests that hold when tasks differ in difficulty} (\cref{prop:heterotask}), including a clean-win rule, $n_{01}=0$ and $n_{10}\ge b+\log_2\frac1\delta$, that needs no assumption at all.
\item \emph{An audit of 271 public SWE-bench submissions} that separates the two claims (\cref{sec:retro}).
\item \emph{Five pre-registered studies} (\cref{sec:positive}). The two later coding studies met their primary endpoints and the re-pricing study confirmed its three registered predictions; the coding pilot and the ALFWorld study (6 of 9 runs, target 7) missed theirs. We also release a tool that computes evidence, charges and the wins needed from per-task outcomes.
\end{itemize}

\section{Setup}
\label{sec:setup}

A \emph{system} $h$ is a fully specified agent: base models, scaffold code, prompts, tools and decoding parameters. A benchmark has $n$ \emph{environments} (repositories, scenes); environment $j$ contributes $m_j\ge1$ tasks, and $N=\sum_jm_j$. Under \emph{Model~C} the pairs $(E_j,m_j)$ are i.i.d.\ from a law $\Dc$, and given them the tasks of environment $j$ are i.i.d.\ from a task distribution $T_{E_j}$. \emph{Model~T}, in which all tasks are i.i.d., is the case $m_j\equiv1$. The score $Y_{ji}(h)\in[0,1]$ is a fixed function of the task and of independent agent randomness. We write $\mu_e(h)$ for the mean score of $h$ in environment $e$, $\hp(h)$ for its pooled mean, $Z_j(h)$ for its mean in environment $j$, and $\Zb(h)=n^{-1}\sum_jZ_j(h)$.

\begin{definition}[Estimands]\label{def:estimands}
\emph{Task-level success} $\mutask(h)=\sum_j \frac{m_j}{N}\mu_{E_j}(h)$ is the success on a fresh task from the benchmark's own environments. \emph{Environment-level success} $\muenv(h)=\E_{(E,m)\sim\Dc}[\mu_E(h)]$ is the success on a fresh task from a freshly drawn environment. Over a baseline $B$, the gains are $\Dtask(h)=\mutask(h)-\mutask(B)$ and $\Denv(h)=\muenv(h)-\muenv(B)$.
\end{definition}

A \emph{certificate} at level $\delta$ for an estimand $\mu$ is a data-dependent pair $(\hat h,L)$ with $\Pr(\mu(\hat h)\ge L)\ge1-\delta$, where $\hat h$ may be chosen with the evaluation data. Selection is paid for through a prior $\pi$ on systems with $\sum_h\pi(h)\le1$; system $h$ costs $b(h)=-\log_2\pi(h)$ bits. A uniform prior over a \emph{menu} of $K$ configurations written down in advance costs $\log_2K$ bits for each. A language model's likelihood of the system's text is also a valid prior (\cref{def:prior}).

\begin{assumption}[Protocol]\label{ass:protocol}
(A1) $\pi$ is fixed independently of the evaluation sample. (A2) Each per-task score is computed by a rule fixed in advance, not as the best of several runs. (A3) $\hat h$ may be any function of all observed scores and of independent randomness.
\end{assumption}

\section{Theory}
\label{sec:theory}

\subsection{Certificates under adaptive selection}
\label{sec:certs}

\begin{theorem}[Task level]\label{thm:task}
Let $\klinv(x,c)=\inf\{q\le x:\kl(x\|q)\le c\}$. Under Model~C and (A1)--(A3), with probability at least $1-\delta$, conditionally on the environments and sizes, simultaneously for all $h$,
\begin{equation}\label{eq:task}
\mutask(h)\ \ge\ \klinv\Big(\hp(h),\ \tfrac{b(h)\ln 2+\ln(1/\delta)}{N}\Big).
\end{equation}
\end{theorem}

\begin{theorem}[Environment level]\label{thm:env}
Under Model~C and (A1)--(A3), with probability at least $1-\delta$, simultaneously for all $h$ and for any dependence of $m_j$ on $E_j$,
\begin{equation}\label{eq:env}
\muenv(h)\ \ge\ \klinv\Big(\Zb(h),\ \tfrac{b(h)\ln 2+\ln(1/\delta)}{n}\Big).
\end{equation}
\end{theorem}

Both are Chernoff--kl bounds at level $\delta\pi(h)$ with a union bound (\cref{app:certs}). What matters is the denominator: the first divides the charge by the number of tasks, the second by the number of environments. With a mean of 0.6, 500 tasks certify 0.546 at $b=0$, and 12 repositories certify 0.263.

Gains are certified with sharper paired tests. Let $n_{10}$ count the tasks that $h$ solves and $B$ does not, and $n_{01}$ the reverse. When tasks are i.i.d., the sign test on these discordant tasks is exact, and McNemar's bound certifies the sign of the gain at its nominal level and the size at no more than 1.5 times that level (\cref{cor:mcnemargain}). Conditionally on the environments, Model~C makes tasks independent but not identically distributed, so validity needs an argument.

\begin{proposition}[Paired tests when tasks differ; \cref{app:heterotask}]\label{prop:heterotask}
Let tasks be independent with arbitrary, task-specific outcome distributions, let $H_0$ be $\Dtask\le0$, and let $\alpha<\frac12$. (i)~The discordant-pair bound, a Clopper--Pearson lower bound on the win rate computed from $n_{10}$ minus an upper bound on the loss rate computed from $n_{01}$, at level $\alpha/2$ each, is valid at level $\alpha$.
(ii)~For every $\lambda\in[0,1]$, $(1+\lambda)^{n_{10}}(1-\lambda)^{n_{01}}$ is an e-value under $H_0$, and so is its mixture $W$ over $\lambda$, which pays at most $\log_2(n_{10}+n_{01}+1)$ bits over the exact sign test. At $\lambda=1$: \emph{clean wins}, $n_{01}=0$ and $n_{10}\ge\log_2(1/\alpha)$, certify a positive gain (\cref{cor:cleanwin}).
(iii)~The exact sign test is valid in four special cases (\cref{prop:t1-special}); in general its size is at most $(N+1)\alpha$.
\end{proposition}
Our SWE-bench results use the discordant-pair bound (i) for the size of a gain and clean wins (ii) for its sign; neither needs an assumption about task difficulty. We conjecture that the sign test is valid in general, on the basis of a numerical search (\cref{app:heterotask}). \cref{tab:which} lists the main tests.

\begin{table}[t]
\centering
\caption{The main tests. ``Nothing'' means valid for any selection rule under Model~C and \cref{ass:protocol}. The sign test and the product bet certify that a gain is positive; the others bound its size.}
\label{tab:which}
\scriptsize\setlength{\tabcolsep}{3.5pt}
\begin{tabular}{@{}lll@{}}
\toprule
Test & claim about & assumes \\
\midrule
discordant-pair bound & new tasks & nothing \\
McNemar's bound & new tasks & i.i.d.\ tasks \\
sign test & new tasks & i.i.d.\ tasks \\
\midrule
product bet & new environments & losses at most $c$ ($c=1$: nothing) \\
betting bound & new environments & nothing \\
$t$-test & new environments & normal means \\
\bottomrule
\end{tabular}
\end{table}

\subsection{The price of environments}
\label{sec:lb}

How much better could another certificate do? Certificates that adapt to the variance have the usual clustered error: their leading term is the standard error with the design effect, inflated by the charge, and on some instances no valid certifier improves on it by more than a constant factor (\cref{thm:twolevel}). At the environment level they pay an additional term of order $b/n$. It is not an artifact of these certificates.

\begin{theorem}[Every certifier pays $b/n$; \cref{app:anycert}]\label{thm:anycert}
Fix $p\in(0,1)$, $\varepsilon\in(0,1-p]$, $r\in(0,p]$ and $k\ge1$. There are an instance $P_0$ of Model~C on which $2^k$ candidates all have $\muenv=p$ and score at least $p-r$ in every environment, and instances $P_1,\dots,P_{2^k}$ on which candidate $\ell$ instead has $\muenv=p+\varepsilon$, such that every certifier that is $\delta$-valid over Model~C and certifies $\muenv>p$ with probability at least $1-\beta$ on average over the $P_\ell$ satisfies
\[
n\log_2\big(1+\tfrac{\varepsilon}{r}\big)\ \ge\ k+\log_2\tfrac1\delta-\log_2\tfrac1{1-\beta-\delta}.
\]
The certifier may be randomized and may use all task-level data.
\end{theorem}

For large $n$ this is $\varepsilon\gtrsim r\,(k\ln2+\ln\frac1\delta)/n$: the charge, times the score an environment can lose, divided by the number of environments. More tasks per environment do not reduce it. The statement is worst-case: a certifier pays the term on some instance, not on every data set. With a uniform prior over the $2^k$ candidates, $k$ is the charge $b$. The proof gives more (\cref{cor:implied}). For any $\delta$-valid certifier, $\hat\pi(\ell)=P_0(\text{it certifies }\ell)/\delta$ sums to at most one over the candidates, and certifying candidate $\ell$ costs $\log_2(1/\hat\pi(\ell))$ bits in the same inequality. A certifier that does not charge for selection still charges implicitly, through a prior it never wrote down. Charging bits is therefore not a modelling choice.

\subsection{What \texorpdfstring{$n$}{n} environments can certify}
\label{sec:limit}

Let $D_j=Z_j(A)-Z_j(B)\in[-1,1]$ be the per-environment differences between two systems.

\begin{theorem}[Smallest certifiable gain; \cref{app:sharp,app:bounded}]\label{thm:sharp}
Suppose that no environment loses more than $c\in(0,1]$, that is $D_j\ge-c$; $c=1$ is no assumption. Let
\begin{equation}\label{eq:epsmin}
\varepsilon_{\min}=c\,\big(2^{(b+\log_2(1/\delta))/n}-1\big).
\end{equation}
(i)~No deterministic certificate that depends on the data through $D$, is valid under this assumption and is charged $b$ bits certifies $\Denv>0$ when every environment shows the same difference $D_j=\varepsilon<\varepsilon_{\min}$. (\cref{thm:B1} extends this to randomized and task-level certificates.)
(ii)~The product bet, which certifies iff $\sum_j\log_2(1+D_j/c)\ge b+\log_2(1/\delta)$, is valid and certifies every constant gain $\varepsilon\ge\varepsilon_{\min}$.
\end{theorem}

\emph{Proof idea.} Suppose that an environment gains $\varepsilon$ with probability $c/(c+\varepsilon)$ and loses $c$ otherwise. The true gain is zero, but with probability $(1+\varepsilon/c)^{-n}$ none of the $n$ sampled environments shows the loss, and the data look like a uniform gain of $\varepsilon$. A certificate charged $b$ bits may be fooled with probability at most $\delta2^{-b}$, so it can accept such data only if $(1+\varepsilon/c)^{-n}\le\delta2^{-b}$. This is $\varepsilon\ge\varepsilon_{\min}$. On a uniform gain of $\varepsilon$ the product bet certifies under exactly this condition. With binary outcomes an environment can show $D_j=\varepsilon$ only if it has enough tasks; the discrete version loses about 2 bits at 42 tasks per environment (\cref{prop:B6}), and the limit at $\varepsilon=c=1$ is exact.

At $n=12$ and $\delta=0.05$, $\varepsilon_{\min}$ is $0.28\,c$ without a charge and $1.04\,c$ at 8 bits. After 8 bits of selection, 12 repositories can therefore certify a uniform gain only if it is as large as the worst loss that the certificate allows for. If the charge grows further, then with $c=1$ no outcome suffices:

\begin{proposition}[Repository-level impossibility; \cref{app:imposs}]\label{prop:imposs}
Let a lower bound $L$ for $\Denv$ be valid over Model~C and satisfy $L(\mathbf1)\ge L(d)$ for all $d$, as the kl, Hoeffding and empirical-Bernstein bounds do. Charged $b$ bits, it can certify an improvement only if $b\le n-\log_2(1/\delta)$.
\end{proposition}

For $n=12$ the limit is 7.68 bits. Choosing one of the 182 directories (7.51 bits) is just inside it, and choosing both systems of a comparison (15.0 bits) is far outside. At 4 bits $\varepsilon_{\min}$ falls to $0.083\,c$ for 72 environments and to $0.024\,c$ for 240.

Real gains vary across environments, and then their whole distribution matters.

\begin{theorem}[Gains that vary; full statement in \cref{thm:B4}]\label{thm:hetero}
Consider an instance of Model~C under which $D_j$ has law $G$, with positive mean and support in a closed subset of $(-1,1]$, and let $\lambda^*$ maximize $\kappa(\lambda)=\E_G\log_2(1+\lambda D)$ over $[0,1]$. Fix the power $1-\beta$. The largest charge $b$ at which some valid test over Model~C certifies $\Denv>0$ exceeds the largest charge at which the product bet with stake $\lambda^*$ does by at most $\frac12\log_2n+O(1)$ bits, and both are $n\,\kappa(\lambda^*)+O(\sqrt n)$.
\end{theorem}

The constant $\kappa(\lambda^*)$ is the information that one environment carries against the null of no gain \citep{honda2010asymptotically}. A certificate needs about $(b+\log_2\frac1\delta)/\kappa(\lambda^*)$ environments, whatever the test. A mixture over stakes does not need to know $\lambda^*$ and loses at most $\frac12\log_2(n+1)+1$ bits. The $\frac12\log_2n$ gap is an upper bound; exact enumeration on six gain laws finds gaps of 0.3 to 3.4 bits (after \cref{thm:B4}), and whether it can be reduced to $O(1)$ is open.

\paragraph{Does a $t$-test avoid this?}\label{sec:ttest} A one-sided $t$-test on $D_1,\dots,D_n$ has no such limit because it assumes that means of $D_j$ are nearly normal. On real Verified differences, centred so that the true gain is zero and resampled over 12 repositories, it certifies a false gain in 8\% of samples instead of 5\% at $b=0$, and in 0.9\% instead of 0.02\% at $b=8$ on average over 1{,}000 pairs (\cref{app:ttest}). The excess comes from pairs with a large loss on one repository, which 12 repositories cannot reveal. On the ALFWorld differences of \cref{sec:a5} its error rate is at or below nominal. We report the $t$-test next to the distribution-free tests, as the answer under an assumption.

\section{How much SWE-bench progress is certified?}
\label{sec:retro}

\paragraph{Data.} We parsed per-instance results from the public SWE-bench experiments repository \citep{swebench2026experiments} as of 2 December 2026: 173 of 182 Verified submissions (7 lack per-instance results, 2 contradict their reported rate), all 84 Lite and all 14 Multilingual submissions (\cref{app:retro}). Submissions are taken as filed: 88 Verified submissions make one attempt per task, 84 make several, and one does not say. A \emph{record} is a submission that resolves more tasks than every earlier one. The first records predate the release of Verified in August 2024 and were evaluated on it afterwards. At the repository level every repository has the same weight, whether it has 1 task (\texttt{flask}) or 231 (\texttt{django}). We use $\delta=0.05$ throughout.

\paragraph{New tasks: cumulative progress.} The last record beats the first on 374 tasks and loses on none. These are 374 clean wins, so the sign of the rise is certified for new tasks up to a charge of 369 bits with no assumption on task difficulty (\cref{prop:heterotask}(ii)). For its size we charge $\log_2(182\cdot181)=15.0$ bits, so that all comparisons between two public submissions hold at once with probability 95\%, however a reader picks the pair. The discordant-pair bound then certifies 61.9 of the 74.8 points. The rise also contains a chain of five steps certified simultaneously, with resolution rates 4.4, 15.8, 32.6, 50.0, 65.8 and 79.2\%. Among the 528 pairs of the 33 records, every gain above 14.6 points is certified and no gain below 11.4 points is (\cref{fig:progress}c). Bonferroni ignores that submissions are correlated; a bootstrap of the largest standardized difference, which assumes i.i.d.\ tasks, certifies 66.1 points and every gain above 9.4. Restricting to the 88 single-attempt submissions, which satisfy (A2) most clearly, changes nothing: the last record is one of them, and the certified 61.9 points are the same.

\paragraph{New tasks: larger charges.} The 15.0 bits cover a reader's choice among the public submissions. They do not cover the variants that developers tried on the same tasks and did not submit, whose number nobody reports, and the public submissions exist partly because they scored well. The certified part of the rise as a function of the charge (\cref{fig:progress}b) is therefore the primary object: 45.0 points at 64 bits and 35.3 at 100, and positive up to 274 bits. A hundred bits pay for a choice among $2^{100}$ systems described beforehand, more than $10^{25}$ private variants for every ordered pair of public submissions. No charge pays for contamination: if a model was trained on the tasks or their solutions, success on them says nothing about new tasks.

\paragraph{New tasks: adjacent records.} At 15.0 bits none of the 32 record steps is certified by the discordant-pair bound. Even if each comparison is treated as the only one ever made ($b=0$), only 3 are, and 1 at 8 bits; McNemar's bound and the sign test, which assume i.i.d.\ tasks, give 8 and 9 at $b=0$. Under these tests one step is certified even at 15.0 bits, SWE-agent over a retrieval baseline with the same model (2 April 2024), and no record after May 2024 passes at 8 bits (\cref{app:signtest}). This agrees with earlier work that finds adjacent entries inseparable \citep{liu2026converged,huang2026rank}, and it is what 500 tasks and steps of 1.7 points must give. Comparisons on a common base model are easier: the better of two scaffolds is certified in 65\% of 205 pairs at $b=0$ and 38\% at 8 bits. Lite, Multilingual, data subsets and leave-one-repository-out audits give the same picture (\cref{tab:swebench-robustness}).

\paragraph{New repositories: the total rise.} From the first record to the last, every one of the 12 repositories improved, by 30 points or more, and the average over repositories rose by 70 points. The product bet has 9.1 bits of evidence. Without any assumption on losses it certifies 31.5 points if selection is not charged, and it certifies the sign up to a charge of 4.7 bits. Beyond that the answer depends on what one is willing to assume. If no repository can lose more than 50 points, the rise is certified at 8 bits, with a gain of at least 8 points; if none can lose more than 25, it is certified at the full 15.0 bits, with at least 5. The $t$-test certifies 19.7 points at 15.0 bits. With the three smallest repositories merged, the first claim barely survives and the second needs a limit of 10 points (\cref{app:retro}). By \cref{thm:hetero}, with the stake fitted to the same data, about 17 repositories that improve like these 12 would certify the rise at 8 bits without any assumption, and about 26 at 15.0.

\paragraph{New repositories: Multilingual.} SWE-bench Multilingual has 300 tasks from 41 repositories. Its 14 submissions run different models in versions of one scaffold, and choosing one of the 182 ordered pairs costs 7.5 bits. At that charge the product bet, with no assumption on losses, certifies a gain for new repositories in 11 of the 91 pairs. These are exactly the pairs whose average gain over repositories is 25 points or more (25 to 33), and all 11 are against the same system, the weakest one (GPT-5 mini). A mixture over stakes, which does not fix the stake in advance, certifies 4. The smallest uniform gain that can be certified at this charge is 22 points with 41 repositories and 98 points with 12 (\cref{eq:epsmin}), so the same gains could not be certified on a benchmark of the size of Verified. No pair among the other 13 systems is certified; the largest of those gains is 16 points (\cref{app:g3}).

\paragraph{New repositories: single records.} None of the distribution-free certificates that we tried succeeds for an adjacent record at any charge, on any split or subset. Gains are small: the largest average gain over repositories is 15.9 points, short of the 28.4 that the product bet needs at $b=0$ even if a gain is uniform (\cref{thm:sharp}). They are also uneven. In 11 of the 32 steps the average over repositories does not rise, so a record by tasks is not always one by repositories. With the observed differences plugged into \cref{thm:hetero}, which is optimistic, the median record needs about 500 repositories at 8 bits. Assumptions do not rescue these claims: assumed loss limits of 5 to 50 points, a $t$-test and a random-effects model certify at most 5 records at $b=0$ and at most one at 8 bits (\cref{app:bounded}). Weighting repositories by their number of tasks would make this worse, since Kish's effective number of repositories on Verified is 3.9 (\cref{app:bounded}). Clustering does not blur the task-level comparison itself, since the design effect of paired differences has median 0.91. It changes what the comparison is evidence of.

\section{Pre-registered studies}
\label{sec:positive}

If the number of environments is the obstacle, the same certificates should succeed on benchmarks that have many. We ran a study in which a configuration is selected from a menu of 16 (4 bits) on the evaluation data and then certified over a fixed default. The protocol was frozen, with hashes, before any outcome on its tasks, and the selected configuration was logged before any sealed environment was run. The registered certificate is the betting lower bound of \citet{waudbysmith2020betting} on $\E D_j$, which is distribution-free and, unlike the product bet, also bounds the size of the gain. \cref{tab:tests} reports every other certificate on the same selections.

\subsection{ALFWorld: 72 scenes}
\label{sec:a5}

ALFWorld \citep{shridhar2021alfworld} is a text-based household benchmark with 108 training scenes. For each of three seeds we split the scenes at random into 72 for search and 36 sealed, with 6 games per scene. The agents are Qwen2.5-7B, 14B and 32B-Instruct \citep{qwen2024qwen25}. The menu has four on/off knobs: two solved demonstrations, a ``Think:'' line, a list of valid commands, and an expert strategy text. The default has all of them off and is weak by design. The demonstrations and the strategy text come from an earlier study of ours on the same scenes, so (A1) holds only approximately for the 7B and 32B runs that selected them; the 14B agent selected neither. The primary endpoint was a positive bound in at least 7 of 9 runs.

\emph{Two of the three agents were certified in every run; the registered endpoint, 7 of 9 runs, was missed by one} (\cref{tab:a5}). All 7B and 14B runs certified, with gains of 22 to 32 points and registered lower bounds of 7.6 to 17.3 points. On the 36 sealed scenes, which no selection had seen, each of these six configurations gained at least its lower bound (20 to 32 points). The 32B agent starts from a 74--78\% default, gained 9 to 13 points, and did not certify under the registered bound. In post hoc analyses on the same selections the product bet certifies two of the 32B runs and the $t$-test all three (\cref{tab:tests}), so at 72 scenes the choice of test decides gains near 10 points. The kl bound of \cref{thm:env} and the empirical-Bernstein bound certify none of the nine runs; at 72 scenes they lie 39 to 55 points below the observed gain, which is why we register betting certificates.

\begin{figure}[t]
\centering
\includegraphics[width=\columnwidth]{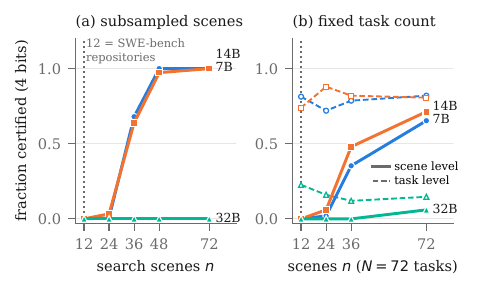}
\caption{ALFWorld, certified fraction at 4 bits when the registered rule is re-applied to random subsets of the search scenes (50 subsets per run, 3 runs per agent). (a)~Registered: $n$ scenes with all their games. (b)~Exploratory: 72 tasks drawn as $n$ scenes with $72/n$ games each; solid, environment-level; dashed, task-level. Dotted: $n=12$, as in SWE-bench Verified.}
\label{fig:a5}
\end{figure}

\emph{The number of scenes is what matters.} On random subsets of 12 scenes the registered rule never certified for any agent, although the 7B and 14B gains on those subsets were about 30 points. \cref{thm:sharp} predicts this, since a uniform gain would have to reach 62 points. With 48 scenes it certified in 97 to 100\% of subsets for these two agents (\cref{fig:a5}a); for the 32B agent the registered prediction of a rising curve fails, because nothing certifies at 72 scenes either. The cleanest test of the thesis is exploratory (\cref{fig:a5}b). Holding the number of tasks at 72 and spreading them over more scenes, with $72/n$ games per scene, raises the environment-level certified fraction from 0 at 12 scenes to about 70\% at 72, while the task-level fraction does not move. The tasks are the same; only the number of environments changes.

\begin{table}[t]
\centering
\caption{ALFWorld: runs (of 3 per agent) in which each environment-level test certifies the selected configuration at 4 bits. Only the betting bound was registered; the other rows were computed on the same selections. Bounds and evidence per run are in \cref{tab:a5tests}.}
\label{tab:tests}
\small\setlength{\tabcolsep}{4pt}
\begin{tabular}{@{}llrrr@{}}
\toprule
Test & assumes & 7B & 14B & 32B \\
\midrule
kl (\cref{thm:env}) & nothing & 0 & 0 & 0 \\
empirical Bernstein & nothing & 0 & 0 & 0 \\
betting (registered) & nothing & 3 & 3 & 0 \\
product bet ($c=1$) & nothing & 3 & 3 & 2 \\
$t$-test & normal means & 3 & 3 & 3 \\
\bottomrule
\end{tabular}
\end{table}

\begin{table}[t]
\centering
\caption{ALFWorld by agent (points; ranges over 3 seeds): success of the default, gain of the selected configuration over 72 scenes, registered environment-level bound and McNemar's task-level bound at 4 bits (certified runs in parentheses), and gain on the 36 sealed scenes.}
\label{tab:a5}
\scriptsize\setlength{\tabcolsep}{3pt}
\begin{tabular}{@{}lrrrrr@{}}
\toprule
Agent & default & gain & new scenes & new tasks & sealed \\
\midrule
7B & 30--33 & 25.2--27.3 & +10.4--12.5 (3) & +13.8--16.3 (3) & 23.6--31.9 \\
14B & 43--49 & 21.9--32.2 & +7.6--17.3 (3) & +11.4--20.7 (3) & 20.1--26.9 \\
32B & 74--78 & 9.5--12.7 & $-$2.4--$-$0.3 (0) & +2.3--4.2 (3) & 0.0--14.4 \\
\bottomrule
\end{tabular}
\end{table}

\subsection{Coding studies and the price of text}
\label{sec:coding}

Two pre-registered studies selected among 16 retry policies for Qwen2.5-Coder agents \citep{hui2024qwen25coder}, on HumanEval+/MBPP+ \citep{liu2023evalplus} and on recent LiveCodeBench problems \citep{jain2024livecodebench}, with task-level endpoints. Both met their primary endpoints: 6 of 6 and 8 of 9 runs certified at 4 bits, and the selected policies met their bounds on sealed tasks in 29 of 30 and 45 of 45 comparisons. The LiveCodeBench result is weaker than 8 of 9 suggests. In 6 of its 9 runs the selected policy keeps the default's program whenever that program passes the examples in the problem statement, so it cannot lose a task that the default solves, and only the size of its gain is informative. The median certified size is 0.8 points, below the registered secondary target of 2, and against a majority vote with as many model calls only 3 of 9 runs certify (\cref{app:v4}). An earlier pilot with agents of 0.5B to 3B parameters missed its endpoint, with 1 of 5 runs certified and 5 required (\cref{app:positive}).

In these studies and on ALFWorld we also priced the selected configurations as text, by their likelihood under a language model (\cref{def:prior}). They then cost 89 to 483 bits instead of 4, and none certified. A third pre-registered study re-priced the HumanEval+/MBPP+ configurations with six pricing models and confirmed all three registered predictions (\cref{app:menuprior}). Describing the menu's knobs in the pricing model's prompt, the primary condition, halves the price to 156--223 bits, and still no run certifies. Listing the 13 menu texts verbatim lowers it to 0.3--10.4 bits, and then all 6 runs certify. A language-model prior is cheap only when the candidate texts themselves are in its context.\label{sec:local}

\section{Recommendations}
\label{sec:recs}

\emph{Benchmark designers} should add environments before tasks, and should say whether a leaderboard claims success on new tasks or in new environments. \cref{eq:epsmin} and \cref{thm:hetero} give the number of environments for a target gain: with no assumption on losses, certifying a uniform 5-point gain after 8 bits of selection takes 176, and an uneven one takes more. They should publish per-task outcomes with environment identifiers and keep a sealed split, which certifies a system without a charge the first time it is used. Holding out half the tasks is the better choice once $b$ exceeds 3 to 6 bits (\cref{prop:holdout}).\label{sec:search}

\emph{Agent developers} should write the menu down before the search, and compare with a baseline that spends as much compute. Wins can then be counted against bits: with no losses to the baseline, $\lceil b+\log_2(1/\delta)\rceil$ wins certify the sign of a task-level gain whatever the tasks' difficulty, so each bit of selection costs one more clean win (\cref{cor:cleanwin,tab:plan}). At 15.0 bits this is 20 wins; bounding the size with the discordant-pair bound takes 36.

\emph{Readers of leaderboards} should treat a new record on SWE-bench Verified as established only against systems at least 11 to 15 points below it. Once the choice of pair is charged, no two records closer than 11 points are separated by the discordant-pair bound, and none closer than 8 by the more powerful tests for i.i.d.\ tasks. They should also ask which claim a leaderboard makes: a record by tasks is not always a record by repositories (11 of 32 steps).

\section{Related work}
\label{sec:related}

\paragraph{Adaptive reuse.}
Answering $k$ adaptively chosen queries needs $\tilde\Omega(\sqrt k)$ samples in the worst case \citep{hardt2014preventing,steinke2015interactive}, which differential-privacy and description-length mechanisms match \citep{dwork2015preserving,dwork2015generalization,dwork2015reusable,bassily2016algorithmic}. The Ladder \citep{blum2015ladder} limits what a leaderboard reveals, and little adaptive overfitting was found on ImageNet and Kaggle \citep{recht2019imagenet,roelofs2019meta,mania2019model}. \citet{bertran2026fits} bound strategies written by LLM agents with Occam and Ladder bounds, \citet{allouah2026reusable} show that richer feedback raises the cost of reuse, and REUSE \citep{sun2026reuse} certifies promotions in self-improvement loops on i.i.d.\ tasks. We add the environment-level estimand and lower bounds that hold for every valid certifier.

\paragraph{Tests for a bounded mean.}
That no useful nonparametric test of a mean exists without bounds goes back to \citet{bahadur1956nonexistence}, and the two-point argument behind \cref{thm:sharp} is classical \citep{romano2000finite}. The product bet is the log-optimal e-value for this null \citep{grunwald2024safe,larsson2025numeraire}, and \citet{clerico2024optimality} characterizes the admissible e-values. The constant in \cref{thm:hetero} is known from bandits with bounded rewards \citep{honda2010asymptotically}. What we add is the price of selection in this setting: the minimum certifiable gain as a function of $n$, $b$ and the allowed loss, and \cref{thm:anycert}, which covers certifiers that see all task-level data. \citet{gan2026certified} prove a related zero-failure limit for judge certificates.

\paragraph{Statistical evaluation of agents.}
\citet{miller2024adding} recommend clustered standard errors and paired tests, \citet{bowyer2025position} warn against CLT intervals at small $n$, and \citet{qiu2026sources} plan budgets with the design effect. Adjacent leaderboard entries on SWE-bench Verified are rarely separable \citep{liu2026converged,huang2026rank,anon2027orderstability}, \citet{xu2026sota} correct the winner's curse, and \citet{tan2026harnesssquare} find no certifiable harness advantage among the top 20. Our results for adjacent records agree with theirs; the certified cumulative gain and the repository-level analysis are new. Gates and audits for self-improving agents \citep{hu2025automated,zhang2025darwin,wu2025sgm,shawn2026pace,sengupta2026sea,ding2026harness,xia2026rrsi,anon2027rethinking,xu2026selection} and compression or PAC-Bayes bounds \citep{dziugaite2017computing,lotfi2022pac,lotfi2024nonvacuous,zhu2026nonvacuous,akinwande2024understanding,madras2025prompts,majumdar2021pac} are discussed in \cref{app:related}. We take the benchmark's labels as given; weak tests and leaked solutions \citep{aleithan2024swebench,wang2026solved,liang2025swebench,yu2026sweabs} bias any certificate built on them.

\section{Limitations}
\label{sec:limits}

Benchmarks are curated, and Models~T and~C idealize them. A negative repository-level result holds for every certificate that is valid over all of Model~C; certificates that assume a loss limit, such as those of \cref{sec:retro}, escape it, and curation can bias a positive result. "New repositories" means new draws from the law that produced the benchmark's repositories. For public submissions we cannot verify (A1)--(A2), and our 15.0 bits count the public submissions and not the private variants behind them; each tenfold increase in the number of systems adds 6.6 bits to the charge for a pair. Contamination is not addressed, at any charge. The cumulative analysis, the loss limits and the comparison of tests were done after the data were known; in the pre-registered studies only the registered certificate is confirmatory. ALFWorld's default is weak by design, its three seeds share the 108 scenes, part of its menu text came from earlier work on the same scenes, and all agents are from the Qwen2.5 family. Our coding studies use task-level endpoints, so no pre-registered study yet certifies a coding gain for new repositories. The lower bounds are worst-case, and \cref{thm:sharp} is exact only for uniform gains.

\section{Conclusion}
A leaderboard score supports two claims, and the number of environments decides the second. For new tasks, the progress on SWE-bench Verified is certified with room to spare: the sign of the 74.8-point rise survives 369 bits of selection with no assumption, and 35 points survive 100 bits, contamination aside. Adjacent records are 1.7 points apart, far below the 11 to 15 points that 500 tasks resolve. For new repositories, 12 cannot pay for more than 7.7 bits of selection without an assumption on losses, and no valid certifier escapes this. The obstacle is the design of the benchmark, not the statistics: with 41 repositories every model gain of 25 points or more is certified, and with 72 scenes every ALFWorld configuration that gained more than 20 points was. Benchmarks that want to support claims about new environments need hundreds of them.

\section*{Impact Statement}
Overstated benchmark progress can misdirect research effort and inform deployment decisions about coding agents. Our certificates make such claims more conservative, and our recommendations ask for more transparency about evaluation practice. A certificate that fails to exclude zero is absence of evidence, not evidence that a system is not better. The retrospective analysis uses only public leaderboard data and names systems as they appear in that record.

\section*{AI Disclosure Statement}
\emph{Tasks.} An AI research assistant was used substantively at every stage. It searched and synthesized the literature and screened recent submissions for overlapping work; formulated the theoretical results, derived their proofs (including those of \cref{prop:imposs,thm:sharp,thm:anycert}) and checked the stated constants numerically; wrote all simulation and analysis code; downloaded and analyzed the public SWE-bench results; designed and ran the first ALFWorld case study (\cref{app:local}), including writing the expert-style reference scaffold; designed, pre-registered and ran the coding pilot, including its amendment and post hoc certificate, the coding studies v3 and v4, the re-pricing study and the ALFWorld menu study (\cref{sec:positive}; \cref{app:v4,app:menuprior,app:a5}); and made the design calculation that led us not to run a repository-level study on SWE-bench Multilingual (\cref{app:g3}). For v4, the re-pricing study and the ALFWorld menu study it prepared the task pools, wrote and froze the pre-registrations, and submitted and monitored all jobs on a GPU cluster (A100, H100 and H200 GPUs; about 13 GPU-hours for v4 and the re-pricing study and about 17 for the ALFWorld study). It recorded the operational deviations and made no other change to the code, data or registered analysis after the freeze; one analysis registered as exploratory was coded after the runs (\cref{app:a5}). It produced all figures and tables, wrote the released accounting tool, and drafted the manuscript, including this statement. Reviews of earlier drafts were simulated by separate AI sessions. The last three rounds led to the present framing and to analyses made after all data were known: the cumulative-progress analysis (\cref{fig:progress}) with its loss limits, larger charges and repository counts (\cref{app:retro}), the repository-level comparisons on SWE-bench Multilingual (\cref{app:g3}), the comparison of tests (\cref{tab:tests}), the error rate of the $t$-test (\cref{app:ttest}), and the version of \cref{thm:sharp} with bounded losses. One of these reviews also supplied the idea that extends the proof of \cref{thm:hetero} from constant scores to arbitrary task outcomes. A further round of two independent simulated reviews, which had not seen earlier reviews, led to the clean-win corollary (\cref{cor:cleanwin}), the single-attempt check of the cumulative result, the main-text statement of \cref{cor:implied}, corrections of several numbers and of the reporting of the re-pricing study, and the present framing of the abstract, introduction and conclusion; the AI assistant then revised the manuscript.

\emph{AI as part of the method.} Language models are also experimental components. Qwen2.5-7B-Instruct proposed the scaffolds of the ALFWorld case study and scored all primary LLM-likelihood priors; six Qwen2.5 models re-priced the v3 configurations; Qwen2.5-Instruct models acted as agents in the ALFWorld menu study and priced its configurations; Qwen2.5-Coder models acted as agents in all coding studies and wrote the pilot's free-text proposals; a hosted LLM wrote v3's free-text proposals, and Qwen2.5-32B-Instruct wrote v4's (\cref{app:local,app:positive,app:positivev3,app:v4,app:menuprior}). No scaffold in any study was written by a human.

\emph{Verification.} Verification was partial. Most reported numbers were produced by code from saved data, but some were copied from intermediate summaries without being recomputed: the mini-SWE-agent board and fixed-seed holdout figures, several coding-pilot details, and the ALFWorld case study's split-kl gains and break-even budget (no per-episode data were stored). For v3, all reported numbers except the hosted-token count were recomputed from its episode-level data and run log in a separate AI review pass. For v4, the re-pricing study and the ALFWorld menu study, all registered numbers come from the frozen analysis scripts run on the saved episode-level data; the hashes of the frozen code and data were re-checked after the runs, and the v4 analysis, re-run on a second machine with different library versions, reproduced every number to within $2\times10^{-16}$. Numbers in the text were checked against the output tables by the AI assistant, not by a human. The tool's tests reproduce the 15 primary coding-study bounds and check the stored SWE-bench counts. The SWE-bench data build and all betting bounds were reproduced by an independent re-implementation that shares no code with the original (\cref{app:retro}). Most proofs were re-derived in separate AI review passes and their constants checked numerically (\cref{app:sims}); a few cited results, such as the universal-mixture regret bound of \citet{cover1996universal}, were quoted and checked numerically but not re-derived. Bibliographic entries were checked against arXiv, OpenAlex, Crossref or OpenReview metadata, and claims about the closest work against the full texts at varying depth. The idea for this work came from the author, who also reviewed the manuscript over multiple rounds of revision.

\bibliography{references}
\bibliographystyle{icml2027}

\newpage
\appendix
\onecolumn
\input{appendix}

\end{document}

%% file: appendix.tex
\newtheorem*{propformal}{Proposition~\ref{prop:imposs} (formal version)}

\section{Guide to the appendix and status of the results}
\label{app:status}

\paragraph{Guide.} The claims of the main text rest on the proofs in \cref{app:certs,app:lb,app:imposs,app:twolevel,app:sharp,app:anycert,app:hetero}, on the SWE-bench details in \cref{app:retro,app:g3,app:practice} and on the study reports in \cref{app:a5,app:positive,app:positivev3,app:v4,app:menuprior}. \cref{app:holdout} supports the advice on sealed splits. \cref{app:search,app:split,app:local} contain further material that no claim of the main text depends on: certification-aware search, a split rule and an earlier ALFWorld case study.

\cref{tab:status} states which results are known and what is new. None of the individual inequalities is deep, and the $\sqrt{k/N}$ rate of the lower bound is classical. The contribution is a certification protocol for adaptively tuned agents with correctly specified clustered estimands; matching two-level upper and lower bounds whose variance factors are the design effect (environment level) and $1-\rho$ (task level); a repository-level impossibility result that a product certificate attains exactly; certification-aware search with an oracle inequality and split dominance; and the retrospective and case-study analyses. The design effect itself is classical survey sampling \citep{cochran1977sampling}, and the transcript code of \cref{thm:bmsel} restates the Ladder argument \citep{blum2015ladder} as an Occam prior.

\begin{table}[H]
\centering
\caption{Status of each result relative to prior work.}
\label{tab:status}
\small
\setlength{\tabcolsep}{4pt}\begin{tabular}{p{3.9cm}p{2.1cm}p{3.9cm}p{5.6cm}}
\toprule
Result & Status & Closest prior work & What is new here \\
\midrule
Task-level Occam certificate (Thm~\ref{thm:task}) & known technique & \citet{blumer1987occam,langford2005tutorial,langford2003microchoice} & Application to agents; protocol assumptions (A1)--(A2); proof under the non-identical clustered model with composition weights. \\
LLM-likelihood prior (Def.~\ref{def:prior}) & known & \citet{akinwande2024understanding,lotfi2024nonvacuous} & Extension from prompts to full scaffolds plus numeric settings; tokenization conservativeness; diff encodings. \\
Environment-level certificate (Thm~\ref{thm:env}, Cor.~\ref{cor:taskweighted}) & new in this form (simple) & clustered standard errors, \citet{miller2024adding} (asymptotic, non-adaptive) & Finite-sample, selection-valid certificate with the environment as unit; explicit target law; unequal sizes; ratio bound for the task-weighted target. \\
Maurer's lemma, non-identical (Lemma~\ref{lem:maurer}) & folklore-level extension & \citet{maurer2004note,hoeffding1956distribution} & Self-contained proof; makes PAC-Bayes valid for $\mutask$ under clustered sampling. \\
Paired certificates (Thm~\ref{thm:paired}, Props.~\ref{prop:cpdisc}--\ref{prop:mcnemar}) & known statistics, new packaging & \citet{mcnemar1947note,clopper1934use,maurer2009empirical} & Selection-valid paired certificates with bit charges at both levels. \\
Needle lower bound (Thm~\ref{thm:lb}, Cors.~\ref{cor:rate}--\ref{cor:bits}) & rate known & $\chi^2$ method \citep{tsybakov2009introduction}; sparse detection \citep{donoho2004higher} & Validity-based formulation; explicit constants; bit-counting form; low-error regime; numerical near-optimality of Occam. \\
Two-level rates (Thm~\ref{thm:twolevel}; Thms~\ref{thm:A1}--\ref{thm:A3}, Cor.~\ref{cor:alloc}) & new (design effect classical) & design effect \citep{cochran1977sampling}; empirical Bernstein \citep{maurer2009empirical}; i.i.d.\ reuse bounds \citep{bertran2026fits,sun2026reuse,allouah2026reusable} & Matching upper and lower bounds under adaptive selection for both estimands; $D_{\rm eff}$ at the environment level and $1-\rho$ at the task level; allocation. The additive $b/n$ term binds every $\delta$-valid certifier, minimax over Model~C (Thm~\ref{thm:A5}). Thm~\ref{thm:A1}(b) is a direct application of Maurer--Pontil. \\
Clustered lower bound at $\rho=1$ (Thm~\ref{thm:lbclust}) & new (simple) & --- & $n$ replaces $N$; special case of Thm~\ref{thm:A2}. \\
Repository-level impossibility (Prop.~\ref{prop:imposs}) & new (simple) & --- & Data-independent limit $b\le n-\log_2(1/\delta)$ for top-monotone certificates. The zero-failure mechanism is shared with \citet{gan2026certified} (judge certificates); new are the bit indexing and its attainment. \\
Sharp repository limit (Thm~\ref{thm:sharp}, Thm~\ref{thm:B1}, Cor.~\ref{cor:signtest}) & new & product/betting e-values \citep{waudbysmith2020betting} & The product certificate attains Prop.~\ref{prop:imposs}; exact constant-gain budget for every certificate measurable in per-repository differences, also when losses are bounded by $c$ (Prop.~\ref{prop:bounded}); mean and sign estimands separate. Heterogeneous gains: near-exact budget via the Kelly projection (Thms~\ref{thm:B4}--\ref{thm:B5}; $O(\log n)$ gap, asymptotic). Binary single-run outcomes: exact at $\varepsilon=1$ (Prop.~\ref{prop:B6}). \\
Any-certifier $b/n$ term (Thm~\ref{thm:anycert}; Thm~\ref{thm:A5}, Cors.~\ref{cor:implied}--\ref{cor:pairsany}) & new & change of measure; Kraft inequality & Every $\delta$-valid certifier of $\muenv$, randomized or not, pays $b/n$, times the downside $r$ of the instance, on some instance of Model~C (minimax, not per observation); the product certificate attains it to within $0.074$ bits. \\
Certification-aware search (Thm~\ref{thm:bmsel}; Thm~\ref{thm:C1}, Cor.~\ref{cor:hier}, Thm~\ref{thm:C3}) & new oracle inequality; validity standard & Occam/SRM \citep{blumer1987occam,langford2005tutorial}; Ladder \citep{blum2015ladder}; \citet{bertran2026fits} & Oracle inequality for the certified value over adaptively generated visited sets; a hierarchical prior that contains the token-budget and Ladder bounds of \citet{bertran2026fits} and gives the LM-likelihood prior they leave open. The transcript code is a unification, not a new mechanism. \\
Split dominance (Prop.~\ref{prop:splitdom}) & new (simple) & \citet{sun2026reuse} (no split analysis) & With the search code in the prior, full-sample certification dominates any split in guarantee; optimal split when one is mandated. \\
Break-even rule (Prop.~\ref{prop:split}) & new (simple) & holdout vs.\ train-set bounds \citep{langford2005tutorial} & Exact closed form; shows that the 9--11-bit figure is specific to PAC-Bayes-kl. \\
Sealed-holdout break-even (Prop.~\ref{prop:holdout}; Thms~\ref{thm:D1}--\ref{thm:D2}, Prop.~\ref{prop:D3}) & new (simple) & \citet{shah2026holdout} (point estimation) & Clean-wins rule; full sample beats a 50/50 holdout iff $b\le5.68$ bits ($p_{01}=0$) or $3.17$ bits (sign test, Gaussian limit, any $N$). \\
Optimism-adjusted rule, hedge (App.~\ref{app:split}) & new (heuristic, simple) & \citet{mania2019model} & Quantifies when full-sample Occam beats a holdout. \\
\bottomrule
\end{tabular}
\end{table}

\section{Setting details}
\label{app:setting}

\paragraph{Notation.} $\kl(q\|p)=q\ln\frac qp+(1-q)\ln\frac{1-q}{1-p}$ with $0\ln0=0$. For $x\in[0,1]$ and $c\ge0$, $\klinv(x,c)=\inf\{q\in[0,x]:\kl(x\|q)\le c\}$ and $\klinvup(x,c)=\sup\{q\in[x,1]:\kl(x\|q)\le c\}$. $\ln$ is natural and $\log_2$ binary; $b(h)=-\log_2\pi(h)$.

\paragraph{Potential outcomes.} For a task $t$ and independent agent randomness $\omega$, $y(h,t,\omega)\in[0,1]$ is the score of $h$ on $t$: binary success, or the average of a pre-fixed number $R$ of runs. For an environment $e$ with task distribution $T_e$, $\mu_e(h)=\E_{t\sim T_e,\omega}[y(h,t,\omega)]$. Under Model~C, $Y_{ji}(h)=y(h,T_{ji},\omega_{ji})$ with $(T_{ji},\omega_{ji})$ i.i.d.\ given $(E_j,m_j)$ and independent across clusters.

\paragraph{Task-weighted environment-level success.} $\mu^w_{\rm env}(h)=\E[m\,\mu_E(h)]/\E[m]$ is the success on a task drawn uniformly from a freshly drawn benchmark of the same design, in the large-$n$ limit. In general $\mutask$, $\muenv$ and $\mu^w_{\rm env}$ differ.

\begin{definition}[LLM-likelihood prior]\label{def:prior}
Before the evaluation data are seen, fix a scoring language model $M$, a meta-prompt $c_0$ and a serialization $s(h)$ of each system as a token sequence ending in an end-of-sequence token. Let $\pi(h)=P_M(s(h)\mid c_0)\,\pi_{\rm num}(\theta_h)$, with $\pi_{\rm num}$ a fixed code for non-textual settings. The \emph{description length} of $h$ is $b(h)=-\log_2\pi(h)$ bits.
\end{definition}

\paragraph{Validity of the LLM-likelihood prior.} An autoregressive model with an end-of-sequence token defines a sub-probability distribution over finite token sequences, so $\sum_sP_M(s\mid c_0)\le1$. If several token sequences detokenize to the same text, using the probability of one canonical tokenization under-counts $\pi(h)$, which is conservative. Hence $\sum_h\pi(h)\le1$. The prior remains valid if log-probabilities are computed with nondeterministic kernels, provided the values are logged once and the randomness is independent of the evaluation sample. Under Model~C and for $\mutask$ only, $\pi$ may depend on environment identities (for example repository names), because \cref{thm:task} is conditional on the environments.

\section{Concentration lemmas}
\label{app:lemmas}

\begin{lemma}[Chernoff--kl for independent, non-identical variables]\label{lem:chernoff}
Let $X_1,\dots,X_N$ be independent with values in $[0,1]$, means $p_i$, and $\bar p=\frac1N\sum_ip_i$. For every $q\in[\bar p,1]$, $\Pr\big(\frac1N\sum_iX_i\ge q\big)\le\exp(-N\kl(q\|\bar p))$.
\end{lemma}
\begin{proof}
For $\lambda\ge0$, convexity of $x\mapsto e^{\lambda x}$ on $[0,1]$ gives $e^{\lambda x}\le1-x+xe^\lambda$, so $\E e^{\lambda X_i}\le1-p_i+p_ie^\lambda$. Since $p\mapsto\ln(1-p+pe^\lambda)$ is concave, Jensen's inequality gives $\sum_i\ln(1-p_i+p_ie^\lambda)\le N\ln(1-\bar p+\bar pe^\lambda)$. By Markov's inequality, $\Pr(\sum_iX_i\ge Nq)\le\exp\{-N[\lambda q-\ln(1-\bar p+\bar pe^\lambda)]\}$. For $q\in[\bar p,1)$ the supremum of the bracket over $\lambda\ge0$ is attained at $\lambda^*=\ln\frac{q(1-\bar p)}{\bar p(1-q)}\ge0$ and equals $\kl(q\|\bar p)$. For $q=1$, letting $\lambda\to\infty$ gives $-\ln\bar p=\kl(1\|\bar p)$.
\end{proof}

\begin{lemma}[Inversion]\label{lem:inversion}
In the setting of \cref{lem:chernoff}, with $\bar X=\frac1N\sum_iX_i$, for every $c\ge0$, $\Pr\big(\klinv(\bar X,c)>\bar p\big)\le e^{-Nc}$.
\end{lemma}
\begin{proof}
If $\klinv(\bar X,c)>\bar p$, then $\bar p<\bar X$ and $\kl(\bar X\|\bar p)>c$, since otherwise $\bar p$ would be feasible. If $\kl(1\|\bar p)\le c$, no such $\bar X\in[0,1]$ exists. Otherwise $q\mapsto\kl(q\|\bar p)$ is continuous and strictly increasing on $[\bar p,1]$, so there is a unique $q_c\in(\bar p,1]$ with $\kl(q_c\|\bar p)=c$, and the event is contained in $\{\bar X>q_c\}$, whose probability is at most $e^{-N\kl(q_c\|\bar p)}=e^{-Nc}$ by \cref{lem:chernoff}.
\end{proof}

\begin{lemma}[Maurer's lemma for independent, non-identical variables]\label{lem:maurer}
Let $X_1,\dots,X_N$ be independent in $[0,1]$ with means $p_i$, $\bar p=\frac1N\sum_ip_i$ and $\bar X=\frac1N\sum_iX_i$. Then
\[
\E\exp\big(N\kl(\bar X\|\bar p)\big)\ \le\ \xi(N):=\sum_{k=0}^N\binom Nk\Big(\frac kN\Big)^k\Big(1-\frac kN\Big)^{N-k}\ \le\ 2\sqrt N.
\]
\end{lemma}
\begin{proof}
(i) \emph{Reduction to Bernoulli variables.} $f(x)=\exp(N\kl(\frac1N\sum_ix_i\|\bar p))$ is convex on $[0,1]^N$, because $\kl(\cdot\|\bar p)$ is convex and $\exp$ is convex and increasing. For a function convex in the coordinate $x_i\in[0,1]$, $f(\dots,x_i,\dots)\le(1-x_i)f(\dots,0,\dots)+x_if(\dots,1,\dots)$. Taking expectations one coordinate at a time, which uses independence, gives $\E f(X)\le\E f(X')$ with independent $X_i'\sim\mathrm{Bernoulli}(p_i)$. This is the argument of \citet[Lemma~3]{maurer2004note}, which is stated there for i.i.d.\ variables.

(ii) \emph{Poisson-binomial to binomial.} Let $S=\sum_iX_i'$ and $g(s)=\exp(N\kl(s/N\|\bar p))$, a convex function on $\{0,\dots,N\}$. Replace $(p_1,p_2)$ by $(\frac{p_1+p_2}2,\frac{p_1+p_2}2)$. The law of $X_1'+X_2'$ on $\{0,1,2\}$ changes by $(+\Delta,-2\Delta,+\Delta)$ with $\Delta=(\frac{p_1-p_2}2)^2\ge0$. Conditioning on $R=\sum_{i\ge3}X_i'$, $\E g(S)$ changes by $\Delta\,\E[g(R)-2g(R+1)+g(R+2)]\ge0$ by convexity, while $\bar p$, and hence $g$, is unchanged. Repeatedly averaging the largest and smallest coordinates drives $(p_i)$ to $(\bar p,\dots,\bar p)$: each averaging reduces $V=\sum_i(p_i-\bar p)^2$ by $(p_{\max}-p_{\min})^2/2\ge V/(2N)$, so $V\to0$ geometrically; each step does not decrease $\E g(S)$, and $\E g(S)$ is continuous in $(p_i)$. Hence $\E g(S)\le\E_{S\sim\mathrm{Bin}(N,\bar p)}g(S)$. This is the convex-order domination of the Poisson-binomial distribution by the binomial \citep{hoeffding1956distribution}; the argument above is self-contained.

(iii) For $S\sim\mathrm{Bin}(N,\bar p)$, $\E g(S)=\sum_k\binom Nk\bar p^k(1-\bar p)^{N-k}\frac{(k/N)^k(1-k/N)^{N-k}}{\bar p^k(1-\bar p)^{N-k}}=\xi(N)$, independent of $\bar p$. \citet{maurer2004note} proves $\xi(N)\le2\sqrt N$ for $N\ge8$. For $1\le N\le199$ we evaluated $\xi(N)$ exactly: $\max_N\xi(N)/(2\sqrt N)=1$, attained only at $N=1$, so the bound holds for all $N\ge1$.
\end{proof}

\section{Certificates: proofs and variants}
\label{app:certs}

\paragraph{Proof of \cref{thm:task}.}
Fix $h$. Conditionally on $(E_j,m_j)_{j\le n}$, the $N$ variables $Y_{ji}(h)$ are independent and $[0,1]$-valued: across clusters by construction, and within a cluster because the pairs $(T_{ji},\omega_{ji})$ are i.i.d.\ and, by (A2), $Y_{ji}(h)$ is a fixed function of them. Since $\E[Y_{ji}(h)\mid E_j]=\mu_{E_j}(h)$, their average mean is $\sum_j\frac{m_j}N\mu_{E_j}(h)=\mutask(h)$. By \cref{lem:inversion} with $c_h=(b(h)\ln2+\ln(1/\delta))/N$, \eqref{eq:task} fails for this $h$ with probability at most $e^{-Nc_h}=\delta2^{-b(h)}=\delta\pi(h)$. By (A1), $\pi$ is fixed given the conditioning variables, so a union bound over the countable $\Hc$ bounds the failure probability by $\delta\sum_h\pi(h)\le\delta$. The event in \eqref{eq:task} holds for all $h$ simultaneously, so it holds for $\hat h$ whatever its dependence on the data (A3). \qed

\paragraph{Proof of \cref{thm:env}.}
Fix $h$. The triples $(E_j,m_j,(T_{ji},\omega_{ji})_{i\le m_j})$ are i.i.d.\ across $j$, so the $Z_j(h)$ are i.i.d.\ in $[0,1]$. By the tower property, $\E Z_j(h)=\E\big[\frac1{m_j}\sum_{i\le m_j}\mu_{E_j}(h)\big]=\E\mu_{E_j}(h)=\muenv(h)$, for any dependence of $m_j$ on $E_j$. \cref{lem:inversion} with $N$ replaced by $n$ and $c=(b(h)\ln2+\ln(1/\delta))/n$ bounds the failure probability for $h$ by $\delta\pi(h)$, and a union bound over $h$ proves \eqref{eq:env}.

\emph{Empirical-Bernstein version.} By \citet[Theorem~4]{maurer2009empirical} applied to the i.i.d.\ variables $1-Z_j(h)\in[0,1]$ at confidence level $\delta\pi(h)$, and a union bound over $h$, with probability at least $1-\delta$, for all $h$,
\begin{equation}\label{eq:eb}
\muenv(h)\ \ge\ \Zb(h)-\sqrt{\frac{2V_n(h)L_h}{n}}-\frac{7L_h}{3(n-1)},\qquad L_h=\ln\frac{2}{\delta\pi(h)},
\end{equation}
where $V_n(h)$ is the unbiased sample variance of $Z_1(h),\dots,Z_n(h)$. \qed

\begin{remark}[What is i.i.d., and the target law]
The unit of independence is the environment; tasks within an environment are not i.i.d.\ draws from the population of environments. $\muenv$ refers to the inclusion law $\Dc$: if repositories enter a benchmark with probability depending on their size or popularity, $\Dc$ is that inclusion law, not a uniform law over repositories. For $\Zb=0.6$ and $\delta=0.05$, an environment-level certificate above $0.5$ requires $b\le1.5$ bits at $n=200$ and is impossible at $n\le148$ even at $b=0$ (at $n=50$, $b=0$ gives $0.428$).
\end{remark}

\begin{corollary}[Task-weighted environment-level success]\label{cor:taskweighted}
Suppose $m_j\le M$ almost surely. Let $A_j(h)=m_jZ_j(h)/M$ and $B_j=m_j/M$, both in $[0,1]$, so that $\mu^w_{\rm env}(h)=\E A(h)/\E B$. Let $L_A(h)=\klinv\big(\bar A(h),\frac{b(h)\ln2+\ln(2/\delta)}n\big)$ and $U_B=\klinvup\big(\bar B,\frac{\ln(2/\delta)}n\big)$. Then with probability at least $1-\delta$, $\mu^w_{\rm env}(h)\ge L_A(h)/U_B$ for all $h$.
\end{corollary}
\begin{proof}
Apply \eqref{eq:env} to $A(h)$ at level $\delta/2$, the upper-tail analogue of \cref{lem:inversion} to $B$ at level $\delta/2$, and a union bound. $B$ does not depend on $h$, so its bound needs no bits.
\end{proof}

\begin{remark}[Forms of the complexity term]\label{rem:forms}
(a) The PAC-Bayes-kl complexity $(b\ln2+\ln(2\sqrt N/\delta))/N$ is also valid (\cref{thm:pacbayes} with a point mass); it is uniformly looser than \eqref{eq:task}, by $\ln(2\sqrt N)$ nats, which is $5.5$ bits at $N=500$. (b) Under Model~T with binary outcomes, exact binomial-tail (Clopper--Pearson) inversion at level $\delta2^{-b(h)}$ is valid by the same union bound \citep{langford2005tutorial}, and is the tightest of the three: at $N=500$, $\hp=0.6$ and $b=64$, the lower bounds are $0.376$ (PAC-Bayes-kl), $0.384$ (Chernoff--kl) and $0.391$ (exact). Under Model~C conditional on environments, the exact inversion is not covered by our proof. \citet[Theorem~4]{hoeffding1956distribution} bounds the Poisson-binomial upper tail by the binomial tail only at counts at least one above the mean, and the inversion can fail outside that range: with $N=500$, one task of mean $0.051$ and all others of mean $0$, the exact bound at level $0.05$ exceeds $\bar p$ with probability $0.051$. In simulation it covered in every setting (\cref{app:sims}).
\end{remark}

\begin{theorem}[PAC-Bayes-kl, both estimands]\label{thm:pacbayes}
Let $(\mu,\hat\mu,n')$ be either $(\mutask,\hp,N)$ under Model~C conditionally on the environments, or $(\muenv,\Zb,n)$. Under (A1)--(A2), with probability at least $1-\delta$, simultaneously for all distributions $Q$ on $\Hc$ (which may depend on the data),
\[
\kl\big(\E_Q\hat\mu\,\big\|\,\E_Q\mu\big)\ \le\ \frac{\KL(Q\|\pi)+\ln(\xi(n')/\delta)}{n'}\ \le\ \frac{\KL(Q\|\pi)+\ln(2\sqrt{n'}/\delta)}{n'}.
\]
For a point mass $Q=\delta_h$, $\KL(Q\|\pi)=b(h)\ln2$.
\end{theorem}
\begin{proof}
By the Donsker--Varadhan variational formula, for any $Q$, $\E_Q[n'\kl(\hat\mu(h)\|\mu(h))]\le\KL(Q\|\pi)+\ln\E_{h\sim\pi}e^{n'\kl(\hat\mu(h)\|\mu(h))}$. Because $\pi$ does not depend on the sample (A1), Fubini's theorem and \cref{lem:maurer} give $\E_{\rm sample}\E_\pi e^{n'\kl}=\E_\pi\E_{\rm sample}e^{n'\kl}\le\xi(n')$. \cref{lem:maurer} applies at the task level because the $Y_{ji}(h)$ are independent given the environments with average mean $\mutask(h)$, and at the environment level because the $Z_j(h)$ are i.i.d. By Markov's inequality, $\E_\pi e^{n'\kl}\le\xi(n')/\delta$ with probability at least $1-\delta$. Joint convexity of $\kl$ gives $\kl(\E_Q\hat\mu\|\E_Q\mu)\le\E_Q\kl(\hat\mu\|\mu)$.
\end{proof}

\begin{theorem}[Paired certificates]\label{thm:paired}
Let $B$ be a baseline, either fixed in advance or selected, in which case it is charged under a prior $\pi_2$ over pairs. Let $b_{AB}(h)=b(h)$ in the first case and $-\log_2\pi_2(h,B)$ in the second. Let $D_{ji}(h)=Y_{ji}(h)-Y_{ji}(B)$, $\bar D(h)$ its pooled mean, and $\bar D^c(h)=\frac1n\sum_j(Z_j(h)-Z_j(B))$. Under (A1)--(A2), with probability at least $1-\delta$, simultaneously for all $h$:
(a) $\Dtask(h)\ge2\klinv\big(\frac{1+\bar D(h)}2,\frac{b_{AB}(h)\ln2+\ln(1/\delta)}N\big)-1$ under Model~C, conditionally on the environments;
(b) $\Denv(h)\ge2\klinv\big(\frac{1+\bar D^c(h)}2,\frac{b_{AB}(h)\ln2+\ln(1/\delta)}n\big)-1$;
(c) the empirical-Bernstein bound \eqref{eq:eb} applied to $(1+D)/2$ and rescaled, which is valid for (b), and for (a) under Model~T.
\end{theorem}
\begin{proof}
$(1+D_{ji})/2\in[0,1]$ is independent across tasks given the environments, and $(1+D^c_j)/2$ is i.i.d.\ across environments, with average mean $(1+\Delta)/2$. Apply \cref{lem:inversion} (or \citet[Theorem~4]{maurer2009empirical}), invert the affine map, and take a union bound with weights $\delta\pi(h)$ or $\delta\pi_2(h,B)$.
\end{proof}

\begin{proposition}[Exact discordant-pair certificate]\label{prop:cpdisc}
Under Model~T with binary outcomes, let $n_{10}$ and $n_{01}$ be the numbers of tasks on which $(A,B)$ score $(1,0)$ and $(0,1)$, with probabilities $p_{10}$ and $p_{01}$, so that $\Dtask=p_{10}-p_{01}$. Let $\mathrm{CP}^{-}(k,N,a)$ and $\mathrm{CP}^{+}(k,N,a)$ be the one-sided Clopper--Pearson lower and upper bounds \citep{clopper1934use} at level $a$. Then $L=\mathrm{CP}^-(n_{10},N,\alpha/2)-\mathrm{CP}^+(n_{01},N,\alpha/2)$ satisfies $\Pr(\Dtask\ge L)\ge1-\alpha$. With $\alpha=\delta\pi(A,B)$ and a union bound, the certificates are simultaneously valid for all pairs.
\end{proposition}
\begin{proof}
Under Model~T, $n_{10}\sim\mathrm{Bin}(N,p_{10})$ and $n_{01}\sim\mathrm{Bin}(N,p_{01})$ marginally. Each one-sided bound fails with probability at most $\alpha/2$; on the complement of both failures, $p_{10}\ge\mathrm{CP}^-$ and $p_{01}\le\mathrm{CP}^+$, hence $\Dtask\ge L$.
\end{proof}

\begin{proposition}[Exact sign certificate, McNemar type]\label{prop:mcnemar}
Under Model~T with binary outcomes, let $n_d(h)$ be the number of discordant tasks between $h$ and $B$, $W(h)$ the number of those on which $h$ wins, and $\theta_L(h)$ the Clopper--Pearson lower bound for $\mathrm{Bin}(n_d,\theta)$ at level $\delta\pi(h)$. Then, for any selection rule $\hat h$, $\Pr\big(\theta_L(\hat h)>1/2\text{ and }\Dtask(\hat h)\le0\big)\le\delta$.
\end{proposition}
\begin{proof}
Conditionally on $n_d(h)$, $W(h)\sim\mathrm{Bin}(n_d(h),\theta_h)$ with $\theta_h=p_{10}/(p_{10}+p_{01})$, and $\Dtask>0$ if and only if $\theta_h>1/2$ \citep{mcnemar1947note}. Coverage holds conditionally on every value of $n_d$, hence unconditionally; a union bound with weights $\delta\pi(h)$ completes the proof.
\end{proof}

\begin{corollary}[McNemar gain bound]\label{cor:mcnemargain}
Under Model~T, let $a=\delta\pi(h)$, let $\theta_L$ be the Clopper--Pearson lower bound for $\theta_h$ at level $a/2$ given $n_d$, and let $\ell,u$ be the one-sided Clopper--Pearson lower and upper bounds for $p_d=p_{10}+p_{01}$ from $n_d\sim\mathrm{Bin}(N,p_d)$, each at level $a/2$. Put $L=\ell(2\theta_L-1)$ if $\theta_L>\tfrac12$, $L=u(2\theta_L-1)$ otherwise ($L=-u$ if $n_d=0$). (i)~$L>0$ if and only if $\theta_L>\tfrac12$, so the sign claim $\{L(\hat h)>0\}$ is the certificate of \cref{prop:mcnemar} at level $\delta/2$. (ii)~$\Pr\big(\Dtask(\hat h)<L(\hat h)\big)\le3\delta/2$ for any selection rule: a certified size at budget $b$ is valid at budget $b+\log_2\tfrac32=b+0.58$.
\end{corollary}
\begin{proof}
(i)~$\ell>0$ when $n_d>0$, and $L\le0$ when $\theta_L\le\frac12$. (ii)~Fix $h$. Since $\Dtask=p_d(2\theta_h-1)$, on $\{\theta_h\ge\theta_L\}\cap\{\ell\le p_d\le u\}$ we have $\Dtask\ge p_d(2\theta_L-1)$, which is at least $\ell(2\theta_L-1)$ when $2\theta_L-1>0$ and at least $u(2\theta_L-1)$ otherwise. The complement has probability at most $a/2+a/2+a/2$; the union over $h$ with weights $\pi(h)$ gives $3\delta/2$.
\end{proof}
Sign claims in the paper (the primary endpoints and all certified counts) use (i). Certified sizes (the bounds in \cref{tab:codingmain} and the coding appendices) are computed at the stated budget and are valid at that budget plus 0.58 bits by (ii).

\subsection{Exact paired tests under heterogeneous tasks}\label{app:heterotask}

Conditionally on the environments, Model~C makes the tasks independent but not identically distributed, so the exactness of the paired tests used in \cref{sec:retro,sec:positive}, which holds under Model~T, needs a separate argument. This subsection collects what we can prove. \cref{prop:heterotask} in the main text summarizes it.

\paragraph{Setting.}
There are $N$ independent tasks. Task $i$ has outcome $X_i\in\{+1,0,-1\}$ with
$\Pr(X_i=+1)=p_i$, $\Pr(X_i=-1)=q_i$ and $p_i+q_i\le 1$. The pairs
$(p_i,q_i)$ may differ arbitrarily across tasks, which covers Model~C. Let
$n_\pm=\#\{i:X_i=\pm1\}$, $D=n_++n_-$, $\bar p=N^{-1}\sum_ip_i$,
$\bar q=N^{-1}\sum_iq_i$ and $\Delta=\bar p-\bar q$; the null is
$H_0:\Delta\le0$. $\mathrm{PB}(\theta_1,\dots,\theta_n)$ denotes the law of a sum
of independent Bernoulli$(\theta_i)$ variables. For $a\in(0,1)$ the
Clopper--Pearson bounds \citep{clopper1934use} with $N$ trials are as follows:
$\mathrm{LCB}_a(0)=0$, and for $x\ge1$, $\mathrm{LCB}_a(x)$ is the root of
$\Pr(\mathrm{Bin}(N,\theta)\ge x)=a$; $\mathrm{UCB}_a(N)=1$, and for $x<N$,
$\mathrm{UCB}_a(x)$ is the root of $\Pr(\mathrm{Bin}(N,\theta)\le x)=a$. Thus
$\mathrm{UCB}_a(x)=1-\mathrm{LCB}_a(N-x)$. We write
$\ell_1=\mathrm{LCB}_a(1)=1-(1-a)^{1/N}$.

\subsubsection{Two facts about Poisson-binomial tails}

\begin{proposition}[Extremal structure; cf.\ \citealp{hoeffding1956distribution}]
\label{prop:hoeff-structure}
Let $g:\{0,\dots,n\}\to\mathbb R$, $\mu\in[0,n]$ and
$\mathcal P_\mu=\{\theta\in[0,1]^n:\sum_i\theta_i=\mu\}$, and let
$S_\theta\sim\mathrm{PB}(\theta)$. The maximum of $\mathbb E\,g(S_\theta)$ over
$\mathcal P_\mu$ is attained. Every maximiser that minimises $\sum_i\theta_i^2$
among all maximisers has all of its coordinates in $(0,1)$ equal.
\end{proposition}

\begin{proof}
$\mathbb E\,g(S_\theta)$ is a polynomial in $\theta$ and $\mathcal P_\mu$ is
compact, so the set $\mathcal M$ of maximisers is non-empty and compact, and
$\sum_i\theta_i^2$ attains its minimum on $\mathcal M$ at some $\theta^*$. Fix
$i\neq j$ and put $\sigma=\theta_i+\theta_j$, $\pi=\theta_i\theta_j$,
$S'=S_\theta-\xi_i-\xi_j$ and $G_r=\mathbb E\,g(S'+r)$. Since
$\xi_i+\xi_j$ equals $2,1,0$ with probabilities $\pi$, $\sigma-2\pi$ and
$1-\sigma+\pi$,
\begin{equation}\label{eq:pair}
\mathbb E\,g(S_\theta)=(1-\sigma)G_0+\sigma G_1+\pi\,\Gamma_{ij},
\qquad \Gamma_{ij}=G_2-2G_1+G_0 .
\end{equation}
Moving $(\theta_i,\theta_j)$ along $\theta_i+\theta_j=\sigma$ changes only
$\pi$. Suppose $\theta^*_i\neq\theta^*_j$ both lie in $(0,1)$. Feasible moves in
both directions then raise or lower $\pi$ strictly, so maximality forces
$\Gamma_{ij}=0$. Replacing both coordinates by $\sigma/2$ therefore keeps the
point in $\mathcal M$ and lowers $\sum\theta^2$ by $(\theta_i-\theta_j)^2/2>0$,
a contradiction.
\end{proof}

\begin{proposition}[One-sided tail domination; cf.\ \citealp{hoeffding1956distribution}]
\label{prop:hoeff-tail}
Let $S\sim\mathrm{PB}(\theta_1,\dots,\theta_n)$ with $\sum_i\theta_i=\mu$. If $c$
is an integer with $c\ge\mu+1$, then
$\Pr(S\ge c)\le\Pr(\mathrm{Bin}(n,\mu/n)\ge c)$. If $c\le\mu-1$, then
$\Pr(S\le c)\le\Pr(\mathrm{Bin}(n,\mu/n)\le c)$.
\end{proposition}

\begin{proof}
Let $g=\mathbf 1\{\cdot\ge c\}$ and take $\theta^*$ as in
Proposition~\ref{prop:hoeff-structure}. It has $s$ coordinates equal to $1$,
$r$ equal to $0$ and $m$ equal to some $t\in(0,1)$, with $\mu=s+mt$. If
$r=s=0$, then $\theta^*=(\mu/n)\mathbf 1$ is a maximiser and we are done. If
$m=0$ and $rs=0$, then $\mu\in\{0,n\}$ and both sides vanish. Otherwise pick a
pair $(i,j)$ of one of three kinds: (i)~$(\theta_i,\theta_j)=(0,t)$;
(ii)~$(1,t)$; (iii)~$(0,1)$ when $m=0$. For this $g$,
$g(x+2)-2g(x+1)+g(x)=\mathbf 1\{x=c-2\}-\mathbf 1\{x=c-1\}$, so
$\Gamma_{ij}=\Pr(S'=c-2)-\Pr(S'=c-1)$. We claim $\Gamma_{ij}\ge0$. Given the
claim, \eqref{eq:pair} shows that replacing $(\theta_i,\theta_j)$ by
$(\sigma/2,\sigma/2)$ does not lower the value, while it lowers $\sum\theta^2$.
This contradicts the choice of $\theta^*$, so $r=s=0$.

To prove the claim, write $S'=s'+\mathrm{Bin}(m',t)$ with
$(s',m')=(s,m-1),(s-1,m-1),(s-1,m)$ in cases (i)--(iii). If $m=0$ in case
(iii), then $S'=s-1<c-1$ and $\Pr(S'=c-1)=0$. If $c-1>s'+m'$, then
$\Pr(S'=c-1)=0$. The case $c-1\le s'$ cannot occur: $c-1\ge\mu\ge s\ge s'$
would force $s'=s=\mu$ and $mt=0$, which none of (i)--(iii) allows. In the
remaining case $s'\le c-2<s'+m'$, and with $j=c-2-s'$,
\[
\frac{\Pr(S'=c-1)}{\Pr(S'=c-2)}=\frac{(m'-j)t}{(j+1)(1-t)}\le1
\iff (m'+1)t\le c-1-s'.
\]
This reads $\mu\le c-1$, $\mu\le c$ and $\mu+t\le c$ in cases (i), (ii) and
(iii), and all three hold because $c\ge\mu+1$. The lower-tail statement follows
by applying the upper-tail one to $n-S\sim\mathrm{PB}(1-\theta_1,\dots,1-\theta_n)$.
\end{proof}

We also use the following bound of \citet{doerr2018elementary}: for integers
$1\le m\le n-1$,
\begin{equation}\label{eq:doerr}
\Pr\bigl(\mathrm{Bin}(n,m/n)>m\bigr)\ge\tfrac14 .
\end{equation}

\subsubsection{The Clopper--Pearson discordant-pair bound}

\begin{proposition}[One-sided Clopper--Pearson bound for a Poisson-binomial mean]
\label{prop:cp-onesided}
Let $a\in(0,1/4]$ and $S\sim\mathrm{PB}(\theta_1,\dots,\theta_N)$ with mean
$\bar p=N^{-1}\sum_i\theta_i$.
\begin{enumerate}
\item If $\bar p\ge\ell_1$, then $\Pr(\mathrm{LCB}_a(S)>\bar p)<a$.
\item If $\bar p<\ell_1$, then $\{\mathrm{LCB}_a(S)>\bar p\}=\{S\ge1\}$ and
  $\Pr(\mathrm{LCB}_a(S)>\bar p)\le N\bar p$.
\item $\sup_{\theta\in[0,1]^N}\Pr(\mathrm{LCB}_a(S)>\bar p)=N\bigl(1-(1-a)^{1/N}\bigr)$.
  For $N\ge2$ this value lies strictly between $a$ and $-\ln(1-a)$.
\end{enumerate}
The mirror statements hold for $\mathrm{UCB}_a$, with $\bar p$ replaced by
$1-\bar p$.
\end{proposition}

\begin{proof}
For $1\le x\le N$ the map $\theta\mapsto\Pr(\mathrm{Bin}(N,\theta)\ge x)$ is
continuous and strictly increasing. Hence
$\mathrm{LCB}_a(x)>\bar p$ if and only if $\Pr(\mathrm{Bin}(N,\bar p)\ge x)<a$.
Let $c$ be the least $x\in\{1,\dots,N\}$ with this property ($c=N+1$ if there is
none). Then $\{\mathrm{LCB}_a(S)>\bar p\}=\{S\ge c\}$.

For part 1, $\bar p\ge\ell_1$ means $\Pr(\mathrm{Bin}(N,\bar p)\ge1)\ge a$, so
$c\ge2$. Suppose $c\le N$ and $c<N\bar p+1$. Then $1\le c-1\le N-1$ and
$(c-1)/N<\bar p$, so by monotonicity and \eqref{eq:doerr},
$\Pr(\mathrm{Bin}(N,\bar p)\ge c)\ge\Pr(\mathrm{Bin}(N,\frac{c-1}N)>c-1)\ge\frac14\ge a$,
contradicting the choice of $c$. So $c\ge N\bar p+1$, and
Proposition~\ref{prop:hoeff-tail} gives
$\Pr(S\ge c)\le\Pr(\mathrm{Bin}(N,\bar p)\ge c)<a$.

For part 2, $\bar p<\ell_1$ is equivalent to $c=1$, and
$\Pr(S\ge1)=1-\prod_i(1-\theta_i)\le\sum_i\theta_i$.

For part 3, Bernoulli's inequality gives $N\ell_1\ge a$, strictly if $N\ge2$, so
parts 1--2 give $\sup\le N\ell_1$. The point
$\theta=(N\bar p,0,\dots,0)$ is admissible because
$N\ell_1\le-\ln(1-a)<1$, and $\Pr(S\ge1)=N\bar p\to N\ell_1$ as
$\bar p\uparrow\ell_1$. The bound $N\ell_1\le-\ln(1-a)$ follows from
$1-e^{-y}\le y$. The mirror statements follow from
$\mathrm{UCB}_a(x)=1-\mathrm{LCB}_a(N-x)$ applied to
$N-S\sim\mathrm{PB}(1-\theta_i)$.
\end{proof}

Part~3 shows that a single Clopper--Pearson bound on the mean of
non-identical Bernoulli variables is \emph{not} valid at its nominal level. The
excess factor is at most $-\ln(1-a)/a\le1+a/(2(1-a))$, and it arises only when
the expected count is below $-\ln(1-a)$. The union of the two bounds in the
discordant-pair bound is nevertheless valid.

\begin{proposition}[Validity of the discordant-pair bound under heterogeneity]
\label{prop:t3}
Let $\alpha\in(0,1/2]$, $a=\alpha/2$ and
$L=\mathrm{LCB}_a(n_+)-\mathrm{UCB}_a(n_-)$. For all $N$ and all independent
tasks with arbitrary $(p_i,q_i)$, $\Pr(L>\Delta)\le\alpha$.
\end{proposition}

\begin{proof}
Note that $n_+\sim\mathrm{PB}(p_1,\dots,p_N)$ has mean $\bar p$ and
$N-n_-\sim\mathrm{PB}(1-q_1,\dots,1-q_N)$ has mean $1-\bar q$. Let
$E=\{L>\Delta\}$, $A=\{\mathrm{LCB}_a(n_+)>\bar p\}$ and
$B=\{\mathrm{UCB}_a(n_-)<\bar q\}$. Then $E\subseteq A\cup B$. By the proof of
Proposition~\ref{prop:cp-onesided}, $A=\{n_+\ge c\}$ and $B=\{n_-\le d-1\}$ for
some integers $c\ge1$ and $0\le d\le N$. Recall $N\ell_1\le-\ln(1-a)\le2a$.

\emph{Case $1-\bar q<\ell_1$.} By the mirror of part 2,
$B=\{n_-\le N-1\}$. Since $A\subseteq\{n_+\ge1\}\subseteq B$,
$\Pr(E)\le\Pr(B)\le N(1-\bar q)<N\ell_1\le2a$.

\emph{Case $1-\bar q\ge\ell_1$ and $\bar p<\ell_1$.} Here $\Pr(B)<a$ and
$A=\{n_+\ge1\}$. Let $n_-^{(i)}=\sum_{j\ne i}\mathbf 1\{X_j=-1\}$. On
$\{X_i=+1\}$ we have $n_-=n_-^{(i)}$, and $n_-^{(i)}$ is independent of $X_i$;
moreover $n_-^{(i)}\le n_-$. Hence
\[
\Pr(A\setminus B)\le\sum_i\Pr(X_i=+1,\,n_-^{(i)}\ge d)
=\sum_ip_i\Pr(n_-^{(i)}\ge d)\le N\bar p\,\bigl(1-\Pr(B)\bigr).
\]
Since $0\le N\bar p<1$,
\[
\Pr(E)\le\Pr(B)+N\bar p(1-\Pr(B))\le a+(1-a)N\bar p<a+(1-a)N\ell_1\le2a .
\]
The last step uses $N\ell_1\le-\ln(1-a)$ and $-(1-a)\ln(1-a)\le a$.

\emph{Case $1-\bar q\ge\ell_1$ and $\bar p\ge\ell_1$.} By part 1 and its mirror,
$\Pr(E)\le\Pr(A)+\Pr(B)<2a$.
\end{proof}

\subsubsection{The exact sign test}

Let $\phi(u,v)=\mathbf 1\{\Pr(\mathrm{Bin}(u+v,\frac12)\ge u)\le\alpha\}$ be the
rejection indicator of the one-sided sign test (exact conditional McNemar test).
Let $c_k$ be the least $x$ with $\Pr(\mathrm{Bin}(k,\frac12)\ge x)\le\alpha$,
put $\beta_k=\Pr(\mathrm{Bin}(k,\frac12)\ge c_k)$, and set
$\alpha^*_N=\max_{1\le k\le N}\beta_k\le\alpha$. Assume $\alpha<1/2$
throughout.

\begin{proposition}[Reduction to a finite-dimensional family]
\label{prop:t1-reduction}
\begin{enumerate}
\item (Monotonicity) $\phi(u+1,v)\ge\phi(u,v)\ge\phi(u,v+1)$ and
  $\phi(u+1,v+1)\le\phi(u,v)$.
\item $\sup_{H_0}\Pr(\text{reject})$ equals the maximum of
  $\mathbb E\,\phi(n_+,n_-)$ over the following family $\mathcal F_N$:
  $n_A$ tasks with $(p,q)=(\theta,1-\theta)$; $n_B$ tasks with $(a,0)$; $n_C$
  tasks with $(0,b)$; $d_+$ tasks with $(1,0)$; $d_-$ tasks with $(0,1)$; and
  the remaining tasks with $(0,0)$. Here
  $n_A+n_B+n_C+d_++d_-\le N$, $\min(d_+,d_-)=0$, $\theta,a,b\in[0,1]$ and
  $n_A(2\theta-1)+n_Ba+d_+=n_Cb+d_-$.
\end{enumerate}
\end{proposition}

\begin{proof}
\emph{Part 1.} Let $k=u+v$ and let $\xi\sim\mathrm{Bernoulli}(\frac12)$ and
$Y\sim\mathrm{Bin}(2,\frac12)$ be independent of everything else. Then
$\Pr(\mathrm{Bin}(k)+\xi\ge u+1)\le\Pr(\mathrm{Bin}(k)\ge u)\le\Pr(\mathrm{Bin}(k)+\xi\ge u)$,
which gives the first two inequalities. For the third,
\[
\Pr(\mathrm{Bin}(k)+Y\ge u+1)=\Pr(\mathrm{Bin}(k)\ge u)
+\tfrac14\bigl[\Pr(\mathrm{Bin}(k)=u-1)-\Pr(\mathrm{Bin}(k)=u)\bigr].
\]
If $\phi(u+1,v+1)=1$, the left side is at most $\alpha<\frac12$. This forces
$u+1>(k+2)/2$, i.e.\ $u\ge(k+1)/2$, and then the bracket is non-negative, so
$\phi(u,v)=1$.

\emph{Part 2.} Suppose $\sum p_i<\sum q_i$. Turning each $-1$ into $0$
independently with probability $1-\sum p_i/\sum q_i$ yields a configuration
with $\sum p_i=\sum q_i$. It does not decrease $\phi$ (part 1), so we may
restrict to the boundary $H_0^{=}=\{\sum p_i=\sum q_i\}$, which is compact.

Let a maximiser be given. Fix all tasks but $i$ together with $p_i-q_i$. The
feasible $(p_i,q_i)$ then form a segment on which $\mathbb E\,\phi$ is affine,
so we may move $(p_i,q_i)$ to an endpoint. Every endpoint has $p_i+q_i=1$,
$q_i=0$ or $p_i=0$. Within each of these three types the tasks enter only
through a Poisson-binomial sum, and $H_0^{=}$ fixes the sum of the type's
parameters. Proposition~\ref{prop:hoeff-structure}, applied to each type in
turn, lets every type take only the values $\{0,t,1\}$. Finally, a pair made of
one sure win and one sure loss can be replaced by two sure ties without
decreasing $\phi$, by the third inequality of part 1, and this preserves
$H_0^{=}$.
\end{proof}

\begin{proposition}[Cases in which the sign test is provably valid]
\label{prop:t1-special}
Let $\alpha<1/2$. Under $H_0$:
\begin{enumerate}
\item if $p_i\le q_i$ for every $i$, then $\Pr(\text{reject})\le\alpha^*_N$;
\item if $p_i+q_i=1$ for every $i$ (no ties), then $\Pr(\text{reject})\le\beta_N$;
\item if $p_i=\theta(p_i+q_i)$ for all $i$ with a common $\theta$ (tie rates
  arbitrary), then $\Pr(\text{reject})\le\alpha^*_N$;
\item if $(N+1)2^{-N}>\alpha$, then the test rejects if and only if $n_-=0$ and
  $n_+\ge m=\lceil\log_2(1/\alpha)\rceil$, and $\Pr(\text{reject})\le2^{-m}$.
\end{enumerate}
\end{proposition}

\begin{proof}
\emph{Parts 1 and 3.} Given the discordant set $S=\{i:X_i\neq0\}$, the signs are
independent with $\Pr(+1)=p_i/(p_i+q_i)\le\frac12$. In part 3 the bound holds
because $H_0$ reads $\theta\le\frac12$. Coupling shows that $n_+$ given $S$ is
stochastically smaller than $\mathrm{Bin}(|S|,\frac12)$, so
$\Pr(\text{reject}\mid S)\le\beta_{|S|}$.

\emph{Part 2.} Here $D=N$ and $n_+\sim\mathrm{PB}(p_1,\dots,p_N)$ with mean
$\mu\le N/2$. Since $\beta_N<\frac12$, we have $c_N\ge N/2+1\ge\mu+1$, and
Proposition~\ref{prop:hoeff-tail} gives
$\Pr(n_+\ge c_N)\le\Pr(\mathrm{Bin}(N,\mu/N)\ge c_N)\le\beta_N$.

\emph{Part 4.} If $v\ge1$, then
$\Pr(\mathrm{Bin}(k,\frac12)\ge k-v)\ge(k+1)2^{-k}\ge(N+1)2^{-N}>\alpha$. So
rejection requires $v=0$ and $2^{-u}\le\alpha$. By Markov's inequality,
\begin{align*}
\Pr(n_-=0,\,n_+\ge m)&\le2^{-m}\,\mathbb E\bigl[2^{n_+}\mathbf 1\{n_-=0\}\bigr]
=2^{-m}\prod_i(1+p_i-q_i)\\
&\le2^{-m}e^{\sum_i(p_i-q_i)}\le2^{-m}. \qedhere
\end{align*}
\end{proof}

\begin{corollary}[Clean wins need no assumption on task difficulty]\label{cor:cleanwin}
Let tasks be independent with arbitrary outcome distributions, let $Y_i(A),Y_i(B)\in[0,1]$, $D_i=Y_i(A)-Y_i(B)$ and $H_0:\Dtask\le0$. Then $E=\prod_{i=1}^N(1+D_i)$ is an e-value for $H_0$. With binary outcomes $E=2^{n_{10}}\ind\{n_{01}=0\}$, so the test that certifies $\Dtask>0$ at charge $b$ if and only if $n_{01}=0$ and $n_{10}\ge b+\log_2(1/\delta)$ is valid at level $\delta2^{-b}$, under Model~C and under any heterogeneity of the tasks.
\end{corollary}
\begin{proof}
By independence, $\E E=\prod_i(1+d_i)$ with $d_i=\E D_i$, and $\prod_i(1+d_i)\le\exp(\sum_id_i)\le1$ under $H_0$, since $\sum_id_i=N\Dtask$. Markov's inequality gives $\Pr(E\ge2^b/\delta)\le\delta2^{-b}$. This is the computation in part~4 of \cref{prop:t1-special}; the condition $(N+1)2^{-N}>\alpha$ there is needed only to show that the sign test coincides with this test.
\end{proof}
On SWE-bench Verified the last record beats the first on 374 tasks and loses on none, so $E=2^{374}$ and the sign of the total rise is certified for new tasks up to a charge of $374-\log_2 20=369.7$ bits. The size bound of \cref{prop:heterotask}(i) stays positive up to 274.5 bits.

\begin{proposition}[A general but weaker bound]
\label{prop:t1-weak}
Let $\alpha<1/2$. Under $H_0$ the sign test rejects with probability at most
$(N+1)\alpha$. Moreover, the test that rejects when $n_+\ge(D+1)/2$ and
$(D+1)\Pr(\mathrm{Bin}(D,\frac12)=n_+)\le\alpha$ has size at most $\alpha$.
\end{proposition}

\begin{proof}
For $\lambda\in[0,1]$,
$\mathbb E[(1+\lambda)^{n_+}(1-\lambda)^{n_-}]=\prod_i(1+\lambda(p_i-q_i))\le e^{\lambda\sum_i(p_i-q_i)}\le1$
under $H_0$. Put $W(u,v)=\int_0^1(1+\lambda)^u(1-\lambda)^v\,d\lambda$, so that
$\mathbb E\,W(n_+,n_-)\le1$. With $k=u+v$ and the Beta--binomial identity,
\[
W(u,v)=\frac{2\Pr(\mathrm{Bin}(k+1,\frac12)\le u)}{(k+1)\Pr(\mathrm{Bin}(k,\frac12)=u)}
\ge\frac{1}{(k+1)\Pr(\mathrm{Bin}(k,\frac12)=u)}
\quad\text{for }u\ge\tfrac{k+1}{2}.
\]
The modified test rejects only on $\{W\ge1/\alpha\}$, so Markov's inequality
bounds its size by $\alpha$. If the sign test rejects, then
$\Pr(\mathrm{Bin}(k,\frac12)\ge u)\le\alpha<\frac12$, which forces
$u\ge(k+1)/2$; also
$\Pr(\mathrm{Bin}(k,\frac12)=u)\le\Pr(\mathrm{Bin}(k,\frac12)\ge u)\le\alpha$.
Hence $W\ge1/((N+1)\alpha)$, and Markov's inequality gives the bound
$(N+1)\alpha$.
\end{proof}

\paragraph{A test that is valid under any heterogeneity.} The proof of \cref{prop:t1-weak} shows that $W(n_{10},n_{01})=\int_0^1(1+\lambda)^{n_{10}}(1-\lambda)^{n_{01}}\,d\lambda$ satisfies $\mathbb E\,W\le1$ under arbitrary heterogeneity, so it is an e-value for $\Dtask\le0$, so certifying when $\log_2W\ge b+\log_2(1/\delta)$ is valid at level $\delta2^{-b}$. It costs at most $\log_2(n_{10}+n_{01}+1)$ bits relative to the exact sign test, and a median of 3.9 bits on the 32 Verified record jumps. With it, 3, 1 and 0 Verified record jumps are certifiable at $b=0$, $8$ and $16$ (sign test: 9, 2, 1), 2 and 0 of the 17 Lite jumps at $b=0$ and $8$, and the better scaffold of a same-model pair in 127 and 90 of 205 Verified pairs at $b=0$ and $8$ (script \texttt{swebench\_audit/robustness/mixture\_sign\_counts.py}). These are the task-level counts we can defend without assuming i.i.d.\ tasks; they coincide with those of the discordant-pair bound for record jumps.

\paragraph{Open question.}
We conjecture that $\sup_{H_0}\Pr(\text{reject})=\alpha^*_N$ for all $N$ and
all $\alpha<1/2$; the value $\alpha^*_N$ is attained by $k^*$ tasks with
$p=q=\frac12$ and sure ties elsewhere. In particular the sign test would be
valid under heterogeneity. Proposition~\ref{prop:t1-reduction} reduces the
question to the finite-dimensional family $\mathcal F_N$. A numerical grid
search over $\mathcal F_N$, together with searches of the full model
up to $N=60$, found no configuration exceeding $\alpha^*_N$; we do not have a
proof.

\paragraph{Union over a countable class.}
If $\sum_h2^{-b(h)}\le1$ and each certificate $h$ is valid at level
$\alpha_h=\delta2^{-b(h)}\le\frac12$, then the union bound gives simultaneous
validity at level $\delta$ without any independence between the certificates.
By Proposition~\ref{prop:t3} this applies to the discordant-pair bound under
heterogeneity. For the sign test it applies in the cases covered by
Propositions~\ref{prop:t1-special} and~\ref{prop:t1-weak}.

\section{Lower bounds: proofs}
\label{app:lb}

\begin{theorem}[Needle lower bound; stated in \cref{sec:lb}]\label{thm:lb}
Every certifier that is $\delta$-valid at $P_0$ satisfies $\frac1K\sum_{j}\Pr_{P_j}(L>p)\le\delta+\frac12\sqrt{((1+\frac{\varepsilon^2}{p(1-p)})^N-1)/K}$. Hence average power $1-\beta>\delta$ requires $\varepsilon^2\ge p(1-p)\big(k\ln 2-2\ln\frac{1}{2(1-\beta-\delta)}\big)/N$.
\end{theorem}

\paragraph{The game.} There are $K=2^k$ candidates and a baseline success $p\in(0,1)$. The data are $N$ i.i.d.\ rows $Y_i\in\{0,1\}^K$, where row $i$ holds every candidate's outcome on task $i$. A certifier is a measurable map $(Y_{1:N},U)\mapsto(\hat\jmath,L)$ with independent randomness $U$. It is $\delta$-valid on a class $\mathcal P$ if $\Pr_P(\mu_{\hat\jmath}\ge L)\ge1-\delta$ for all $P\in\mathcal P$. Under $P_0=\mathrm{Bern}(p)^{\otimes K}$ all candidates have success $p$; $P_j$ differs only in that coordinate $j$ is $\mathrm{Bern}(p+\varepsilon)$.

\paragraph{Proof of \cref{thm:lb}.}
Under $P_0$, $\mu_{\hat\jmath}=p$ whatever $\hat\jmath$ is, so validity gives $\Pr_{P_0}(L>p)\le\delta$. Let $\bar P=\frac1K\sum_jP_j^{\otimes N}$. Since $\{L>p\}$ is an event in $(Y_{1:N},U)$ and $U$ has the same law under all hypotheses, $\bar P(L>p)\le P_0^{\otimes N}(L>p)+\mathrm{TV}(\bar P,P_0^{\otimes N})$. By the Cauchy--Schwarz inequality, $\mathrm{TV}\le\frac12\sqrt{\chi^2(\bar P\|P_0^{\otimes N})}$ \citep[Section~2.4]{tsybakov2009introduction}. Let $\ell_j=dP_j^{\otimes N}/dP_0^{\otimes N}=\prod_ir(Y_{ij})$ with $r(y)=(\frac{p+\varepsilon}p)^y(\frac{1-p-\varepsilon}{1-p})^{1-y}$. Then $\chi^2(\bar P\|P_0^{\otimes N})=K^{-2}\sum_{j,l}\E_0[\ell_j\ell_l]-1$. For $j\ne l$, $\ell_j$ and $\ell_l$ depend on disjoint independent coordinates and each has mean one, so $\E_0[\ell_j\ell_l]=1$. For $j=l$, $\E_0\ell_j^2=(\E_0r^2)^N=(1+\chi_1^2)^N$ with $\chi_1^2=\frac{\varepsilon^2}p+\frac{\varepsilon^2}{1-p}=\frac{\varepsilon^2}{p(1-p)}$. Hence $\chi^2=((1+\chi_1^2)^N-1)/K$. The two consequences are \cref{cor:rate,cor:bits}. \qed

\begin{corollary}[$\sqrt{k/N}$ rate]\label{cor:rate}
If a $\delta$-valid certifier certifies a gain with average power at least $1-\beta>\delta$ over the needles, then
\[
\varepsilon^2\ \ge\ p(1-p)\Big[\big(1+4\cdot2^k(1-\beta-\delta)^2\big)^{1/N}-1\Big]\ \ge\ \frac{p(1-p)\big(k\ln2-2\ln\frac1{2(1-\beta-\delta)}\big)}N.
\]
At $p=\frac12$ and $k\to\infty$, $\varepsilon\ge(1-o(1))\sqrt{k\ln2/(4N)}$.
\end{corollary}
\begin{proof}
Rearranging \cref{thm:lb} gives $(1+\chi_1^2)^N\ge1+4K(1-\beta-\delta)^2$, which is the first inequality. The second uses $(1+y)^{1/N}-1=e^{\ln(1+y)/N}-1\ge\ln(1+y)/N\ge\ln y/N$.
\end{proof}

\begin{corollary}[Bit-budget form]\label{cor:bits}
For any $\delta$-valid certifier and gain $\varepsilon$, let $J_\varepsilon=\{j:\Pr_{P_j}(L>p)\ge1-\beta\}$ with $1-\beta>\delta$. Then $\log_2|J_\varepsilon|\le N\log_2(1+\frac{\varepsilon^2}{p(1-p)})+2\log_2\frac1{2(1-\beta-\delta)}$.
\end{corollary}
\begin{proof}
Apply \cref{thm:lb} to the sub-family $\{P_0\}\cup\{P_j:j\in J_\varepsilon\}$; the proof never uses the other needles. This gives $|J_\varepsilon|\le((1+\chi_1^2)^N-1)/(4(1-\beta-\delta)^2)$.
\end{proof}

\begin{proposition}[Occam achieves the rate]\label{prop:achieve}
Let $\hat\jmath=\arg\max_j\hp_j$ and $L=\klinv(\hp_{\hat\jmath},c)$ with $c=(k\ln2+\ln(1/\delta))/N$; this is \cref{thm:task} with a uniform prior and is $\delta$-valid on every instance. Let $a=\sqrt{2/N}\big(\sqrt{\ln(1/\beta)}+\sqrt{k\ln2+\ln(1/\delta)}\big)$. Under $P_j$, $\Pr(L>p)\ge1-\beta$ whenever $\varepsilon\ge a\sqrt p+a^2$.
\end{proposition}
\begin{proof}
(i) For $0\le q\le x$, $\kl(x\|q)=\int_q^x\frac{x-t}{t(1-t)}dt\ge\int_q^x\frac{x-t}xdt=\frac{(x-q)^2}{2x}$, so $\klinv(x,c)\ge x-\sqrt{2xc}$. (ii) For $q'=p+\varepsilon$ and $t\ge0$, $\Pr(\hp_j\le q'-t)\le e^{-N\kl(q'-t\|q')}\le e^{-Nt^2/(2q')}$, because $\partial_u^2\kl(u\|q')=\frac1{u(1-u)}\ge\frac1{q'}$ for $u\le q'$ and $\kl(\cdot\|q')$ and its derivative vanish at $q'$. Let $t_\beta=\sqrt{2q'\ln(1/\beta)/N}$ and $x_0=q'-t_\beta$. With probability at least $1-\beta$, $\hp_j\ge x_0$. Since $\klinv(\cdot,c)$ is nondecreasing and $\hp_{\hat\jmath}\ge\hp_j$, $L\ge x_0-\sqrt{2x_0c}\ge q'-t_\beta-\sqrt{2q'c}$. This exceeds $p$ when $\varepsilon>\sqrt{q'}\,a$, that is $\varepsilon^2>a^2(p+\varepsilon)$, which holds when $\varepsilon\ge\frac{a^2+\sqrt{a^4+4a^2p}}2$, in particular when $\varepsilon\ge a^2+a\sqrt p$.
\end{proof}

\begin{corollary}[Rates]\label{cor:rates}
(a) For $p$ bounded away from $0$ and $1$, the minimax certifiable gain is $\Theta(\sqrt{k/N})$. (b) For $p\ge k/N$ it is $\Theta(\sqrt{pk/N})$. (c) At $p\asymp k/N$ it is $\Theta(k/N)$: taking $p=k/N$ in \cref{cor:rate} gives $\varepsilon\ge\frac kN\sqrt{(1-\frac kN)(\ln2-\frac2k\ln\frac1{2(1-\beta-\delta)})}$, about $0.81\,k/N$ for $k=8$, $N=500$, $\beta=\frac12$, $\delta=0.05$, while \cref{prop:achieve} gives $O(k/N)$ when $k\gtrsim\ln(1/\delta)+\ln(1/\beta)$. For $p\ll k/N$ the $\chi^2$ argument gives only $\varepsilon\gtrsim\sqrt{pk/N}$; as $p\to0$ the selection cost vanishes, and the rate in this regime is not settled here.
\end{corollary}

\begin{remark}[Constants]
A Gaussian heuristic puts the power-$\frac12$ threshold of the Occam certifier at $\varepsilon\approx\sqrt{2p(1-p)k\ln2/N}$, while \cref{thm:lb} gives $\sqrt{p(1-p)k\ln2/N}$, a factor $\sqrt2$ smaller; the gap comes from the untruncated second-moment method. We do not claim that the constant of the Occam certifier is optimal. Numerically, its threshold is within a factor $1.006$--$1.087$ of the Neyman--Pearson optimum at $k\le12$ and $N\in\{500,2000\}$ (\cref{tab:sim2}).%
\end{remark}

\begin{theorem}[Environment-level certification is limited by $n$]\label{thm:lbclust}
Consider Model~C in which each candidate's score is constant within an environment: $Y_{ji}=W_{j\cdot}$ for all tasks $i$ of environment $j$, where $(W_{j1},\dots,W_{jK})\sim P_0$ or $P_\ell$, i.i.d.\ across environments, and the sizes $m_j$ are arbitrary and independent of $W$. Then $\muenv(\ell')=p+\varepsilon\ind[\ell'=\ell]$ under $P_\ell$, and every certifier that is $\delta$-valid for $\muenv$ at $P_0$ satisfies $\frac1K\sum_\ell\Pr_{P_\ell}(L>p)\le\delta+\frac12\sqrt{((1+\frac{\varepsilon^2}{p(1-p)})^n-1)/K}$, whatever the total number of tasks $N$.
\end{theorem}
\begin{proof}
The observed data are a function of $(m_j,W_{j\cdot})_{j\le n}$ and of task labels, which we take to be drawn independently of $W$. The sizes and labels have the same law under every hypothesis and are independent of $W$, so by the data-processing inequality the $\chi^2$-divergence between the data laws is at most that between the laws of $(W_{j\cdot})_{j\le n}$. The computation in the proof of \cref{thm:lb} with $N$ replaced by $n$ completes the proof.
\end{proof}
In the same model $\mutask(\ell')=\frac1N\sum_jm_jW_{j\ell'}$ is a function of the observed data, which illustrates that the two estimands answer different questions.

\section{Repository-level impossibility: formal statement and proof}
\label{app:imposs}

The argument in this section was first observed in the retrospective analysis; here we state and prove it formally.

\paragraph{Setting.} Fix two systems $A$ and $B$. An observation is $o=(m_j,(Y_{ji}(A),Y_{ji}(B))_{i\le m_j})_{j\le n}$, drawn under Model~C. For cluster sizes $m'=(m'_1,\dots,m'_n)$, let $\tau(m')$ be the \emph{top observation}, in which $Y_{ji}(A)=1$ and $Y_{ji}(B)=0$ for every task. A (possibly randomized) lower confidence bound for $\Denv$ is a measurable map $(o,u)\mapsto L(o,u)\in\mathbb R$, where $U$ is independent of the data. It is \emph{valid at level $\alpha$ over Model~C} if $\Pr(\Denv\ge L(O,U))\ge1-\alpha$ for every instance of Model~C, that is, for every law $\Dc$ of environments and sizes, every family of task distributions and every pair of systems with scores in $[0,1]$. It is \emph{top-monotone} if $L(\tau(m'),u)\ge L(o,u)$ for all observations $o$, all size vectors $m'$ and all $u$.

\begin{propformal}
Let $L$ be valid at level $\alpha$ over Model~C and top-monotone. If there exists an observation $o$ with $\gamma:=\Pr_U(L(o,U)>0)>0$, then $\alpha\ge\gamma\,2^{-n}$. In particular, if $L$ is deterministic and $L(o)>0$ for some $o$, then $\alpha\ge2^{-n}$.
\end{propformal}
\begin{proof}
Construct the following instance of Model~C. Environments are of two types, $+$ and $-$, each with probability $\frac12$, and the cluster size $m_j$ is drawn from any law independent of the type (for example $m_j\equiv1$). Tasks of $+$ environments and of $-$ environments are distinct objects. System $A$ scores $1$ on every task of a $+$ environment and $0$ on every task of a $-$ environment, for every seed; system $B$ does the reverse. These are fixed functions of $(t,\omega)$, so (A2) holds. Then $\mu_+(A)=\mu_-(B)=1$ and $\mu_-(A)=\mu_+(B)=0$, so $\muenv(A)=\muenv(B)=\frac12$ and $\Denv=0$.

Let $G$ be the event that all $n$ environments are of type $+$. Then $\Pr(G)=2^{-n}$, and on $G$ the observation equals $\tau(m)$, where $m$ is the realized size vector. Since $U$ is independent of the data and $L$ is top-monotone, on $G$ we have $L(O,U)=L(\tau(m),U)\ge L(o,U)$, hence
\[
\Pr\big(L(O,U)>\Denv\big)=\Pr\big(L(O,U)>0\big)\ \ge\ \Pr(G)\,\Pr_U\big(L(o,U)>0\big)=2^{-n}\gamma.
\]
Validity requires $\Pr(L(O,U)>\Denv)\le\alpha$, so $\alpha\ge\gamma2^{-n}$.
\end{proof}

\begin{corollary}[Bit-budget form of \cref{prop:imposs}]\label{cor:imposs}
Consider an Occam certificate that combines, by a union bound with weights $\pi(A,B)$, per-pair lower bounds each valid at level $\delta\pi(A,B)$ over Model~C. If the per-pair bound is deterministic and top-monotone, it can certify a repository-level improvement for a pair with $b=-\log_2\pi(A,B)$ only if $\delta2^{-b}\ge2^{-n}$, that is $b\le n-\log_2(1/\delta)$. For a randomized per-pair bound that certifies with probability $\gamma$, the condition is $b\le n-\log_2(1/\delta)+\log_2\gamma$.
\end{corollary}

\begin{corollary}[Single-system analogue]\label{cor:imposs-single}
Let $L$ be a deterministic lower confidence bound for $\muenv(A)$, valid at level $\alpha$ over Model~C and top-monotone in the analogous sense ($L$ is maximal at the observation in which $A$ succeeds on every task). If $L(o)>c$ for some observation $o$ and some $c\in(0,1)$, then $\alpha\ge c^n$; with $\alpha=\delta2^{-b}$, this requires $b\le n\log_2(1/c)-\log_2(1/\delta)$.
\end{corollary}
\begin{proof}
Let each environment be, with probability $c$, one in which $A$ succeeds on every task and, with probability $1-c$, one in which it fails on every task. Then $\muenv(A)=c$, the all-success observation has probability $c^n$, and on it $L\ge L(o)>c=\muenv(A)$. Validity gives $c^n\le\alpha$.
\end{proof}

\begin{lemma}[Common certificates are top-monotone]\label{lem:topmono}
Let $L$ depend on the data only through the per-environment differences $D_j=Z_j(A)-Z_j(B)$, and be coordinatewise nondecreasing in $D=(D_1,\dots,D_n)$. Then $L$ is top-monotone. This covers $2\klinv\big(\frac{1+\bar D}2,c\big)-1$ (kl) and the Hoeffding bound, which are nondecreasing in $\bar D$. The empirical-Bernstein bound applied to $(1+D_j)/2$ and rescaled, $\mathrm{EB}(D)=\bar D-2\sqrt{2V'_nL'/n}-\frac{14L'}{3(n-1)}$, where $V'_n$ is the sample variance of the $(1+D_j)/2$ and $L'=\ln(2/\alpha)$, is not coordinatewise monotone, but it is top-monotone: $\mathrm{EB}(D)\le\bar D-\frac{14L'}{3(n-1)}\le1-\frac{14L'}{3(n-1)}=\mathrm{EB}(\mathbf 1)$.
\end{lemma}
\begin{proof}
For every observation and every size vector $m'$, $D(\tau(m'))=\mathbf 1\ge D(o)$ coordinatewise. For the kl bound, $x\mapsto\klinv(x,c)$ is nondecreasing: let $x_1<x_2$ and $q_2=\klinv(x_2,c)$. If $q_2>x_1$, then $\klinv(x_1,c)\le x_1<q_2$. If $q_2\le x_1$, then $\kl(x_1\|q_2)\le\kl(x_2\|q_2)\le c$, because $\partial_x\kl(x\|q)=\ln\frac{x(1-q)}{q(1-x)}\ge0$ for $x\ge q$; so $q_2$ is feasible for $x_1$ and $\klinv(x_1,c)\le q_2$. The empirical-Bernstein case uses $V_n\ge0$, $\bar D\le1$ and $V_n(\mathbf 1)=0$.
\end{proof}

\begin{figure}[!ht]
\centering
\includegraphics[width=0.48\textwidth]{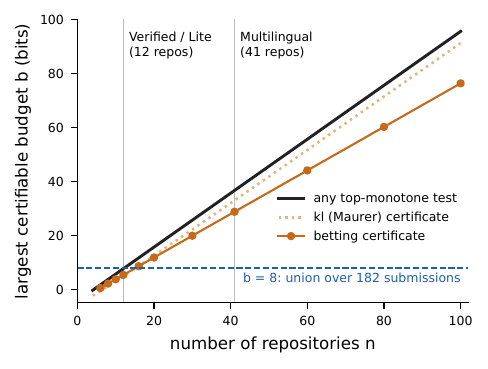}
\caption{Largest bit budget at which a repository-level improvement can be certified with $n$ repositories, even when every repository improves maximally ($D_j=+1$), at $\delta=0.05$. Black: $n-\log_2(1/\delta)$, the bound of \cref{prop:imposs} for any top-monotone certificate. Dotted: PAC-Bayes-kl certificate, $n-\log_2(2\sqrt n/\delta)$. Dots: betting certificate on the all-ones sample, computed numerically. The dashed line is the 8-bit budget for selection among the 182 Verified submissions.}
\label{fig:frontier}
\end{figure}

\begin{remark}[Scope]
(i) Some regularity such as top-monotonicity is necessary: a valid bound that certifies only on a set of observations of probability zero under every instance escapes the argument but is useless. (ii) The betting certificate of \cref{sec:retro} is not covered by \cref{lem:topmono}, because its predictable bets depend on the order and values of past observations; we do not claim that it is top-monotone. Numerically, on the all-ones sample it certifies an improvement up to $5.37$ bits at $n=12$ and $28.8$ bits at $n=41$ (\cref{fig:frontier}), below the bound. Our retrospective finding that no repository-level improvement is certifiable is an empirical statement for all three bounds and does not rely on \cref{prop:imposs}. (iii) The kl certificate on $(1+D)/2$ with the PAC-Bayes-kl complexity certifies on the all-ones sample only if $b<n-\log_2(2\sqrt n/\delta)$, which is $4.89$ bits at $n=12$ and $33.0$ bits at $n=41$. (iv) The bound is attained: on the all-ones sample the Chernoff--kl paired certificate of \cref{thm:paired}(b) equals $2e^{-c}-1$ with $c=(b\ln2+\ln(1/\delta))/n$, which is positive if and only if $b<n-\log_2(1/\delta)$.
\end{remark}

\section{Two-level rates: statements and proofs}\label{app:twolevel}

\paragraph{Setting.} Model~C with equal sizes $m$: environments $E_1,\dots,E_n$ are i.i.d.; given $E_j$, tasks are i.i.d.; $N=nm$. For a system $h$, let $\tau^2=\mathrm{Var}(\mu_E(h))$, $v_E=\mathrm{Var}(Y\mid E)$, $\sigma_w^2=\E v_E$, $\sigma^2=\tau^2+\sigma_w^2$, $\rho=\tau^2/\sigma^2$ and $D_{\rm eff}=1+(m-1)\rho$. Then
\begin{equation}\label{eq:deff}
\mathrm{Var}(Z_j)=\tau^2+\sigma_w^2/m=\sigma^2D_{\rm eff}/m.
\end{equation}
Conditionally on the environments, the scores are independent with average variance $\bar\sigma_w^2=\frac1n\sum_jv_{E_j}$, and $\E\bar\sigma_w^2=\sigma^2(1-\rho)$. Throughout, $\alpha_h=\delta\pi(h)$ and $L_h=\ln(2/\alpha_h)$. The results of this section combine to the following statement.

\begin{theorem}[Two-level rates]\label{thm:twolevel}
With $L=b\ln2+\ln(2/\delta)$, variance-adaptive certificates valid for any selection have widths $\sqrt{2\sigma^2(1-\rho)L/N}\,(1+o(1))$ for $\mutask$ and $\sqrt{2\sigma^2D_{\rm eff}L/N}+7L/(3(n-1))+o(\cdot)$ for $\muenv$. Conversely, there are instances with $2^k$ candidates, one of them better by $\varepsilon$, on which every $\delta$-valid certifier with power $\frac12$ needs $\varepsilon^2\gtrsim\sigma^2(1-\rho)k/N$ for $\mutask$, and $\varepsilon^2\gtrsim\sigma^2D_{\rm eff}k/N$ for $\muenv$ as long as this is at most $\rho\sigma^2$.
\end{theorem}

\begin{theorem}[Variance-adaptive certificates]\label{thm:A1}
Under Model~C with sizes $m$ and Assumption~\ref{ass:protocol}:
\begin{enumerate}
\item[(a)] \emph{Task level, $m\ge2$.} Let $W_{jk}=\tfrac12(Y_{j,2k-1}-Y_{j,2k})^2$, $P=n\lfloor m/2\rfloor$, $w=(m/N)/\lfloor m/2\rfloor$, $\hat V_w=w\sum_{jk}W_{jk}$ and $V^+=\min\{\hat V_w+\frac w2\sqrt{PL_h/2},\frac14\}$. With probability $\ge1-\delta$, conditionally on the environments, for all $h$,
\[
\mutask(h)\ge\hp(h)-\sqrt{2V^+(h)L_h/N}-2L_h/(3N).
\]
\item[(b)] \emph{Environment level.} With probability $\ge1-\delta$, for all $h$, $\muenv(h)\ge\Zb(h)-\sqrt{2V_n(h)L_h/n}-7L_h/(3(n-1))$ (eq.~\eqref{eq:eb}).
\item[(c)] \emph{Power.} Let $\hat h$ maximize the bound in (b), and let $h^\star$ be data-independent, with $\mu^\star=\muenv(h^\star)$ and $\sigma^{\star2}D_{\rm eff}^\star=m\,\mathrm{Var}(Z(h^\star))$. With probability $\ge1-\delta-2\beta$,
\begin{align*}
\muenv(\hat h)&\ge L(\hat h)\\
&\ge\mu^\star-\sqrt{\tfrac{2\sigma^{\star2}D^\star_{\rm eff}}{N}}\big(\sqrt{L^\star}+\sqrt{\ln\tfrac1\beta}\big)\\
&\quad-\tfrac{2\sqrt{L^\star\ln(1/\beta)}}{\sqrt{n(n-1)}}-\tfrac{7L^\star}{3(n-1)}-\tfrac{2\ln(1/\beta)}{3n}.
\end{align*}
The analogous task-level statement, for $m$ even, has leading term $\sqrt{2\bar\sigma^{\star2}_w/N}(\sqrt{L^\star}+\sqrt{\ln(1/\beta)})$ plus $O(N^{-3/4})$.
\end{enumerate}
\end{theorem}

\begin{proof}
(a) Fix $h$ and condition on the environments.

\emph{Mean.} The variables $X_i=\mu_i-Y_i\le1$ are independent with mean zero and variance $v_i$. Bennett's moment bound $\E e^{\lambda X_i}\le\exp\{v_i(e^\lambda-1-\lambda)\}$ for $\lambda\ge0$ yields Bernstein's inequality $\Pr(\frac1N\sum_iX_i\ge t)\le\exp\{-Nt^2/(2\bar\sigma_w^2+2t/3)\}$. Its inversion at level $\alpha_h/2$ gives $t\le\sqrt{2\bar\sigma_w^2L_h/N}+2L_h/(3N)$.

\emph{Variance.} The pairs use disjoint tasks, so the $W_{jk}$ are independent given the environments, with $\E[W_{jk}\mid E_j]=v_{E_j}$. Hence $\E\hat V_w=\bar\sigma_w^2$. Each term $wW_{jk}$ lies in $[0,w/2]$, so Hoeffding's inequality gives $\bar\sigma_w^2\le\hat V_w+\frac w2\sqrt{PL_h/2}$ with probability $\ge1-\alpha_h/2$. Also $\bar\sigma_w^2\le\frac14$ always.

\emph{Combination.} Intersect the two events and take a union bound over $h$.

(b) Maurer and Pontil \citep[Thm.~4]{maurer2009empirical} at level $\alpha_h$, followed by a union bound.

(c) Bound-maximization gives $L(\hat h)\ge L(h^\star)$. Let $s^2=\mathrm{Var}(Z(h^\star))$. Bernstein's lower tail gives $\Zb(h^\star)\ge\mu^\star-\sqrt{2s^2\ln(1/\beta)/n}-2\ln(1/\beta)/(3n)$ with probability $\ge1-\beta$. \citet[Thm.~10, eq.~(4)]{maurer2009empirical}, the upper deviation of the sample standard deviation for $n\ge2$, gives $\sqrt{V_n}\le s+\sqrt{2\ln(1/\beta)/(n-1)}$ with probability $\ge1-\beta$. Substitute both, and use $s\sqrt{2/n}=\sqrt{2\sigma^{\star2}D^\star_{\rm eff}/N}$ from \eqref{eq:deff}. The task-level statement follows in the same way, using Hoeffding's upper tail for $\hat V_w$ and $\sqrt{a+r}\le\sqrt a+\sqrt r$.
\end{proof}

\paragraph{Lower-bound construction.} Fix $p$, $\rho$, $m$ and $K=2^k$. Let $a=\sqrt{\rho p(1-p)}<\min(p,1-p)$, $\varepsilon\le a$ and $\eta=\varepsilon/(2a)$.
\begin{itemize}
\item Each (environment, candidate) pair has an independent type: \emph{low} or \emph{high}, with success $p-a$ or $p+a$.
\item Given the types, the $m$ outcomes are i.i.d.\ Bernoulli, independent across candidates.
\item Under $P_0$, every type is high with probability $\frac12$. Under $P_\ell$, candidate $\ell$ is high with probability $\frac12+\eta$.
\end{itemize}
Under $P_0$, every candidate has $\muenv=p$, intra-environment correlation $\rho$ and design effect $D_{\rm eff}$. Under $P_\ell$, candidate $\ell$ has $\muenv=p+\varepsilon$.

\begin{theorem}[Environment-level lower bound]\label{thm:A2}
Every certifier that is $\delta$-valid for $\muenv$ at $P_0$ satisfies $\frac1K\sum_\ell\Pr_{P_\ell}(L>p)\le\delta+\frac12\sqrt{((1+\chi_1^2)^n-1)/K}$, where
\[
\chi_1^2\le\frac{\varepsilon^2}{\sigma^2}\min\Big\{\frac1\rho,c_pm\Big\}\le C_p\frac{m\varepsilon^2}{\sigma^2D_{\rm eff}},
\]
with $(c_p,C_p)=(1,2)$ at $p=\frac12$ and $(2,3)$ otherwise. Consequently, average power $1-\beta$ requires $\varepsilon^2\ge\sigma^2D_{\rm eff}\ln(1+4\cdot2^k(1-\beta-\delta)^2)/(C_pN)$, provided the right-hand side is at most $a^2$.
\end{theorem}
\noindent\emph{Relation to \cref{thm:lb,thm:lbclust}.} At $m=1$ ($D_{\rm eff}=1$), \cref{thm:A2} reduces to the i.i.d.\ needle bound of \cref{thm:lb}. When scores are constant within environments ($\rho=1$), $\chi_1^2\le\varepsilon^2/\sigma^2$ and only $n$ enters, which is \cref{thm:lbclust}; that theorem additionally allows arbitrary, unequal environment sizes. \cref{thm:A2} interpolates between the two through $D_{\rm eff}$.

\begin{proof}
\emph{Tensorization.} As in \cref{thm:lb}, it suffices to bound the per-environment divergence $\chi_1^2=\chi^2(Q_1\|Q_0)$ of the success count. Here $A=\mathrm{Bin}(m,p-a)$, $B=\mathrm{Bin}(m,p+a)$, $Q_0=\frac12(A+B)$ and $Q_1=Q_0+\eta(B-A)$. Hence
\[
\chi_1^2=2\eta^2\Delta(A,B),\qquad \Delta(A,B)=\textstyle\int(B-A)^2/(A+B).
\]

\emph{Two bounds on $\Delta$.}
\begin{itemize}
\item Since $(B-A)^2\le(A+B)^2$, $\Delta\le2$, so $\chi_1^2\le4\eta^2=\varepsilon^2/(\rho\sigma^2)$.
\item Since $(B-A)^2\le2(A+B)(\sqrt A-\sqrt B)^2$, $\Delta\le4(1-\beta_1^m)$, where $\beta_1=\sqrt{p^2-a^2}+\sqrt{(1-p)^2-a^2}$ is the Bhattacharyya coefficient of the two Bernoulli laws.
\begin{itemize}
\item \emph{General $p$.} $\sqrt{p^2-a^2}\ge p-a^2/p$ (valid for $a\le p$), and likewise for $1-p$, so $\beta_1\ge1-\rho$. Then $1-\beta_1^m\le m\rho$, which gives $\chi_1^2\le2m\varepsilon^2/\sigma^2$.
\item \emph{$p=\frac12$.} $\beta_1=\sqrt{1-\rho}$ and $1-(1-\rho)^{m/2}\le m\rho/2$ for $m\ge2$, which gives $\chi_1^2\le m\varepsilon^2/\sigma^2$. For $m=1$, $\chi_1^2=\varepsilon^2/\sigma^2$ exactly.
\end{itemize}
\end{itemize}

\emph{Constant.} Using $D_{\rm eff}\le1+m\rho$,
\begin{align*}
\min\{1/\rho,c_pm\}\,D_{\rm eff}/m&\le\min\{1/(m\rho),c_p\}(1+m\rho)\\&\le1+c_p.
\end{align*}

\emph{Rearrangement.} Use $(1+x)^n\le e^{nx}$.
\end{proof}
Numerically, the exact $\chi_1^2$ never exceeded $1.17\,m\varepsilon^2/(\sigma^2D_{\rm eff})$ at $p=\frac12$, or $1.34$ times that quantity for $p\in\{0.1,0.3\}$. The grid was $m\in[1,1000]$, $\rho\in[0.01,0.95]$ and $\varepsilon/a\in\{0.05,0.5,1\}$.

\begin{theorem}[Task-level lower bound]\label{thm:A3}
Let the environment types $p_j\in\{p\pm a\}$ be shared by all candidates, with outcomes $\mathrm{Bern}(p_j)$ under $P_0^E$, and with candidate~$\ell$ shifted to $\mathrm{Bern}(p_j+\varepsilon)$ under $P_\ell^E$. Every certifier that is $\delta$-valid for $\mutask$ conditionally on the environments satisfies
\begin{align*}
&\tfrac1K\textstyle\sum_\ell\Pr_{P^E_\ell}(L>\bar p_E)\\
&\quad\le\delta+\tfrac12\sqrt{\Big(\textstyle\prod_j\big(1+\tfrac{\varepsilon^2}{p_j(1-p_j)}\big)^m-1\Big)/K}.
\end{align*}
At $p=\frac12$, every $p_j(1-p_j)$ equals $\sigma^2(1-\rho)$, and power $1-\beta$ requires $\varepsilon^2\ge\sigma^2(1-\rho)\big[(1+4\cdot2^k(1-\beta-\delta)^2)^{1/N}-1\big]$.
\end{theorem}
\begin{proof}
Apply \cref{thm:lb} conditionally on the environments, with heterogeneous per-task $\chi^2$.
\end{proof}

\begin{corollary}[Rates and allocation]\label{cor:alloc}
(i)~At $p=\frac12$, the task-level certifiable gain is $\Theta(\sqrt{\sigma^2(1-\rho)b/N})$; the leading constants differ by $\sqrt2$.
(ii)~The environment-level certifiable gain is at least $\sqrt{\sigma^2D_{\rm eff}k\ln 2/(C_pN)}(1-o(1))$ for every certifier. It is at most $\sqrt{2\sigma^2D_{\rm eff}k\ln2/N}(1+o(1))+O(k/n)$ for the EB certificate with bound-maximizing selection.
(iii)~The additive term $(b\ln2+\ln(1/\delta))/n$ is necessary: for certificates that depend only on per-environment differences by \cref{thm:B1}, and for every $\delta$-valid certifier, minimax over Model~C, by \cref{thm:A5}.
(iv)~The squared variance term equals $\sigma^2(\rho/n+(1-\rho)/(nm))$. With costs $c_E$ per environment and $c_T$ per task, the optimal number of tasks per environment is $m^*=\sqrt{(c_E/c_T)(1-\rho)/\rho}$ \citep{cochran1977sampling}.
\end{corollary}

\paragraph{SWE-bench Verified.} We used a one-way ANOVA estimator for unequal sizes over 170 submissions with pooled success in $(0.02,0.98)$.
\begin{itemize}
\item The median $\hat\rho$ is $0.036$ (IQR $0.025$--$0.052$).
\item Relative to i.i.d.\ tasks, the equal-weight repository mean has variance ratio $8.09$ (IQR $7.71$--$8.65$), mostly because repository sizes are very unequal.
\item The task-level ratio is $0.964$.
\end{itemize}

\paragraph{Simulations.} Settings were $\delta=0.05$; $K=64$ and $b=6$ for coverage; $k=6$ for tightness.
\begin{itemize}
\item \emph{Coverage} (45 settings, 1000 replications each). Minimum coverage was 0.994 (Chernoff-kl), 0.999 (\cref{thm:A1}(a)) and 1.000 (environment kl and EB). The naive bound covered as little as 0.66 (0.658, s.e.\ 0.003, with 20{,}000 replications in the worst setting), and the task-level bound read as a bound on $\muenv$ as little as 0.14.
\item \emph{Width.} \cref{thm:A1}(a) was 0.87--1.48 times as wide as Chernoff-kl. It was narrower only for $\rho\ge0.2$ and $N\ge3200$.
\item \emph{Tightness} (28 settings). The Neyman--Pearson 50\%-power gain was 1.47--1.61 times the exact-$\chi^2$ lower bound. The EB certificate was within a factor 1.47--2.15 of the Neyman--Pearson gain at $n=2000$, and 1.84--2.78 at $n=400$. The environment-level kl certificate did not improve with $m$.
\end{itemize}

\begin{figure}[!ht]
\centering
\includegraphics[width=0.95\textwidth]{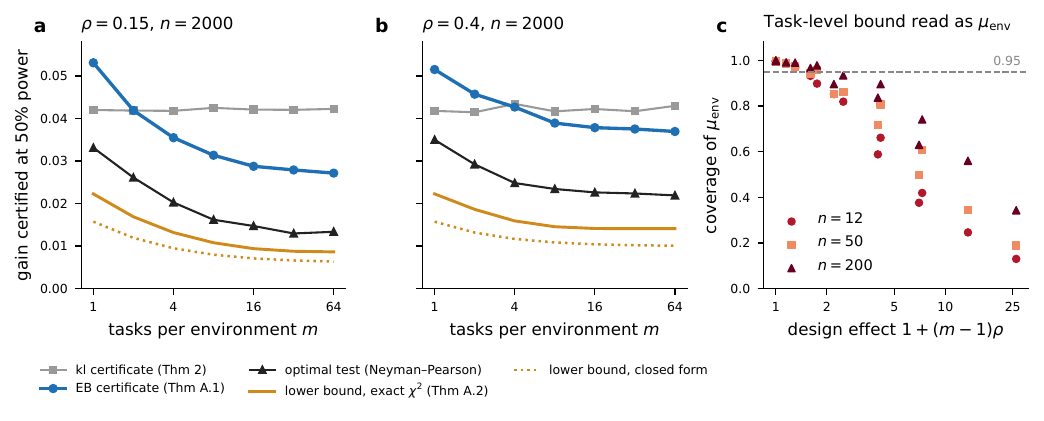}
\caption{Two-level rates (\cref{thm:twolevel}). (a,b)~Gain certified with 50\% power against tasks per environment, at $n=2000$, $k=6$ ($K=64$ needles), $\delta=0.05$, $p=\tfrac12$; 266 replications per point, needle construction of \cref{app:twolevel}. The empirical-Bernstein certificate improves with $m$ and saturates at the $\rho/n$ floor, as do the optimal Neyman--Pearson test and the lower bound. The kl certificate does not improve with $m$. (c)~Coverage of $\muenv$ by the task-level certificate (\cref{thm:task}) under adaptive selection ($K=64$, $b=6$, 1000 replications per setting); 45 settings with $\rho\in[0,0.4]$, $m\in\{4,16,64\}$. ``Thm A.1'' and ``Thm A.2'' in the legend are \cref{thm:A1,thm:A2}.}
\label{fig:theoryA}
\end{figure}

\section{Sharpness of the repository-level limit}\label{app:sharp}

\begin{theorem}[Exact repository-level budget]\label{thm:B1}
Let $D_j\in[-1,1]$ be i.i.d.\ under Model~C, with $\Denv=\E D$ and $\alpha=\delta2^{-b}$.
\begin{enumerate}
\item[(i)] $\Pr(L_\otimes>\Denv)\le\alpha$ for $L_\otimes=(\alpha\prod_j(1+D_j))^{1/n}-1$. The test $T_\otimes=\ind\{\prod_j(1+D_j)\ge1/\alpha\}$ has level $\alpha$ for $\Denv\le0$. Both are coordinatewise nondecreasing.
\item[(ii)] $T_\otimes$ certifies if and only if $b\le\sum_j\log_2(1+D_j)-\log_2(1/\delta)$. At $D=\mathbf1$ this is $b\le n-\log_2(1/\delta)$.
\item[(iii)] Let $T$ be any level-$\alpha$ test of $\Denv\le0$ over Model~C that is a function of $(D,U)$. If $T$ certifies at $D=\varepsilon\mathbf1$ with probability $\gamma$, then $\alpha\ge\gamma(1+\varepsilon)^{-n}$. The same holds for full-observation tests that certify at the observation in which every task has $Y(A)=\varepsilon$ and $Y(B)=0$. If $T$ is deterministic, nondecreasing and certifies at $d$, then $\alpha\ge(1+\max_jd_j)^{-n}$.
\item[(iv)] At constant gain $\varepsilon$, the largest certifiable budget over deterministic $D$-measurable certificates is exactly $n\log_2(1+\varepsilon)-\log_2(1/\delta)$.
\end{enumerate}
\end{theorem}
\begin{proof}
(i) If $\Denv=-1$, then $D\equiv-1$ and the claim is trivial. Otherwise $M=\prod_j\frac{1+D_j}{1+\Denv}$ is a product of independent nonnegative factors with mean one, so $\E M=1$. Moreover $L_\otimes>\Denv\iff M>1/\alpha$, so Markov's inequality gives the claim. For the test, under $\Denv\le0$ we have $\E\prod_j(1+D_j)\le1$, and Markov's inequality again applies.

(ii) Take $\log_2$ of the rejection condition.

(iii) Take two environment types, independent of the cluster sizes. Type~$+$ has probability $1/(1+\varepsilon)$, with every task scoring $Y(A)=\varepsilon$ and $Y(B)=0$. Type~$-$ has every task scoring $Y(A)=0$ and $Y(B)=1$. Then $D_j\in\{\varepsilon,-1\}$ and $\Denv=0$. All $n$ environments are of type~$+$ with probability $(1+\varepsilon)^{-n}$, and on that event the observation is the constant-gain one. Hence $\alpha\ge\Pr(T=1)\ge\gamma(1+\varepsilon)^{-n}$. For monotone $T$, $T$ certifies at $(\max_jd_j)\mathbf 1\ge d$.

(iv) Combine (ii) and (iii).
\end{proof}

\begin{corollary}[Positive gains are not enough]\label{cor:signtest}
(a)~If $\varepsilon<2^{\log_2(1/\delta)/n}-1$, no $D$-measurable valid certificate certifies $\Denv>0$ at $D=\varepsilon\mathbf 1$ for any $b\ge0$. This threshold is $0.284$ at $n=12$ and $0.076$ at $n=41$.
(b)~The exact sign test certifies $\theta_{\rm env}=\Pr(D>0)>\tfrac12$ whenever all $D_j>0$ and $b\le n-\log_2(1/\delta)$. However, in the instance of (iii), $\theta_{\rm env}=1/(1+\varepsilon)>\tfrac12$ while $\Denv=0$, and all 12 differences are positive with probability $0.319$ at $\varepsilon=0.1$.
\end{corollary}

\paragraph{Remarks.}
\begin{itemize}
\item $T_\otimes$ is the boundary Kelly bet and is vacuous if any $D_j=-1$. In practice, hedge it with the kl or betting certificate at level $\delta/2$ each, at a cost of 1 bit.
\item Heterogeneous gains are treated in \cref{app:hetero} (\cref{thm:hetero}).
\item Part (iii) uses fractional scores, which Model~C allows. For single-run binary outcomes, \cref{prop:B6} shows that the converse is exact at $\varepsilon=1$, so the $7.68$-bit limit at $n=12$ holds with binary outcomes.
\end{itemize}

\paragraph{Monte Carlo.} On the extremal instance at $(n,\varepsilon)=(6,1)$, $T_\otimes$ just inside the threshold certifies exactly when all six $D_j=+1$, an event of probability $2^{-6}=0.015625=\alpha$: the bound is attained with equality. The Monte Carlo estimate from $2\times10^6$ replications was $0.01583$ (s.e.\ $0.00009$; $+2.3$ s.e.), and ten independent streams of the same size give $0.01563$ in total. At $(8,0.5)$ the exact value is $(2/3)^8=0.03902=\alpha$, against a Monte Carlo estimate of $0.03889$. It was $0$ at $b^*+0.25$. Across 24 Beta instances, the miscoverage of $L_\otimes$ never exceeded $\alpha$.

\begin{figure}[!ht]
\centering
\includegraphics[width=0.6\textwidth]{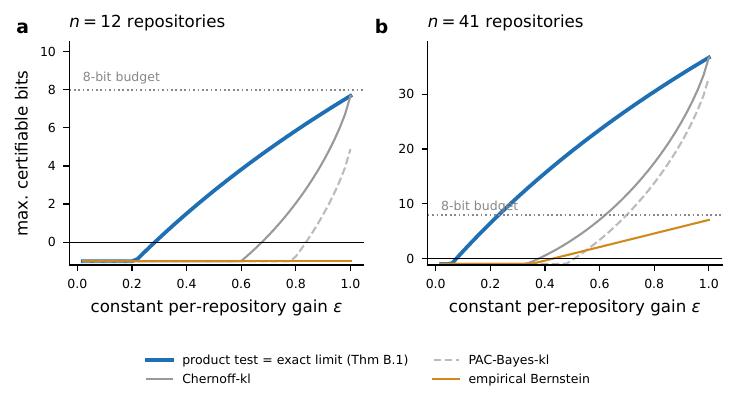}
\caption{Largest bit budget at which a constant per-repository gain $\varepsilon$ can be certified at the repository level ($\delta=0.05$). The product certificate attains the exact limit $n\log_2(1+\varepsilon)-\log_2(1/\delta)$ of \cref{thm:sharp}, which binds every certificate that depends only on per-repository differences. ``Thm B.1'' in the legend is \cref{thm:B1}. At $\varepsilon=1$ all kl-type curves meet the bound of \cref{prop:imposs}.}
\label{fig:theoryB}
\end{figure}

\subsection{What an assumption buys at the repository level}\label{app:bounded}

\cref{prop:imposs} is distribution-free over Model~C. Its extremal instance has repositories on which the new system loses every task the old one solved ($D_j=-1$). Such losses are implausible for record jumps. Here we assume a bounded downside and ask how much the limit moves, and whether the SWE-bench conclusion changes.

\begin{proposition}[Bounded downside]\label{prop:bounded}
Fix $c\in(0,1]$ and let Model~C$_c$ be Model~C restricted to laws under which $D_j\ge-c$ almost surely.
\begin{enumerate}
\item[(i)] If $L$ is a top-monotone lower confidence bound for $\Denv$ at level $\alpha$, valid over Model~C$_c$, and $L(d)>0$ for some $d$, then $\alpha\ge(c/(1+c))^{n}$. An Occam certificate charging $b$ bits can therefore certify a repository-level improvement only if $b\le n\log_2(1+1/c)-\log_2(1/\delta)$.
\item[(ii)] The test that certifies $\Denv>0$ iff $\sum_j\log_2(1+D_j/c)\ge b+\log_2(1/\delta)$ is valid at level $\delta2^{-b}$ over Model~C$_c$, coordinatewise nondecreasing, and at $D=\mathbf 1$ certifies exactly when the bound in (i) holds.
\item[(iii)] Let a test of $\Denv\le0$, valid at level $\alpha$ over Model~C$_c$, be a function of $D$ and of independent randomness, and let it certify at $D=\varepsilon\mathbf1$, $\varepsilon\in(0,1]$, with probability $\gamma$. Then $\alpha\ge\gamma(1+\varepsilon/c)^{-n}$. A deterministic certificate charged $b$ bits can therefore certify the constant gain $\varepsilon$ only if $\varepsilon\ge\varepsilon_{\min}=c(2^{(b+\log_2(1/\delta))/n}-1)$, and the test in (ii) does so whenever $\varepsilon\ge\varepsilon_{\min}$.
\end{enumerate}
At $c=1$, (i) and (ii) reduce to \cref{prop:imposs} and (iii) to \cref{thm:B1}(iii) and (iv). Part (iii) with part (ii) is \cref{thm:sharp}.
\end{proposition}

\begin{proof}
(i) Take two environment types, independent of the cluster sizes. Type~$+$ has probability $c/(1+c)$; on it every task scores $Y(A)=1$, $Y(B)=0$, so $D_j=1$. Type~$-$ has probability $1/(1+c)$; on it every task scores $Y(A)=1-c$, $Y(B)=1$, so $D_j=-c$. The law lies in Model~C$_c$ and $\Denv=c/(1+c)-c/(1+c)=0$. All $n$ environments are of type~$+$ with probability $(c/(1+c))^n$, and then the observation is $\mathbf 1$. Since $L$ is top-monotone, $L(\mathbf 1)\ge L(d)>0=\Denv$ on that event, so validity forces $\alpha\ge(c/(1+c))^n$. With binary single-run outcomes the same construction works whenever $cm_j$ is an integer (type~$-$: $A$ fails a fraction $c$ of the tasks that $B$ solves).

(ii) Under $\Denv\le0$ the factors $1+D_j/c$ are independent, nonnegative (because $D_j\ge-c$) and have mean $1+\Denv/c\le1$, so their product has mean at most one and Markov's inequality gives level $\alpha=\delta2^{-b}$. Monotonicity is immediate, and at $D=\mathbf 1$ the statistic is $n\log_2(1+1/c)$.

(iii) Use the same two types with probabilities $c/(c+\varepsilon)$ and $\varepsilon/(c+\varepsilon)$. On type~$+$ every task scores $Y(A)=\varepsilon$, $Y(B)=0$, so $D_j=\varepsilon$; on type~$-$, $Y(A)=1-c$ and $Y(B)=1$, so $D_j=-c$. Then $\Denv=(c\varepsilon-\varepsilon c)/(c+\varepsilon)=0$, and $D=\varepsilon\mathbf1$ has probability $(1+\varepsilon/c)^{-n}$. Validity gives $\alpha\ge\gamma(1+\varepsilon/c)^{-n}$. With $\gamma=1$ and $\alpha=\delta2^{-b}$ this is $n\log_2(1+\varepsilon/c)\ge b+\log_2(1/\delta)$, which is the rejection condition of (ii) at $D=\varepsilon\mathbf1$.
\end{proof}

At $n=12$ and $\delta=0.05$ the limit is $7.68$, $14.70$, $23.54$, $37.19$ and $48.39$ bits for $c=1$, $0.5$, $0.25$, $0.1$ and $0.05$. In the form of \cref{thm:sharp}, $\varepsilon_{\min}$ at $n=12$ is $0.284c$ at $b=0$ and $1.04c$ at $b=8$. The assumption buys a great deal of room in principle. Whether it helps on SWE-bench depends on the observed differences, and these are heterogeneous: across the 32 Verified record jumps the worst repository difference has median $-0.17$, and only 2 jumps have no repository with $D_j<-0.05$.

\paragraph{Recount.} For each $c$ we certify a jump if either of two certificates valid over Model~C$_c$ certifies, each run at level $\alpha/2$: the predictable plug-in betting bound \citep{waudbysmith2020betting} applied to $(D_j+c)/(1+c)\in[0,1]$, whose mean is at most $c/(1+c)$ under $\Denv\le0$, or the mixture e-value $\frac1{10}\sum_{k=1}^{10}\prod_j(1+\lambda_kD_j)$ with $\lambda_k=k/(10c)$. A jump whose own data contradict the assumption ($\min_jD_j<-c$) is counted as not certified. For reference we also report a one-sided $t$-test on the 12 differences, which assumes normality and is not distribution-free. \cref{tab:bounded} gives the counts.

\begin{table}[H]
\centering
\caption{SWE-bench record jumps certifiable at the repository level under a bounded downside ($\delta=0.05$). ``Consistent'': jumps whose observed differences satisfy the assumption. Script: \texttt{swebench\_audit/robustness/bounded\_downside.py}.}
\label{tab:bounded}
\small
\begin{tabular}{lrrrrrrr}
\toprule
 & limit at $n{=}12$ & \multicolumn{3}{c}{Verified (32 jumps)} & \multicolumn{3}{c}{Lite (17 jumps)} \\
\cmidrule(lr){3-5}\cmidrule(lr){6-8}
Assumption & (bits) & consistent & $b{=}0$ & $b{=}8$ & consistent & $b{=}0$ & $b{=}8$ \\
\midrule
none ($c=1$) & 7.68 & 32 & 0 & 0 & 17 & 0 & 0 \\
$D_j\ge-0.5$ & 14.70 & 29 & 0 & 0 & 16 & 0 & 0 \\
$D_j\ge-0.25$ & 23.54 & 22 & 0 & 0 & 12 & 0 & 0 \\
$D_j\ge-0.1$ & 37.19 & 8 & 1 & 0 & 2 & 1 & 0 \\
$D_j\ge-0.05$ & 48.39 & 2 & 2 & 1 & 1 & 0 & 0 \\
Gaussian ($t$-test) & --- & --- & 2 & 0 & --- & 1 & 0 \\
\bottomrule
\end{tabular}
\end{table}

Under every assumption in \cref{tab:bounded} at most 2 of the 32 Verified jumps certify at $b=0$, and at most one at $b=8$, the latter only under an assumption ($D_j\ge-0.05$) that 30 of the 32 jumps violate in their own data. On Multilingual (41 repositories, 3 jumps), one jump certifies at $b=0$ under $D_j\ge-0.25$ or under the $t$-test, and none at $b=8$. The repository-level negative therefore does not hinge on the distribution-free worst case. The gains of records are small, they vary across repositories, and 12 repositories do not resolve them under any of these assumptions once selection is charged.

\paragraph{What the assumption means, and pooling small repositories.} The assumption bounds the per-repository \emph{sample} mean difference, which is what the product certificate uses. For Verified's smallest repositories (\texttt{flask}: 1 task, \texttt{seaborn}: 2, \texttt{requests}: 8) it is close to a statement about single tasks, and these repositories hold the minimum of $D_j$ for 13 of the 32 jumps. Merging every repository with fewer than 10 tasks into one environment (Verified: $n=10$; Lite: $n=7$; Multilingual: $n=12$) makes the assumption about larger samples. With this pooling no jump on any split certifies at $b=8$ under any $c$ or under the $t$-test; at $b=0$, Verified has 1 jump under $D_j\ge-0.1$ (13 jumps consistent with it), 3 under $D_j\ge-0.05$ (3 consistent) and 5 under the $t$-test (script option \texttt{--pool-small}; \texttt{results/robustness/bounded\_downside\_summary\_pooled.md}).

\paragraph{Weighting and random effects.} The repository-level estimand weights repositories equally, so \texttt{flask} (1 task) counts as much as \texttt{django} (231). Weighting by task count makes a repository-level claim harder, not easier: Kish's effective number of repositories, $(\sum_jm_j)^2/\sum_jm_j^2$, is 3.9 on Verified, 4.3 on Lite and 30.7 on Multilingual \citep{kish1965survey}. A parametric alternative down-weights small repositories by their sampling variance. We fit the normal random-effects model $D_j\sim\mathcal N(\mu,\tau^2+v_j)$ with $v_j=s_j^2/m_j$, where $s_j^2$ is the within-repository variance of the paired task differences (pooled over repositories when $m_j<5$), estimate $\tau^2$ by DerSimonian--Laird \citep{dersimonian1986meta} and bound $\mu$ with the Hartung--Knapp $t$ interval on $k-1$ degrees of freedom \citep{hartung2001refined}, at level $\delta2^{-b}$. On Verified this certifies 5 of the 32 jumps at $b=0$, 1 at $b=8$ and none at $b=16$; on Lite 4, 0 and 0; on Multilingual 1, 0 and 0. The jump certified at $b=8$ (\texttt{20240402\_sweagent\_claude3opus} over \texttt{20240402\_rag\_claude3opus}, bound $+0.3$ points) is the one the 5-point bounded-downside assumption also certifies. The median estimate of $\tau^2$ is 0.001, so with 12 repositories the model is close to a fixed-effect, task-weighted analysis; it is not valid over Model~C (\texttt{robustness/random\_effects.py}; \texttt{results/robustness/random\_effects\_summary.md}).

\subsection{What a $t$-test costs}\label{app:ttest}

The $t$-test on $D_1,\dots,D_n$ is not valid over Model~C: if environments gain $g$ with probability $1/(1+g)$ and lose everything otherwise, the true gain is zero and a sample without a loss looks like a certain win. At $g=0.1$ and $n=12$ the one-sided test at nominal level $0.05$ then rejects with probability $0.32$. Such a law is extreme, so we measured the error on differences that occur (exploratory; \texttt{swebench\_audit/robustness/t\_test\_size.py}, \texttt{t\_test\_size\_tail.py} and \texttt{alfworld\_menu\_v5/harness/price\_of\_validity.py}).

\paragraph{SWE-bench differences.} There are 2{,}036 ordered pairs of Verified submissions whose resolution rates differ by at most 2 points. For 1{,}000 random ones we took the 12 repository differences, subtracted their mean, so that the null holds exactly for the centred values, and drew $n$ values with replacement, 400{,}000 times for $n=12$ and 20{,}000 times otherwise. \cref{tab:ttest} gives the rejection rate divided by the nominal level $0.05\cdot2^{-b}$. The average is driven by a minority of pairs whose differences are skewed by a large loss on one repository: the median pair has a ratio near or below one at every setting, and at $n=12$ and $b=8$ 39\% of pairs exceed twice the nominal level and 29\% exceed ten times the level. A user of the test does not know which kind of pair they have. The smallest repositories (\texttt{flask}, \texttt{seaborn}, \texttt{requests}; 11 tasks together) account for part of the effect; merging them leaves a ratio of 19 at $n=12$ and $b=8$. At that nominal level ($2\times10^{-4}$) 400{,}000 draws give 78 expected rejections per pair. The rows for $n=41$ and 72 have only about four, so there the averages are informative and the shares of pairs at $b=8$ are inflated by simulation noise.

\begin{table}[H]
\centering
\caption{Rejection rate of the one-sided $t$-test on centred SWE-bench differences, divided by its nominal level $0.05\cdot2^{-b}$: average over 1{,}000 pairs (share of pairs above 2 in parentheses). $n$ environments drawn with replacement.}
\label{tab:ttest}
\small
\begin{tabular}{@{}llrrr@{}}
\toprule
Repositories & $n$ & $b=0$ & $b=4$ & $b=8$ \\
\midrule
all 12 & 12 & 1.6 (30\%) & 7.6 (38\%) & 44 (39\%) \\
 & 41 & 1.1 (9\%) & 2.7 (38\%) & 17 (43\%) \\
 & 72 & 1.1 (0\%) & 1.9 (35\%) & 7.5 (42\%) \\
fewer than 10 tasks merged & 12 & 1.3 (16\%) & 4.2 (37\%) & 19 (42\%) \\
 & 41 & 1.1 (1\%) & 1.9 (31\%) & 6.8 (42\%) \\
 & 72 & 1.0 (0\%) & 1.4 (23\%) & 3.5 (38\%) \\
\bottomrule
\end{tabular}
\end{table}

\paragraph{ALFWorld differences.} The same check on the nine runs of \cref{app:a5}, with 72 centred scene differences per run and 200{,}000 draws, gives an average ratio of 0.8 to 1.0 at every $n\in\{12,72\}$ and $b\in\{0,4,8\}$. The largest ratio over runs at $n=72$ is 1.1, 1.4 and 2.0 at $b=0$, 4 and 8. The product bet never exceeded its level in any of these checks, as \cref{thm:B1} guarantees.

\paragraph{Power.} \cref{tab:a5tests} gives every environment-level certificate for the nine ALFWorld selections. On random subsets of 12 scenes, with the configuration re-selected by each test and 4 bits charged, the $t$-test certifies in 72\% (7B), 70\% (14B) and 12\% (32B) of 6{,}000 subsets per agent, and the product bet in none. The gap between the two is the price of doing without a distributional assumption. It closes as $n$ grows: at 48 scenes both certify all subsets for the 7B and 14B agents, and the $t$-test keeps an advantage only for the 32B agent (92\% against 6\%).

\begin{table}[H]
\centering
\caption{Environment-level certificates for the nine ALFWorld selections at 4 bits (gains and bounds in points; 72 scenes). A bound certifies if positive; the evidence of the product bet and of the $t$-test (minus the base-2 logarithm of its $p$-value) certifies from 8.32 bits. Only the betting bound was registered for the primary endpoint. The kl column is the bound of \cref{thm:env}; the registered analysis reported a looser form with $\ln(2\sqrt n/\delta)$ in place of $\ln(1/\delta)$ (\cref{tab:a5runs}).}
\label{tab:a5tests}
\small
\begin{tabular}{@{}lrrrrrrrr@{}}
\toprule
 & & & \multicolumn{3}{c}{distribution-free bounds} & product bet & \multicolumn{2}{c}{$t$-test} \\
\cmidrule(lr){4-6}\cmidrule(lr){8-9}
Agent & seed & gain & kl & emp.\ Bernstein & betting & (bits) & (bits) & bound \\
\midrule
7B & 0 & 25.2 & $-$14.6 & $-$29.1 & +10.4 & 20.4 & 34.7 & +15.9 \\
7B & 1 & 25.9 & $-$13.9 & $-$27.1 & +11.7 & 21.9 & 41.7 & +17.6 \\
7B & 2 & 27.3 & $-$12.5 & $-$26.8 & +12.5 & 22.5 & 39.3 & +18.1 \\
14B & 0 & 32.2 & $-$7.6 & $-$21.2 & +17.3 & 27.0 & 52.5 & +23.6 \\
14B & 1 & 27.5 & $-$12.3 & $-$27.1 & +12.3 & 22.1 & 37.5 & +18.0 \\
14B & 2 & 21.9 & $-$17.9 & $-$31.8 & +7.6 & 17.8 & 30.8 & +13.1 \\
32B & 0 & 12.7 & $-$26.7 & $-$40.1 & $-$0.3 & 10.0 & 15.8 & +4.6 \\
32B & 1 & 9.5 & $-$29.8 & $-$40.7 & $-$2.4 & 8.0 & 15.7 & +3.4 \\
32B & 2 & 11.1 & $-$28.3 & $-$41.8 & $-$1.9 & 8.4 & 12.8 & +2.9 \\
\midrule
certified & & & 0/9 & 0/9 & 6/9 & 8/9 & 9/9 & 9/9 \\
\bottomrule
\end{tabular}
\end{table}

\section{The additive term binds every certifier}\label{app:anycert}

A \emph{certifier} for $K$ candidates is a measurable map $(\text{data},U)\mapsto(\hat\jmath,L)$ with $U$ independent randomness. It is \emph{$\delta$-valid over Model~C} if $\Pr(\muenv(h_{\hat\jmath})\ge L)\ge1-\delta$ on every instance. No other structure is assumed.

\begin{lemma}[Mixture domination]\label{lem:mixdom}
Let $Q_0=qQ_++(1-q)Q_-$ with $q\in(0,1]$ be laws of one environment's data for one candidate. Under $P_0$, candidates are independent and candidate $\ell$'s environments are i.i.d.\ $Q_0$; $P_\ell$ replaces them by i.i.d.\ $Q_+$. Then $dP_\ell/dP_0\le q^{-n}$.
\end{lemma}
\begin{proof}
$Q_0\ge qQ_+$, so $dQ_+/dQ_0\le1/q$; the likelihood ratio is a product of $n$ such factors, and $U$ has the same law under both.
\end{proof}

\paragraph{Construction.} Fix $p\in(0,1)$, $\varepsilon\in(0,1-p]$ and $K=2^k$. Let $Q_+$ be any law of an environment's task data with environment mean $p+\varepsilon$: deterministic scores, i.i.d.\ $\mathrm{Bern}(p+\varepsilon)$ outcomes, or any $(\sigma^2,\rho,m)$ structure. Fix also a downside $r\in(0,p]$. Let $Q_-$ give score $p-r$ on every task, and let $q=r/(r+\varepsilon)$.
\begin{itemize}
\item Under $P_0$, every (environment, candidate) pair independently draws $Q_+$ with probability $q$ and $Q_-$ otherwise, so every candidate has $\muenv=q(p+\varepsilon)+(1-q)(p-r)=p$, and no environment mean falls below $p-r$ (for $Q_+$ with environment mean $p+\varepsilon$).
\item Under $P_\ell$, candidate $\ell$ always draws $Q_+$, so $\muenv(\ell)=p+\varepsilon$.
\end{itemize}

\begin{theorem}[\cref{thm:anycert}, full statement]\label{thm:A5}
Every $\delta$-valid certifier satisfies
\[
\textstyle\sum_{\ell=1}^KP_\ell(L>p,\hat\jmath=\ell)\le\delta(1+\varepsilon/r)^n.
\]
If $\frac1K\sum_\ell P_\ell(L>p)\ge1-\beta$, then
\[
n\log_2(1+\tfrac\varepsilon r)\ge k+\log_2\tfrac1\delta-\log_2\tfrac1{1-\beta-\delta\ind[K\ge2]},
\]
and in particular $\varepsilon\ge r\,(k\ln2+\ln\frac1\delta-\ln\frac1{1-\beta-\delta})/n$. The Occam product certificate $L_h=(\delta\pi(h)\prod_jZ_j(h))^{1/n}$ is valid over Model~C. With a uniform prior, $r=p$ and deterministic $Q_+$, it certifies the needle with probability one whenever $n\log_2(1+\varepsilon/p)>k+\log_2\frac1\delta$.
\end{theorem}
\begin{proof}
Let $S=\{L>p\}$.
\begin{itemize}
\item At $P_0$ every mean is $p$, so $P_0(S)\le\delta$.
\item The events $\{S,\hat\jmath=\ell\}$ are disjoint, so \cref{lem:mixdom} gives $\sum_\ell P_\ell(S,\hat\jmath=\ell)\le q^{-n}P_0(S)\le q^{-n}\delta$.
\item Under $P_\ell$, $\{S,\hat\jmath\ne\ell\}$ is a validity failure, so $P_\ell(S,\hat\jmath=\ell)\ge P_\ell(S)-\delta\ind[K\ge2]$. Average over $\ell$ and take $\log_2$.
\item \emph{Achievability.} $\E\prod_jZ_j=\mu^n$ by independence across environments. Markov's inequality gives $\Pr(\prod_jZ_j>\mu^n/\alpha)\le\alpha$, and $L_h>\mu$ iff $\prod_jZ_j>\mu^n/\alpha$. A union bound over $h$ gives validity. Under $P_\ell$, $\prod_jZ_j(\ell)=(p+\varepsilon)^n$.\qedhere
\end{itemize}
\end{proof}

\begin{corollary}[Implied prior]\label{cor:implied}
For any $\delta$-valid certifier, $\hat\pi(\ell)=P_0(L>p,\hat\jmath=\ell)/\delta$ satisfies $\sum_\ell\hat\pi(\ell)\le1$ and $P_\ell(L>p,\hat\jmath=\ell)\le\delta\hat\pi(\ell)(1+\varepsilon/r)^n$. Power $1-\beta_\ell$ at needle $\ell$ therefore requires $n\log_2(1+\varepsilon/r)\ge\log_2\frac1{\hat\pi(\ell)}+\log_2\frac1\delta-\log_2\frac1{1-\beta_\ell-\delta}$.
\end{corollary}

\begin{corollary}[Rates for all certifiers]\label{cor:allrates}
For needle parameters $(p,\sigma^2,\rho,m)$, every $\delta$-valid certifier with average power $1-\beta$ over $2^k$ needles needs
\[
\varepsilon\ge\max\Big\{\sqrt{\sigma^2D_{\rm eff}\Lambda_k/(C_pN)},\ p\big(2^{(k+\log_2\frac1\delta-\log_2\frac1{1-\beta-\delta})/n}-1\big)\Big\},
\]
where the first term is from \cref{thm:A2}, within its range. With \cref{thm:A1}(b), the environment-level rate $\Theta(\sqrt{\sigma^2D_{\rm eff}b/N}+b/n)$ holds over all certifiers.
\end{corollary}

\begin{corollary}[Pairs]\label{cor:pairsany}
Use $K$ disjoint pairs $(A_\ell,B_\ell)$. Take $Q_+$: $A$ solves a fraction $\varepsilon$ of the tasks and $B$ none. Take $Q_-$: $A$ fails and $B$ solves every task. Then $q=1/(1+\varepsilon)$, and binary outcomes are allowed. Every certifier that is $\delta$-valid for $\Denv$ and has average power $1-\beta$ needs
\[
n\log_2(1+\varepsilon)\ge k+\log_2\tfrac1\delta-\log_2\tfrac1{1-\beta-\delta}.
\]
At $\varepsilon=1$ and $\beta=0$ this gives $k\le7.75$ bits at $n=12$ and $36.75$ at $n=41$.
\end{corollary}

\begin{remark}[What the term measures]
The additive term is the downside $r$ times $(b\ln2+\ln\frac1\delta)/n$. The bound is a statement about the instances constructed above. It does not hold for an arbitrary null and an arbitrary better candidate. Let all candidates score exactly $p=0.5$ except one that scores $0.8$ everywhere, with $n=12$ and $k=8$: the certifier that certifies candidate $\ell$ only if it scores $0.8$ in every environment and all others score $0.5$ has power one and is wrong with probability at most $0.625^{12}+0.375^{12}=0.004$ on every instance of Model~C, although $n\log_2(1+\varepsilon/p)=8.1$ is below $k+\log_2\frac1\delta=12.3$. Under a Gaussian model with known variance, the Bonferroni $z$-certificate has no additive term. The term therefore reflects validity over the nonparametric Model~C, which allows rare environments where the candidate fails completely; it is not an artifact of Occam certificates. The statements are minimax over needles; per-observation statements for arbitrary certifiers are false (\cref{prop:B5sep}).
\end{remark}

\paragraph{Numerical check.} At $r=p=\frac12$ and $\beta=0$ we took $n\in\{12,41,100,500\}$ and $k\in\{0,4,8,15,30\}$.
\begin{itemize}
\item The converse threshold and the product certificate's threshold agree within $1.2\%$; for example $0.1150$ against $0.1158$ at $n=41$, $k=8$. Chernoff--kl needs $0.3110$ there.
\item At $n=12$ and $k\ge8$, no certifier can certify any needle with $p+\varepsilon\le1$.
\item The change-of-measure step holds with equality for the instance-specific \v{S}id\'ak certifier; the closed form and $2\times10^4$ Monte Carlo replications agree within 3 s.e.
\item On SWE-bench geometry ($n=12$, $m=42$, $\rho=0.036$, $k=8$, power $\frac12$), the additive lower bound is $0.453$ against $0.057$ for the variance lower bound.
\end{itemize}

\section{Heterogeneous repository gains}\label{app:hetero}

Let $D_j\in[-1,1]$ be i.i.d.\ per-environment differences, let $H_0:\Denv\le0$, and let $G$ be a gain law on $(-1,1]$ with $\E_GD>0$. Define
\[
\lambda^*=\arg\max_{\lambda\in[0,1]}\E_G\ln(1+\lambda D)>0,\qquad S_n=\sum_j\ln(1+\lambda^*D_j).
\]
In particular $\lambda^*=1$ iff $\E_G[D/(1+D)]\ge0$, for example when $G\ge0$.

\begin{lemma}[Kelly projection]\label{lem:kelly}
$F^*_G(dx)=G(dx)/(1+\lambda^*x)+w\,\delta_{-1}(dx)$, with $w=1-\E_G[1/(1+\lambda^*D)]$, is a probability law on $[-1,1]$ with mean $0$, and $dG/dF^*_G=1+\lambda^*x$ on $\mathrm{supp}\,G$.
\end{lemma}
\begin{proof}
\emph{Case $\lambda^*<1$.} The first-order condition $\E_G[D/(1+\lambda^*D)]=0$ gives mass $\E_G[1/(1+\lambda^*D)]=1$ (so $w=0$) and mean $0$.

\emph{Case $\lambda^*=1$.} KKT gives $w=\E_G[D/(1+D)]\ge0$. The mass is $\E_G[\frac1{1+D}+\frac D{1+D}]=1$ and the mean is $\E_G[\frac D{1+D}]-w=0$.
\end{proof}

For $G=\delta_\varepsilon$, $F^*_G$ is the instance of \cref{thm:B1}(iii).

\begin{theorem}[\cref{thm:hetero}, full statement]\label{thm:B4}
Let $T$ be any test of $H_0$, valid at level $\alpha$ over Model~C; it may be randomized, non-monotone and use full observations.
\begin{enumerate}
\item[(a)] $\alpha\ge\E_G[T\,e^{-S_n}]$.
\item[(b)] If $P_G(T=1)\ge1-\beta$, then $\alpha\ge A_\beta=\min\{\E_G[\varphi e^{-S_n}]:0\le\varphi\le1,\E_G\varphi\ge1-\beta\}\ge\sup_\eta\eta e^{-s_{\beta+\eta}}$, where $s_q$ is the lower $q$-quantile of $S_n$.
\item[(c)] The product test $\ind\{\prod_j(1+\lambda^*D_j)\ge1/\alpha\}$ is valid and has power $\ge1-\beta$ iff $\ln\frac1\alpha\le s'_\beta=\sup\{s:P_G(S_n\ge s)\ge1-\beta\}$. The mixture $\int_0^1\prod_j(1+\lambda D_j)\,\mathrm{Beta}(\frac12,\frac12)(d\lambda)$ is valid and loses at most $\frac12\log_2(n+1)+1$ bits against the best fixed $\lambda$ on every sample \citep{cover1996universal}.
\item[(d)] $0\le\log_2\frac1{A_\beta}-\frac{s'_\beta}{\ln2}\le\min_\eta\big[\frac{s_{\beta+\eta}-s'_\beta}{\ln2}+\log_2\frac1\eta\big]$. For constant gains the gap is $\log_2\frac1{1-\beta}$. If $\mathrm{Var}\ln(1+\lambda^*D)>0$, it is $\frac12\log_2n+O(1)$ by Berry--Esseen.
\end{enumerate}
\end{theorem}
\begin{proof}
(a) Let $P$ be an instance of Model~C under which $D_j$ has law $G$, and let $y_{ji}=Y_{ji}(A)-Y_{ji}(B)\in[-1,1]$, so that $D_j=m_j^{-1}\sum_iy_{ji}$. It suffices to find an instance $P_0$ of Model~C with $\Denv=0$ whose law for one environment, restricted to $\{D_j\in\mathrm{supp}\,G\}$, is at least $(1+\lambda^*D_j)^{-1}$ times that of $P$. Then $\alpha\ge P_0(T=1)\ge\E_P[T\prod_j(1+\lambda^*D_j)^{-1}]$. If scores are constant within environments, such as $(Y(A),Y(B))=(D^+,D^-)$, $P_0$ is $F^*_G$ of \cref{lem:kelly}. In general the weighted law must again consist of tasks that are i.i.d.\ given the environment. For $m$ tasks with differences $y_1,\dots,y_m$ and mean $D>-1$,
\[
\frac1{1+\lambda D}=\frac m{m+\lambda\sum_iy_i}=\int_0^1m\,t^{m-1}\prod_{i=1}^mt^{\lambda y_i}\,dt .
\]
For an environment $e$ with task law $T_e$ let $M_e(t)=\E_{T_e}t^{\lambda^*y}$, and let $T_{e,t}$ be $T_e$ reweighted by $t^{\lambda^*y}/M_e(t)$. The weighted law is the mixture over $(e,m)$ and $t\in(0,1)$, with density $m\,t^{m-1}M_e(t)^m$ in $t$, of environments whose $m$ tasks are i.i.d.\ from $T_{e,t}$. These are environments of Model~C. Their total mass is $\E_G[1/(1+\lambda^*D)]=1-w$. Give the remaining mass $w$ to environments in which $A$ fails and $B$ solves every task. By \cref{lem:kelly} the resulting law of $D_j$ is $F^*_G$, which has mean $0$. Since $D_j$ is unbiased for the gain of its environment given $(E_j,m_j)$, $\Denv=0$ under $P_0$.

(b) $\varphi=\E[T\mid D]$ is feasible. For feasible $\varphi$, $\E[\varphi e^{-S}]\ge e^{-s_{\beta+\eta}}(\E\varphi-P(S>s_{\beta+\eta}))\ge\eta e^{-s_{\beta+\eta}}$.

(c) Under $H_0$, $\E\prod_j(1+\lambda D_j)\le1$ for every $\lambda\in[0,1]$, so Markov's inequality applies; mixtures preserve this. The regret bound is that of the universal portfolio for two assets, with returns $1$ and $1+D_j$.

(d) Combine (b) and (c).
\end{proof}

\begin{remark}[Binary outcomes]
With pass/fail outcomes, $G$ is the law of the observed difference $D_j$ of sample means, not of the latent gain $g_E$ of the environment. Sampling noise within environments lowers $\kappa$: by Jensen's inequality $\E\log_2(1+\lambda D_j)\le\log_2(1+\lambda g_{E_j})$ given the environment. We checked the construction in (a) by enumeration on three instances with pass/fail outcomes and $m\in\{3,4\}$ tasks: the likelihood ratio holds to $10^{-11}$ and the null gain is zero to $10^{-8}$.
\end{remark}

\paragraph{Numerical check (exact enumeration).} We used six gain laws (constant, two-point, a SWE-like profile with mean gain $0.11$, skewed, and two mixed-sign laws), $n\in\{12,41,100\}$ and $\beta\in\{0.5,0.2\}$.
\begin{itemize}
\item $F^*_G$ has mass $1$ and mean $0$ (to $5\times10^{-11}$).
\item The change-of-measure identity holds to $2\times10^{-17}$, and the product test is valid under $F^*_G$.
\item The gap between converse and product is $0.32$--$3.44$ bits, always below the bound in (d). The universal mixture loses at most $3.35$ bits, within its regret bound.
\item For the SWE-like law at $n=12$, no certifier has median power even at $b=0$: the converse budget is $-1.23$ bits.
\end{itemize}

\begin{theorem}[Pointwise budget, monotone permutation-invariant tests]\label{thm:B5}
For $d\in[0,1]^n$ let $U(d)=\{x:x_{(i)}\ge d_{(i)}\ \forall i\}$ and $\alpha^*(d)=\sup_{F\in H_0}F^{\otimes n}(U(d))$.
\begin{enumerate}
\item[(a)] A deterministic, coordinatewise nondecreasing, permutation-invariant, $D$-measurable test that is valid at level $\alpha$ and certifies at $d$ has $\alpha\ge\alpha^*(d)$; the test $\ind_{U(d)}$ attains this.
\item[(b)] The supremum may be restricted to $F$ supported on $\{-1\}\cup\{d_j\}$.
\item[(c)] $\sum_j\log_2(1+d_j)\le\log_2\frac1{\alpha^*(d)}\le\sum_j\log_2(1+d_j)+\Gamma^*(d)$. Here, with $a_j=\log_2(1+d_{(j)})$ in increasing order,
\[
\Gamma^*(d)=\min_{\mathcal B}\sum_{B\in\mathcal B}\Big[\sum_{j\in B}(a_{\max B}-a_j)-\log_2\tfrac{|B|^{|B|}}{|B|!}\Big]+\log_2\tfrac{n^n}{n!},
\]
the minimum running over partitions into consecutive blocks.
\end{enumerate}
In particular $\Gamma^*(d)\le n\log_2(1+\max_jd_j)-\sum_j\log_2(1+d_j)$, and $\Gamma^*(d)=0$ for constant $d$.
\end{theorem}
\begin{proof}
(a) Monotonicity and permutation invariance force certification on $U(d)$, which is itself a permutation-invariant up-set.

(b) Rounding atoms down to the grid lowers the mean and preserves every count $\#\{X\ge d_{(i)}\}$.

(c) \emph{Lower bound.} $U(d)\subseteq\{\prod(1+x_j)\ge\prod(1+d_j)\}$; apply Markov's inequality.

(c) \emph{Upper bound.} Round each block up to its maximum to obtain $d'\ge d$, so that $U(d')\subseteq U(d)$. Put atoms $w_v=k'_v/(n(1+v))$ at the block values and the remaining mass at $-1$; this law has mean $0$. The type class of $d'$ has probability $\frac{n!}{\prod_vk'_v!}\prod_v(k'_v/n)^{k'_v}\prod_j(1+d'_j)^{-1}$. The resulting cost is additive over blocks, so the minimum is an $O(n^2)$ dynamic program.
\end{proof}

\begin{proposition}[Separating example]\label{prop:B5sep}
The test $\ind\{D=d\}$ is valid at level $\prod_v(k_v/n)^{k_v}\prod_j(1+d_j)^{-1}$, where $k_v$ are the multiplicities of the values of $d$; this is $n^{-n}\prod_j(1+d_j)^{-1}$ for distinct values. Its permutation-invariant version is valid at $\frac{n!}{\prod k_v!}\prod_v(k_v/n)^{k_v}\prod_j(1+d_j)^{-1}$. Both exceed the product budget, by up to $n\log_2n$ and $\log_2(n^n/n!)$ bits respectively, and both have zero power against continuous alternatives. Without monotonicity, no pointwise characterization in terms of $\sum_j\log_2(1+d_j)$ holds.
\end{proposition}
\begin{proof}
Maximize $\prod_vw_v^{k_v}$ subject to $\sum_vw_v(1+v)\le1$ (the mean constraint, with the remaining mass at $-1$). The maximizer is $w_v=k_v/(n(1+v))$.
\end{proof}

\paragraph{Numerical check ($n=12$).} For 10 non-constant $d$, the tuned monotone test exceeded the product certificate by $0.94$--$1.63$ bits, always below $\Gamma^*(d)$ ($1.38$--$3.90$). The previous cap $n\log_2(1+\max d)$ exceeded $\log_2(1/\alpha^*(d))$ by $1.71$--$10.06$ bits.

\begin{proposition}[Binary single-run outcomes]\label{prop:B6}
With binary outcomes and cluster size $m$, let $T$ be a coordinatewise nondecreasing $D$-measurable test, valid at level $\alpha$, that certifies at $\varepsilon\mathbf1$ with probability $\gamma$. Then $\alpha\ge\gamma c_m(\varepsilon)^n$, where
\[
c_m(\varepsilon)=\max_{g\in[\varepsilon,1]}\frac{\Pr(\mathrm{Bin}(m,g)\ge\lceil\varepsilon m\rceil)}{1+g}\ge\frac{1-\eta}{1+\varepsilon+\sqrt{\ln(1/\eta)/(2m)}}
\]
for every $\eta\in(0,1)$. At $\varepsilon=1$, $c_m=\frac12$ exactly, so \cref{prop:imposs} is exact with binary outcomes.
\end{proposition}
\begin{proof}
Use two environment types. With probability $1/(1+g)$, $B$ fails every task and $A$ solves a fraction $g$ of them. Otherwise $A$ fails and $B$ solves every task. Then $\Denv=0$. When all environments are of the first type and $\bar A_j\ge\varepsilon$, we have $D\ge\varepsilon\mathbf1$, and the monotone test certifies with probability at least $\gamma$. The lower bound on $c_m$ follows from Hoeffding's inequality.
\end{proof}
At $n=12$ and $m=42$, the loss relative to fractional scores is $1.92$, $2.33$ and $2.32$ bits for $\varepsilon=0.5$, $0.25$ and $0.1$; at $m=500$ it is $0.66$--$0.78$ bits.

\section{Check of the Maurer--Pontil step in \cref{thm:A1}(c)}\label{app:mpcheck}

\citet[Thm.~10, eq.~(4)]{maurer2009empirical}: for $n\ge2$ and independent $X_i\in[0,1]$,
\[
\Pr\big(\sqrt{V_n}>\sqrt{\E V_n}+\sqrt{2\ln(1/\delta)/(n-1)}\big)\le\delta.
\]
This is the bound used in \cref{thm:A1}(c), with the same constant. The derivation runs as follows.
\begin{itemize}
\item $Z=nV_n$ satisfies the self-bounding conditions with $a=n/(n-1)$. This uses their Corollary~9, from the identity $g(X,Y)+g(Y,X)=(X-Y+1)(Y-X+1)(Y-X)^2$.
\item The upper tail of the self-bounding inequality \citep[Thm.~7]{maurer2009empirical}; see also \citet{boucheron2013concentration}, gives $\Pr(V_n-\E V_n>s)\le\exp(-(n-1)s^2/(2\E V_n+s))$.
\item Solving gives $s\le\sqrt{2\E V_n\ln(1/\delta)/(n-1)}+\ln(1/\delta)/(n-1)$, hence $V_n\le(\sqrt{\E V_n}+\sqrt{L/(2(n-1))})^2+L/(2(n-1))$ with $L=\ln(1/\delta)$.
\item Two applications of $\sqrt{a+b}\le\sqrt a+\sqrt b$ give eq.~(4).
\end{itemize}
In \cref{thm:A1}(c) the $Z_j(h^\star)$ are i.i.d.\ in $[0,1]$, so $\E V_n=\mathrm{Var}(Z(h^\star))$, and the statement stands unchanged. For differences $D\in[-1,1]$, apply the bound to $(1+D)/2$.

\emph{Numerical check.} We used eight laws, $n\in\{2,\dots,200\}$, $\beta\in\{0.1,0.05,0.01\}$ and $2\times10^5$ replications per setting. Neither (3) nor (4) was ever exceeded in the 144 settings; the empirical $(1-\beta)$-quantile of $\sqrt{V_n}-\sigma$ was at most $0.32$ times the radius. The power bound (A.3) failed at most $4.3\times10^{-4}$ of the time, against the allowed $2\beta$.

\section{Full sample or sealed holdout}\label{app:holdout}

A holdout selects on $(1-\phi)N$ pre-registered tasks and certifies on $\phi N$ at zero bits; the full sample uses all $N$ and pays $b$ bits.

\begin{proposition}[Break-even at equal observed success]\label{prop:split}
At equal observed success $x\in(0,1]$, the full-sample certificate is at least the holdout certificate iff $b\le b^*=(\ell(\phi N)/\phi-\ell(N))/\ln2$, where $\ell(m)$ is $\ln(1/\delta)$ for Chernoff--kl and $\ln(2\sqrt m/\delta)$ for PAC-Bayes-kl. At $\phi=\frac12$, $\delta=0.05$: $b^*=4.32$ bits (Chernoff--kl), $8.80$--$10.97$ bits (PAC-Bayes-kl, $N=500$ to $10^4$) and $2.36$--$2.72$ bits for exact tails at $x=0.6$ ($N=100$ to $10^4$).
\end{proposition}

\begin{proposition}[When a sealed holdout wins]\label{prop:holdout}
With the paired sign certificate and no losses to the baseline, the full sample certifies iff $n_{10}\ge\lceil b+\log_2\frac2\delta\rceil$. At half the tasks held out and power $\frac12$, and if the holdout selects the same system, the full sample is at least as powerful as the holdout exactly when $b\le5.68$ bits in the Poisson limit and $b\le3.17$ bits in the Gaussian limit.
\end{proposition}
On SWE-bench Verified the full-sample certificate of a single submission beats a 50/50 holdout for 77.6\% of submissions at $b=0$ and 12.7\% at $b=8$ (means over 500 random splits that all submissions share; the range over splits is wide, \cref{tab:holdout}).

\paragraph{Protocols.}
\begin{itemize}
\item $\mathsf H_\phi$ selects on $(1-\phi)N$ tasks and certifies on a sealed, pre-registered fraction $\phi$ at $0$ bits (\cref{thm:C3} with $r=1$). It is valid for \emph{any} search.
\item $\mathsf F_b$ selects and certifies on all $N$ tasks, charging $b$ bits under a prior fixed in advance. It is valid only if such a prior exists; when none does, only $\mathsf H_\phi$ is valid.
\end{itemize}
Both use the paired sign certificate: the exact conditional test of $\theta=p_{10}/(p_{10}+p_{01})>\frac12$ at level $\alpha/2$, which is the sign claim of the McNemar gain bound (\cref{cor:mcnemargain}(i)). Write $c=\log_2(2/\delta)$.

\begin{theorem}[Clean wins]\label{thm:D1}
Under Model~T with $n_{01}=0$:
\begin{enumerate}
\item[(a)] $\mathsf F_b$ certifies iff $n_{10}\ge k_F=\lceil b+c\rceil$, and $\mathsf H_\phi$ certifies iff $n^H_{10}\ge k_H=\lceil c\rceil$.
\item[(b)] Over a uniformly random seal, $n^H_{10}\sim\mathrm{Hyp}(N,n_{10},\phi N)$ given the data.
\item[(c)] If $p_{01}=0$ and $Np_{10}=\lambda$ with $N\to\infty$, power $1-\beta$ requires $\lambda\ge G^{-1}_{k_F}(1-\beta)$ for $\mathsf F_b$ and $\lambda\ge G^{-1}_{k_H}(1-\beta)/\phi$ for $\mathsf H_\phi$, where $G_k$ is the $\mathrm{Gamma}(k,1)$ CDF. Hence $\mathsf F_b$ is at least as powerful iff $\lceil b+c\rceil\le k^*(\phi,\beta)=\max\{k:G_k^{-1}(1-\beta)\le G^{-1}_{\lceil c\rceil}(1-\beta)/\phi\}$.
\end{enumerate}
\end{theorem}
\begin{proof}
(a) With $n_{01}=0$ the conditional test rejects iff $2^{-n_{10}}\le\alpha/2$. (b) The seal is exchangeable. (c) $\Pr(\mathrm{Poi}(\lambda)\ge k)=G_k(\lambda)$, and Poisson thinning gives the holdout count.
\end{proof}
At $\delta=0.05$ the break-even $b^*=k^*-c$ is $5.68$, $6.68$ and $7.68$ bits at $\phi=\frac12$ for $\beta=0.5,0.2,0.1$, and $13.68$, $16.68$ and $18.68$ bits at $\phi=0.3$. Exact binomial power at $N\in\{541,2000,10^4\}$ reproduces these values.

\emph{Pilot geometry} (v2; $N=541$, $\phi N=268$).
\begin{itemize}
\item At $3.585$ bits, $k_F=9$ and $k_H=6$. The clean-win rate needed for 50\% (80\%) power is $1.60\%$ ($2.10\%$) for the full pool, against $2.11\%$ ($2.93\%$) for the holdout.
\item With exactly 9 clean wins in the pool, the holdout certifies in $24.3\%$ of seals.
\item At 331 bits the full pool needs 337 clean wins.
\end{itemize}
\emph{Replication geometry} (v3; $N=372$, $\phi N=181$).
\begin{itemize}
\item At 4 bits, $k_F=10$ and $k_H=6$. With $Np_{01}=0,1,2,3$ expected losses, the exact break-even at $\beta=\frac12$ (largest $b$ at which $\mathsf F_b$ reaches power $\frac12$ at the gain where $\mathsf H_\phi$ does) is $5.67$, $5.67$, $4.77$ and $4.41$ bits.
\end{itemize}

\begin{theorem}[Gaussian regime]\label{thm:D2}
Fix $p_d=p_{10}+p_{01}>0$, take $\Delta=\theta\sqrt{p_d/N}$, and suppose the holdout selects correctly. For any exact one-sided test whose standardized statistic is asymptotically $N(\theta,1)$, the asymptotic powers are $\bar\Phi(z_{\delta2^{-b}}-\theta)$ for $\mathsf F_b$ and $\bar\Phi(z_\delta-\sqrt\phi\theta)$ for $\mathsf H_\phi$. At the alternative where $\mathsf H_\phi$ has power $1-\beta$, $\mathsf F_b$ is at least as powerful iff
\[
b\le b^*_G(\phi,\beta)=\log_2\frac{\delta}{\bar\Phi\big((z_\delta+z_\beta)/\sqrt\phi-z_\beta\big)},
\]
which does not depend on $N$. For the $\alpha/2$ sign test, replace $\delta$ by $\delta/2$.
\end{theorem}
\begin{proof}
The holdout has power $1-\beta$ at $\sqrt\phi\,\theta=z_\delta+z_\beta$. The full sample has power at least $1-\beta$ there iff $z_{\delta2^{-b}}\le\theta-z_\beta$.
\end{proof}
Values: $b^*_G(\frac12,\cdot)=2.32/3.74/4.55$ bits for $\beta=0.5/0.2/0.1$ ($3.17/4.79/5.71$ with $\delta/2$), and $b^*_G(0.3,\frac12)=5.23$. The exact-tail break-evens of \cref{prop:split} ($2.716$, $2.504$, $2.414$, $2.363$ and $2.334$ bits at $N=10^2$ to $10^5$) converge to $2.32$. The conditional sign test at $\phi=268/541$, $\beta=\frac12$ and $p_{01}=0.15$ gives $3.56$, $3.39$ and $3.31$ bits at $N=541$, $2000$ and $10^4$, approaching $3.22$.

\begin{proposition}[When the holdout wins]\label{prop:D3}
Let $b^*(\phi,N,\beta)$ be the largest $b$ at which $\mathsf F_b$ reaches power $1-\beta$ at a gain no larger than $\mathsf H_\phi$ needs.
\begin{enumerate}
\item[(i)] $b^*$ tends to $b^*_G$ as $Np_{01}\to\infty$ and equals $k^*-c$ at $p_{01}=0$. In all 48 exact cases computed, it lies between the two.
\item[(ii)] Let $\pi_{\rm sel}$ be the probability that the holdout's search selects the target. $\mathsf H_\phi$ is strictly more powerful iff $\pi_{\rm sel}P_H+(1-\pi_{\rm sel})P_H^{\rm other}>P_F$. A sufficient condition is $b>b^*$ together with $\pi_{\rm sel}(1-\beta)>P_F$.
\item[(iii)] If $b\le b^*$, $\mathsf F_b$ is at least as powerful, and lossy holdout selection only widens its advantage (\cref{prop:splitdom}).
\item[(iv)] The hedge $\max\{L_F(\delta/2),L_H(\delta/2)\}$ costs one clean win in each protocol.
\end{enumerate}
\end{proposition}
\emph{Simulation with selection.} We used 12 configurations, the best with $(p_{10},p_{01})=(0.03,0.002)$, $N=541$ and $2\times10^4$ replications. Full-sample bound-maximization at $3.585$ bits certified in $85.1\%$ of runs, against $52.7\%$ for the holdout ($\pi_{\rm sel}=0.763$). At the 331-bit LM price the full sample never certified, while the holdout reached $93.5\%$ at twice the gain.

\section{Certification-aware search: proofs}\label{app:search}

\begin{theorem}[Certification-aware search]\label{thm:bmsel}
Let $\pi=\sum_i\lambda_i\pi_i$ mix a uniform prior over a pre-registered menu, the LLM likelihood of a diff from a default scaffold, and a code for decision transcripts of a pre-registered proposer. For bound-maximizing selection $\hat h_{\rm BM}\in\arg\max_hL(h)$ over any adaptively generated set $\mathcal V$ of visited systems, $\mu(\hat h_{\rm BM})\ge L(\hat h_{\rm BM})$ with probability at least $1-\delta$, and $\mu(\hat h_{\rm BM})\ge\sup_{h\in\mathcal V}\big[\mu(h)-\sqrt{2\mu(h)/N}\,\kappa_h\big]$ with probability at least $1-\delta-\delta'$, where $\kappa_h=\sqrt{b(h)\ln2+\ln\frac1\delta}+\sqrt{b(h)\ln2+\ln\frac1{\delta'}}$.
\end{theorem}

\paragraph{Setting.} Let $\{L_h\}$ satisfy $\Pr(\mu(h)<L_h)\le\delta\pi(h)$, let the visited set $\mathcal V$ be arbitrary and data-dependent, and let $\hat h_{\rm BM}\in\arg\max_{h\in\mathcal V}L_h$. For the kl certificate with $c_h=(b(h)\ln2+\ln(1/\delta))/N$, define
\begin{align*}
&\mathrm{Pen}_N(\mu,b;\delta,\delta')\\
&\quad=\sqrt{2\mu/N}\big(\sqrt{b\ln2+\ln(1/\delta)}+\sqrt{\ln(1/\delta')}\big).
\end{align*}

\begin{theorem}[Bound-maximizing selection]\label{thm:C1}
\begin{enumerate}
\item[(a)] $\Pr(\mu(\hat h_{\rm BM})<L_{\hat h_{\rm BM}})\le\delta$.
\item[(b)] For any data-independent $h^\star$ with $\Pr(h^\star\in\mathcal V)=1$, with probability $\ge1-\delta-\delta'$,
\begin{align*}
\mu(\hat h_{\rm BM})&\ge L_{\hat h_{\rm BM}}\\
&\ge\mu(h^\star)-\mathrm{Pen}_N(\mu(h^\star),b(h^\star);\delta,\delta').
\end{align*}
\item[(c)] With probability $\ge1-\delta-\delta'$, $\mu(\hat h_{\rm BM})\ge\sup_{h\in\mathcal V}[\mu(h)-\mathrm{Pen}_N(\mu(h),b(h);\delta,\delta'2^{-b(h)})]$.
\end{enumerate}
\end{theorem}
\begin{proof}
(a) A union bound gives the simultaneous event.

(b) $L_{\hat h}\ge L_{h^\star}$. With probability $\ge1-\delta'$, $\hp(h^\star)\ge x_0=\mu-\sqrt{2\mu\ln(1/\delta')/N}$; this follows from the lower Chernoff tail and $\kl(\mu-t\|\mu)\ge t^2/(2\mu)$. Since $x\mapsto\klinv(x,c)$ is nondecreasing and $\klinv(x,c)\ge x-\sqrt{2xc}$, we get $L_{h^\star}\ge x_0-\sqrt{2\mu c}$.

(c) Apply the lower tail at level $\delta'\pi(h)$ for every $h$ simultaneously.
\end{proof}

\begin{corollary}[Hierarchical prior]\label{cor:hier}
Let $\pi=\sum_i\lambda_i\pi_i$, with components:
\begin{itemize}
\item $\pi_1$, uniform over a pre-registered knob grid of size $K$;
\item $\pi_2(h)=P_M(s(\mathrm{diff}(h,h_0))\mid c_0)$ (\cref{def:prior});
\item $\pi_3$, a transcript code. For a pre-registered proposer $\Phi$ (query index $t$, decision prefix, independent randomness $\xi$), each prefix with $j\le K_{\max}$ improvements receives mass $1/(T_{\max}(K_{\max}+1)\binom{t-1}{j})$.
\end{itemize}
Then $\pi$ is a valid prior conditionally on $\xi$, $b(h)\le\min_i[b_i(h)+\log_2(1/\lambda_i)]$, and \cref{thm:C1} holds with this $b$. Under decision-only feedback, the system queried at step $t$ costs at most $\log_2T_{\max}+\log_2(K_{\max}+1)+\log_2\binom{t-1}{j_t}+\log_2(1/\lambda_3)$ bits. \citet[Cor.~2]{bertran2026fits} is the case of $\pi$ uniform over $V^{\le B}$. Their Cor.~3--4 is $\lambda_3=1$ restricted to checkpoints, with mass $1/(K_{\max}N_j)$ and $N_j=\binom{T_{\max}-1}{j-1}$.
\end{corollary}
\begin{proof}
The masses sum to at most 1, and $\pi_3$ is fixed given $\xi$, which is independent of the evaluation data. Moreover $\pi\ge\lambda_i\pi_i$ for each $i$. Under decision-only feedback, the realized query equals $\Phi$ evaluated at the realized prefix.
\end{proof}

\begin{theorem}[Search-dependent prior]\label{thm:C3}
Let $S_1$ and $S_2$ be independent, and let $\pi_1$ be measurable with respect to $(S_1,U)$ with $\sum_h\pi_1(h)\le1$. Then Occam certificates on $S_2$ at levels $\delta\pi_1(h)$ are simultaneously valid for all $h$. For $\pi_1=\nu\,\mathrm{Unif}(\mathcal T_r(S_1))+(1-\nu)\pi$, the cost is $b_1\le\log_2(r/\nu)$ on the top-$r$ list and $b_1\le b+\log_2(1/(1-\nu))$ everywhere.
\end{theorem}
\begin{proof}
Condition on $(S_1,U)$ and apply \cref{thm:task}.
\end{proof}

\begin{proposition}[Guarantee dominance; optimal split]\label{prop:splitdom}
Let $\ell=\ln\frac1\delta$ and $\ell'=\ln\frac1{\delta'}$, with selection-analysis levels $\ell_s$ and $\ell'_s$. Define
\begin{align*}
G_F(b)&=\frac{\sqrt{b\ln2+\ell}+\sqrt{\ell'}}{\sqrt{2N}},\\
G_S(b,\phi)&=\frac{A_1}{\sqrt{2(1-\phi)N}}+\frac{A_2}{\sqrt{2\phi N}},
\end{align*}
with $A_1=\sqrt{b\ln2+\ell_s}+\sqrt{\ell'_s}$ and $A_2=\sqrt\ell+\sqrt{\ell'}$. These are the guarantee penalties of full-sample bound-maximization and of the search/certify split, on the Pinsker scale.
(i)~$G_F(b)\le G_S(b,\phi)$ for all $b\ge0$ and $\phi\in(0,1)$. If $\delta'_s\le\frac12$, then also $G_F(b+1)\le G_S(b,\phi)$; hence a mixture prior that adds the selection code at 1 bit dominates every split.
(ii)~$\min_\phi G_S=(A_1^{2/3}+A_2^{2/3})^{3/2}/\sqrt{2N}$, attained at $\phi^*=A_2^{2/3}/(A_1^{2/3}+A_2^{2/3})$.
\end{proposition}
\begin{proof}
(i) $\sqrt{b\ln2+\ell}+\sqrt{\ell'}\le\sqrt{b\ln2}+\sqrt\ell+\sqrt{\ell'}\le A_1+A_2$, which is at most $A_1/\sqrt{1-\phi}+A_2/\sqrt\phi$. The extra bit is absorbed because $\sqrt{\ln2}\le\sqrt{\ell'_s}$.

(ii) Setting the derivative to zero gives $(\phi/(1-\phi))^{3/2}=A_2/A_1$.
\end{proof}

\paragraph{Simulations.} We used kl certificates, $\delta=0.05$ and 2000--3000 replications.
\begin{itemize}
\item \emph{Selection rules.} At $N=324$, bound-maximization under the hierarchical prior certified $0.302$ on average, against $0.307$ (knob prior only), $0.243$ (LLM prior only) and $0.121$ (argmax-$\hp$ then certify). At $N=3000$ the corresponding values were $0.377$, $0.354$, $0.377$ and $0.339$.
\item \emph{Oracle inequalities.} Both (b) and (c) held in all replications.
\item \emph{Holdout versus full sample} (256 candidates, $N=1000$). With an 8-bit prior, full-sample bound-maximization certified $0.530$, against at most $0.516$ for holdout. With a 48-bit prior it certified $0.461$, against $0.515$ for holdout. With the mixture of the 48-bit prior and the search code it certified $0.527$.
\item \emph{Split fraction.} The formula gives $\phi^*=0.451$ and $0.369$, matching the grid minimizers of $G_S$ ($0.45$ and $0.35$).
\end{itemize}

\begin{figure}[!ht]
\centering
\includegraphics[width=0.95\textwidth]{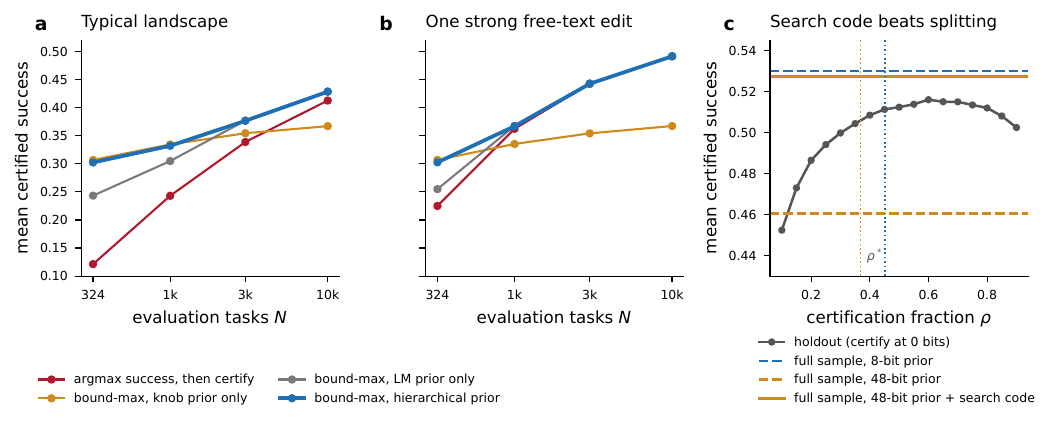}
\caption{Certification-aware search (\cref{thm:bmsel}). (a,b)~Mean certified success against the number of evaluation tasks for four selection rules: 64 knob settings (LLM cost 20--40 bits) and 200 free-text candidates (95--406 bits, the range measured in \cref{app:local}), with baseline success 0.30 and 2000 replications. In (b) one free-text edit adds $+0.25$ at 95 bits. The hierarchical prior tracks the better single code at every $N$. (c)~Holdout versus full-sample certification, with 256 candidates, $N=1000$ and 3000 replications. A 48-bit prior that does not encode the search loses to holdout; adding the 8-bit search code to the prior (mixture, \cref{prop:splitdom}) restores full-sample dominance. Dotted lines mark the guarantee-optimal $\phi^*$.}
\label{fig:theoryC}
\end{figure}

\section{Select-then-certify}
\label{app:split}

\paragraph{Proof of \cref{prop:split}.}
The holdout certificate is $L_H=\klinv(x,\ell(\phi N)/(\phi N))$ and the full-sample certificate is $L_F=\klinv(x,(b\ln2+\ell(N))/N)$. For $x\in(0,1]$, $q\mapsto\kl(x\|q)$ is continuous and strictly decreasing on $(0,x]$, from $+\infty$ to $0$, so $c\mapsto\klinv(x,c)$ is strictly decreasing. Hence $L_F\ge L_H$ if and only if $(b\ln2+\ell(N))/N\le\ell(\phi N)/(\phi N)$, which rearranges to $b\le b^*$. For Chernoff--kl, $b^*\ln2=\ln(1/\delta)(1/\phi-1)$. For PAC-Bayes-kl at $\phi=\frac12$, $b^*\ln2=2\ln\frac{2\sqrt{N/2}}\delta-\ln\frac{2\sqrt N}\delta=\ln\frac{\sqrt N}\delta$. The exact-tail values are computed numerically by solving $\mathrm{CP}^-(0.6N,N,\delta2^{-b})=\mathrm{CP}^-(0.3N,N/2,\delta)$ for $b$. \qed

\paragraph{Optimism-adjusted rule (approximation).}
When $\hat h_F$ is selected on the same data, $\hp_N(\hat h_F)$ is biased upward by the expected selection optimism $O_N=\E\hp_N(\hat h_F)-\mu(\hat h_F)$. The plug-in rule ``use the full sample iff $\klinv(\bar\mu+O_N,\frac{b\ln2+\ell(N)}N)\ge\klinv(\bar\mu,\frac{\ell(\phi N)}{\phi N})$'' has, under the approximation $\klinv(x,c)\approx x-\sqrt{2x(1-x)c}$ and with $O_N=m_{\rm eff}\sqrt{\bar\mu(1-\bar\mu)/N}$, the closed form
\[
b^*_{\rm opt}\ \approx\ \frac{\big(m_{\rm eff}/\sqrt2+\sqrt{\ell(\phi N)/\phi}\big)^2-\ell(N)}{\ln2},
\]
where $m_{\rm eff}$ is the expected maximum of the standardized candidate deviations; for $K$ independent candidates $m_{\rm eff}\approx\sqrt{2\ln K}$, and for equicorrelated candidates with correlation $r$, $m_{\rm eff}=\sqrt{1-r}\,\E\max_{j\le K}Z_j$. This ignores the difference in selection quality, which only favors the full sample. At $K=256$, $N=500$ and $\phi=\frac12$, with $\E\max=2.83$ for independent candidates, the Chernoff--kl form gives $b^*_{\rm opt}=24.2$ bits, against $\log_2K=8$. $O_N$ and $m_{\rm eff}$ are not observable from a single run; they can be estimated from the search log (for example by bootstrapping the selection), or set to $0$, which recovers \cref{prop:split}.

\begin{proposition}[Hedged certificate]\label{prop:hedge}
For any pre-registered $\phi$, $L=\max\{L_F(\delta/2),L_H(\delta/2)\}$ is a valid $(1-\delta)$ lower bound on the success of the system it certifies. It costs exactly one bit in $L_F$ and $\ln2/(\phi N)$ nats of complexity in $L_H$.
\end{proposition}
\begin{proof}
Union bound over the two failure events.
\end{proof}

\paragraph{Holdout fraction (heuristic).}
If the expected true success of a system selected on $m$ episodes is $s(m)=\mu^*-A/\sqrt m$ and the certification penalty is $B/\sqrt{\phi N}$ with $B=\sqrt{2v\ell}$, maximizing $s((1-\phi)N)-B/\sqrt{\phi N}$ gives $\phi^*=B^{2/3}/(A^{2/3}+B^{2/3})$. In simulation the best holdout fraction ranged from $0.4$ to $0.8$ depending on the candidate landscape.

\section{Numerical verification}
\label{app:sims}

All simulations use $\delta=0.05$.

\paragraph{Simulation 1: coverage under adaptive selection with clustered data.}
$K=256$ candidates ($b=8$ bits, uniform prior), argmax selection, $n\in\{12,50,200\}$ environments and about 500 tasks in total. Cluster sizes are heavy-tailed and correlated with environment difficulty. Success has logit $a_h+u_e+v_{e,h}+\tau_t$ with environment effect $u_e$ of standard deviation $\sigma_u\in\{0,0.5,1,1.5\}$, scaffold-by-environment interaction $v_{e,h}$ of standard deviation $0.3$ and task effect $\tau_t$ of standard deviation $1$. True $\mu_e(h)$ are computed by Gauss--Hermite quadrature and $\muenv$ exactly; 2000 replications per setting (24{,}000 in total). Results: the certificate without bit charge covered $\mutask$ in $0.798$--$0.911$ of runs; \cref{thm:task} (Chernoff--kl) in at least $0.996$, PAC-Bayes-kl in $1.000$ and exact tails in at least $0.985$. The task-level certificate read as a bound on $\muenv$ covered at $n=12$ in $0.830$, $0.922$, $0.909$ and $0.896$ of runs for $\sigma_u=0,0.5,1,1.5$; at $\sigma_u=0$ the mean $\mutask(\hat h)$ was $0.646$ against $\muenv(\hat h)=0.608$. \cref{thm:env} (kl and empirical Bernstein), \cref{thm:paired} and \cref{thm:pacbayes} (Gibbs posterior uniform on the top 16) covered in $1.000$ of runs. At $n=12$, the mean certified $\muenv$ was $0.128$--$0.143$, against $0.458$--$0.588$ at the task level. Coverage near $1$ reflects the conservativeness of the union bound for strongly correlated candidates; Simulations 2--3 use independent candidates, where it is nearly tight.

\begin{figure}[!ht]
\centering
\includegraphics[width=0.8\textwidth]{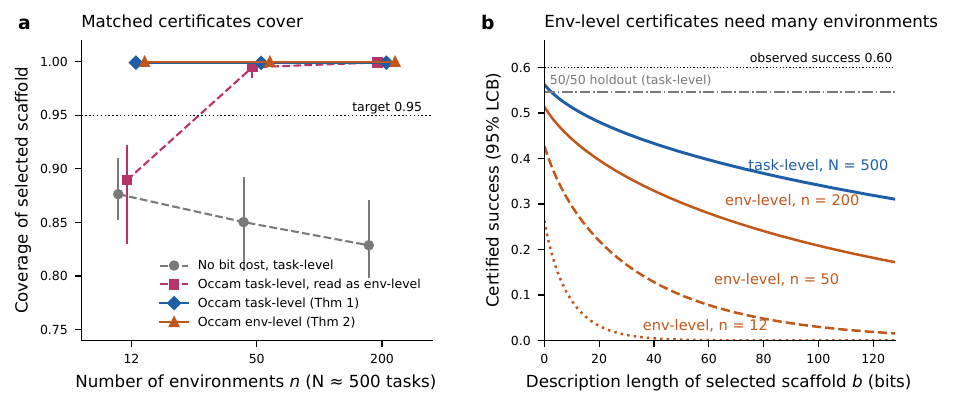}
\caption{Clustered certificates in simulation ($\delta=0.05$). (a) Coverage of the selected scaffold among 256 candidates (2000 replications per setting; bars show the range over environment-effect sizes). Thm~1 and Thm~2 are \cref{thm:task,thm:env}. (b) Certified success at observed success $0.6$ as a function of the description length of the selected scaffold: task level with $N=500$ tasks versus environment level with $n$ environments. The dash-dotted line is a 50/50 holdout certificate at the task level.}
\label{fig:theory1}
\end{figure}

\begin{figure}[!ht]
\centering
\includegraphics[width=0.95\textwidth]{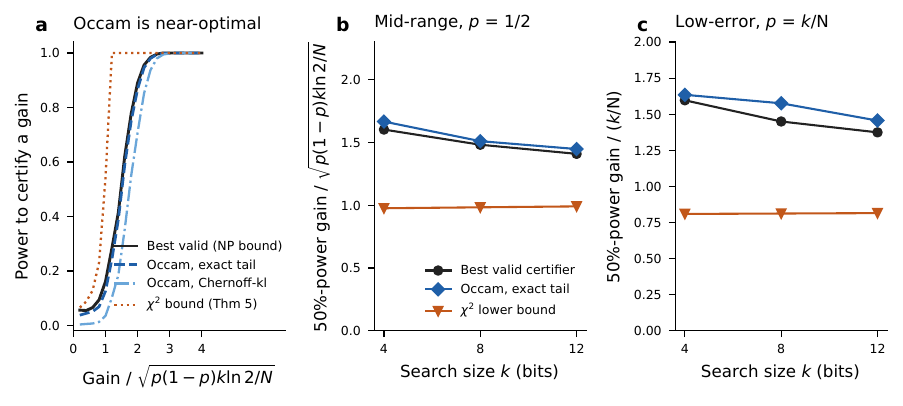}
\caption{Lower-bound tightness (Simulation 2). (a) Power to certify a gain at $k=8$, $N=500$, $p=\frac12$. (b, c) Gain at 50\% power, normalized, in the mid-range and low-error regimes. ``Thm 5'' is \cref{thm:lb}.}
\label{fig:theory2}
\end{figure}

\paragraph{Simulation 2: tightness of the lower bound.}
Needle instances, 4000 replications for each of 20 values of $\varepsilon$, at $p=\frac12$ and at $p=k/N$. We compare the Neyman--Pearson test of $P_0$ against $\frac1K\sum_jP_j$ at level $\delta$, whose power upper-bounds the average power of every $\delta$-valid certifier, with the Occam certifiers and the $\chi^2$ bound (\cref{tab:sim2}, \cref{fig:theory2}). The Occam false-certification rate under $P_0$ was at most $0.0088$.

\begin{table}[!ht]
\centering
\caption{Gain $\varepsilon$ at 50\% power (Simulation 2).}
\label{tab:sim2}
\small
\begin{tabular}{rrrcccc}
\toprule
$k$ & $N$ & $p$ & NP optimum & Occam, exact & Occam, Chernoff--kl & $\chi^2$ lower bound \\
\midrule
4 & 500 & 0.5 & 0.0597 & 0.0621 & 0.0745 & 0.0364 \\
8 & 500 & 0.5 & 0.0781 & 0.0796 & 0.0921 & 0.0518 \\
12 & 500 & 0.5 & 0.0909 & 0.0934 & 0.1055 & 0.0639 \\
8 & 2000 & 0.5 & 0.0386 & 0.0388 & 0.0460 & 0.0259 \\
4 & 500 & 0.008 & 0.0128 & 0.0131 & 0.0171 & 0.0065 \\
8 & 500 & 0.016 & 0.0232 & 0.0252 & 0.0292 & 0.0130 \\
12 & 500 & 0.024 & 0.0330 & 0.0350 & 0.0394 & 0.0196 \\
\bottomrule
\end{tabular}
\end{table}

\paragraph{Simulation 3: select-then-certify.}
With independent candidates ($N=500$, $K=2^k$ for $k=0,\dots,12$, prior $b=k$, 4000 replications, null, needle and dense landscapes), full-sample Occam with exact tails gave a higher expected certificate than the best holdout split in all 39 settings, by $0.004$--$0.034$. Minimum coverage was $0.944$ for the full sample, $0.944$ for the holdout and $0.952$ for the hedge (Monte Carlo standard error $0.0034$). With correlated candidates ($K=256$, independence fraction $\eta$, $\phi=\frac12$), the simulated break-evens are in \cref{tab:sim3}; the plug-in rule predicted all 30 break-evens (three bounds, five values of $\eta$, $N\in\{500,2000\}$) within $0.27$, $0.32$ and $0.43$ bits for the exact, Chernoff--kl and PAC-Bayes-kl forms.

\begin{table}[!ht]
\centering
\caption{Simulated break-even $b^*$ (bits) at $N=500$, $K=256$, $\phi=\frac12$ (Simulation 3).}
\label{tab:sim3}
\small
\begin{tabular}{rccc}
\toprule
$\eta$ & exact tail & Chernoff--kl & PAC-Bayes-kl \\
\midrule
0 & 2.46 & 4.25 & 8.68 \\
0.05 & 6.51 & 9.33 & 15.84 \\
0.2 & 10.82 & 14.56 & 22.83 \\
0.5 & 15.96 & 20.65 & 30.67 \\
1 & 18.85 & 24.02 & 34.92 \\
\bottomrule
\end{tabular}
\end{table}

\begin{figure}[!ht]
\centering
\includegraphics[width=0.85\textwidth]{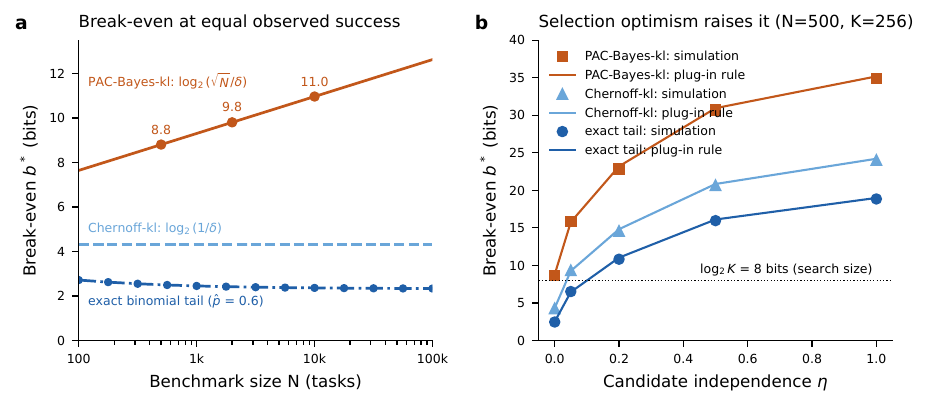}
\caption{Select-then-certify break-even. (a) Break-even at equal observed success (\cref{prop:split}). (b) Selection optimism raises the break-even with candidate independence $\eta$ ($N=500$, $K=256$); lines are the plug-in rule.}
\label{fig:theory3}
\end{figure}

\section{SWE-bench retrospective: details and extended tables}
\label{app:retro}

\paragraph{Data.} Source: \url{https://github.com/SWE-bench/experiments}, commit \texttt{40f164d5b8f1d249bf95a6df8b74b577fd8e519d} (head of the main branch on 30 November and on 2 December 2026; last commit 3 September 2026; latest submissions 1 September 2026 on Verified, 2 September 2026 on Multilingual and 11 September 2025 on Lite; pull requests not merged into the main branch, 25 of them opened after the last commit, are not included), directories \texttt{evaluation/\{verified,lite,multilingual\}}. Verified: 41 directories with \texttt{per\_instance\_details.json} (one also has \texttt{results.json}) and 134 with \texttt{results/results.json} only; Lite: 84 with \texttt{results.json}; Multilingual: 14 with \texttt{per\_instance\_details.json}. Excluded from Verified: 7 mini-SWE-agent directories with only \texttt{metadata.yaml} (Llama-4-Scout, gpt-4o-2024-11-20, gpt-4.1-mini, gemini-2.0-flash, gemini-2.5-flash and gpt-4.1, all July--August 2025, and gpt-5-2-codex, February 2026, reported 72.8\%), and 2 directories whose per-instance file disagrees with the reported rate by more than one point (\texttt{20250720\_mini-v0.0.0-claude-3-7-sonnet-20250219}: 10.2\% versus 52.8\%; \texttt{20260226\_mini-v2.0.0\_gemini-3-pro-high}: 0.0\% versus 69.6\%). Resolved counts match \texttt{resolved\_by\_repo.json} for 218 of the 220 directories that have it (mismatches: \texttt{20241202\_amazon-q-developer-agent-20241202-dev}, 275 versus 274; \texttt{20240402\_sweagent\_claude3opus}, 79 versus 91). In Multilingual, one malformed instance key in \texttt{20260216\_mini-v2.0.0a0\_minimax-2-5} was dropped; that submission lists 297 of 300 tasks and is scored $203/300=67.7\%$ (its metadata reports 68.3\%, that is $203/297$). The parsed Multilingual data contain 300 tasks from 41 distinct repositories (largest: 17 tasks). The official test split (\texttt{SWE-bench/SWE-bench\_Multilingual}) has the same 300 instance ids and 41 distinct values of its \texttt{repo} field; the figure of 42 repositories in upstream descriptions does not match the released data. ``Same model'' groups use a normalized model tag; multi-model systems and submissions with undisclosed models are excluded from same-model pairs. A state-of-the-art jump is a strict improvement in resolved count over the running best, ordered by date and then by directory name.

\begin{figure}[!ht]
\centering
\includegraphics[width=0.92\textwidth]{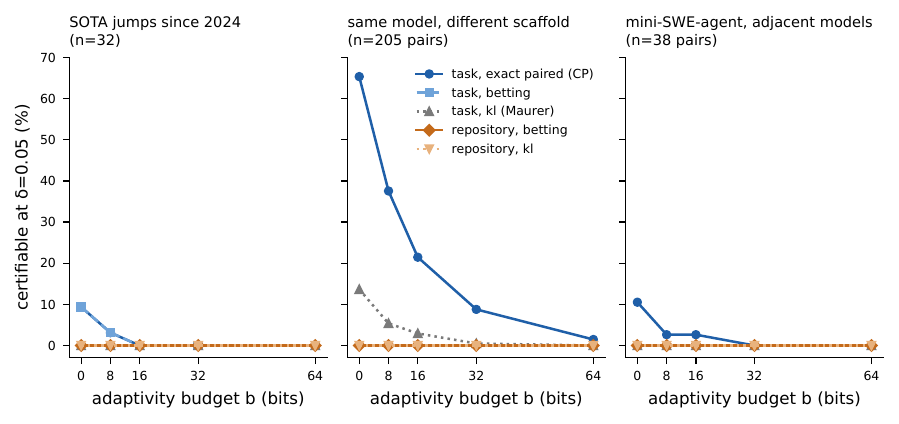}
\caption{Fraction of certifiable improvements on SWE-bench Verified versus the bit budget $b$ ($\delta=0.05$): 32 state-of-the-art jumps from April 2024 to December 2025, the last record before the latest submission in September 2026 (left), 205 same-model pairs (middle), 38 adjacent-model mini-SWE-agent pairs (right). Repository-level certificates (orange) certify nothing.}
\label{fig:fraction}
\end{figure}

\paragraph{Betting bound.} The predictable plug-in betting bound \citep{waudbysmith2020betting} averages the capital over random orderings (20 at the task level, 200 at the repository level; an average of e-values is an e-value) and reports the smallest non-rejected mean on a grid of step $0.001$ or $0.0005$. The grid value is the smallest non-rejected grid point and can exceed the exact bound by one grid step. An independent re-implementation, which does not share code with the original, reproduces every stored value exactly (290 jump comparisons, 58 chain steps, 1{,}355 per-submission bounds). It also refines the grid inside the bracketing cell to resolution $10^{-6}$ and reports the largest rejected point, which is conservative. All 58 certified-chain betting steps remain positive; the four smallest have refined bounds of $0.00026$--$0.0017$. Averaging over 20 random orderings makes the capital itself random. For one Verified jump (\texttt{20250430\_zencoder\_ai}) the $b=0$ bound is $+0.003$ under the orderings used in the tables but negative under three other seeds and with 1{,}000 orderings, so the Verified betting count at $b=0$ is 3 or 4. The main text and \cref{tab:fraction,fig:fraction} report the 1{,}000-ordering values for the nine near-boundary jump comparisons that were recomputed with 1{,}000 orderings (Verified 3 of 32 instead of 4; Lite 3 of 17 instead of 2, because \texttt{20250114\_Isoform} becomes positive at $+0.0005$); all other betting values keep the stored orderings, whose bounds are far from zero. Counts at $b\ge8$ and all repository-level counts do not depend on the orderings. In simulation (32 instances), the miscoverage of the betting bound never exceeded $\alpha$.

\begin{figure}[!ht]
\centering
\includegraphics[width=0.85\textwidth]{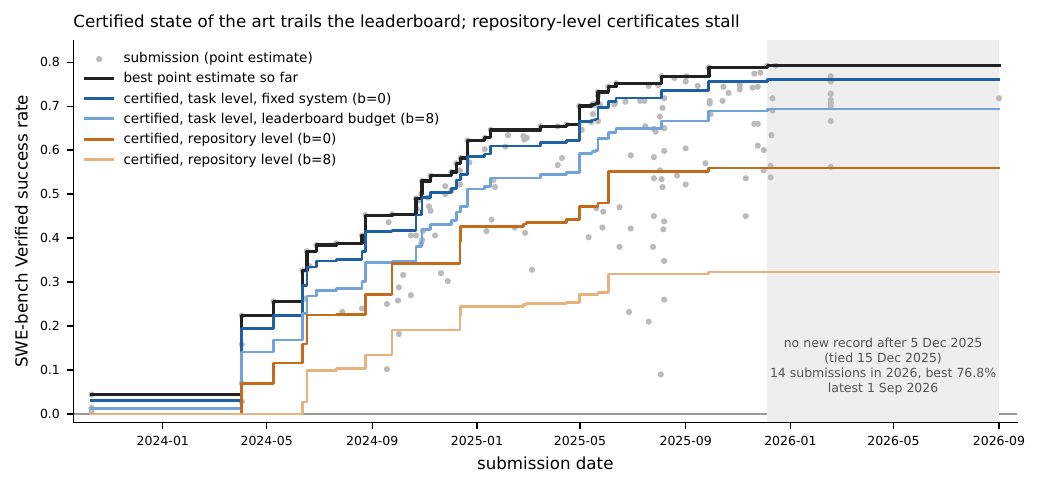}
\caption{SWE-bench Verified: running maximum of point estimates and of per-submission certificates by submission date (173 submissions, $\delta=0.05$). Task level: Clopper--Pearson at $b=0$, PAC-Bayes-kl at $b=8$. Repository level: betting bound on the 12 per-repository means. A per-submission certificate is not a certificate of improvement; paired comparisons are in \cref{fig:fraction}. The shaded span runs from the last record (5 December 2025; tied 15 December 2025) to the latest public submission (1 September 2026); none of the 14 submissions dated 2026 set a record.}
\label{fig:leaderboard}
\end{figure}

\begin{table}[!ht]
\centering
\caption{SWE-bench data and per-submission certificates (medians over submissions, \%). ``deff'' is the median design effect of repository clustering (cluster-robust over binomial variance). CP: Clopper--Pearson at $b=0$; kl: PAC-Bayes-kl form; bet: betting bound on per-repository means. The Multilingual repository count is 41 in the parsed data.}
\label{tab:data}
\small\setlength{\tabcolsep}{4.2pt}
\input{tables/tab_swebench_data.tex}
\end{table}

\begin{table}[!ht]
\centering
\caption{Percentage of certifiable improvements by comparison set, certificate and bit budget ($\delta=0.05$). Task-level betting at $b=0$ for state-of-the-art jumps uses 1{,}000 orderings for near-boundary comparisons (\cref{app:retro}).}
\label{tab:fraction}
\small
\input{tables/tab_swebench_certifiable_fraction.tex}
\end{table}

\begin{table}[!ht]
\centering
\caption{Greedy certified chain: number of certified state-of-the-art steps by budget.}
\label{tab:chain}
\small
\input{tables/tab_swebench_certified_chain.tex}
\end{table}

\begin{table}[!ht]
\centering
\caption{The 32 state-of-the-art jumps on SWE-bench Verified (values in \%). $\Delta$: observed gain; $n_{10}/n_{01}$: discordant tasks; CP: exact discordant-pair bound; bet: betting; $\Delta_{\rm env}$ and env bet: repository level.}
\label{tab:jumps}
\scriptsize\setlength{\tabcolsep}{3.5pt}
\input{tables/tab_swebench_verified_sota_jumps.tex}
\end{table}

\begin{table}[p]
\centering
\small
\setlength{\tabcolsep}{4pt}
\caption{Robustness of the SWE-bench Verified record-jump audit ($\delta=0.05$). Jumps: point-estimate record jumps (strict improvement over the running maximum, by submission date). CP and Bet: number of jumps whose paired lower bound on the task-level gain is positive at $b=0/8/16$ bits, with the exact discordant-pair bound (CP) and the betting bound (Bet, 20 orderings). Repo: jumps with a positive repository-level bound (largest of kl, empirical Bernstein and betting) at $b=0$. Chain: steps of the greedy certified chain (CP) at $b=0/8/16$.}
\label{tab:swebench-robustness}
\begin{tabular}{lrrcccc}
\toprule
Variant & Subs. & Jumps & CP $b{=}0/8/16$ & Bet $b{=}0/8/16$ & Repo & Chain \\
\midrule
\multicolumn{7}{l}{\emph{Verified, all submissions}}\\
Baseline (paper): parsed, consistent & 173 & 32 & 3/1/0 & 4/1/0 & 0 & 9/6/4 \\
+ 2 inconsistent files, as filed & 175 & 32 & 3/1/0 & 4/1/0 & 0 & 9/6/4 \\
+ all 9 excluded, at reported rate$^{a}$ & 182 & 32 & 3/1/0 & 4/1/0 & 0 & 9/6/4 \\
Single-attempt only & 88 & 12 & 5/4/1 & 5/4/2 & 0 & 7/5/3 \\
Multiple attempts only & 84 & 25 & 3/1/1 & 4/1/1 & 0 & 8/5/4 \\
\texttt{checked: true} & 53 & 16 & 5/2/1 & 6/3/1 & 0 & 7/5/3 \\
Not checked & 120 & 26 & 1/0/0 & 2/0/0 & 0 & 7/4/3 \\
Open-weight model + open scaffold & 35 & 9 & 4/1/0 & 4/2/1 & 0 & 6/3/2 \\
Open scaffold (any model) & 109 & 17 & 6/1/0 & 8/3/0 & 0 & 8/6/4 \\
Leave one repository out (12 fits)$^{c}$ & 173 & 24--35 & 1--3/0--1/0 & -- & 0 & 7--10/4--6/3--5 \\
Random 88-subsets, mean$^{d}$ & 88 & 22.6 & 4.0/1.5/0.7 & -- & -- & -- \\
\midrule
\multicolumn{7}{l}{\emph{Verified, mini-SWE-agent (fixed scaffold)}}\\
Baseline (paper) & 39 & 6 & 1/1/1 & 1/1/1 & 0 & 3/2/2 \\
+ 2 inconsistent files, as filed & 41 & 6 & 1/1/1 & 1/1/1 & 0 & 3/2/2 \\
+ all 9 excluded, at reported rate$^{a,b}$ & 48 & 7 & 2/1--2/1--2 & 0/0/0 & 0 & -- \\
\bottomrule
\end{tabular}
\par\smallskip\raggedright\footnotesize $^{a}$Per-instance outcomes unknown. The range is over every joint outcome table consistent with the reported resolved counts. On the all-submissions board no excluded submission is a record, and none can enter the certified chain, so every imputation gives the baseline. $^{b}$Two of the 7 jumps involve an imputed submission (Claude~3.7 Sonnet at its reported 52.8\%); Bet and Repo are computed on the other 5; the chain depends on its unknown outcomes. $^{c}$Range over the 12 audits that each drop one repository; at $b{=}0$ the CP count is 3 in 11 of them and 1 without django (231 tasks). $^{d}$5{,}000 uniformly random subsets of 88 of the 173 submissions (the size of the single-attempt subset); 95\% ranges: jumps 18--27, CP at $b{=}0$ 2--6. Bet at $b{=}0$ depends on the random orderings for one Verified jump: the baseline count is 3 with other seeds and with 1{,}000 orderings (\cref{app:retro}).
\end{table}

\paragraph{Cumulative progress (exploratory).} \cref{fig:progress} compares every record with every earlier one: 33 submissions (the first and the 32 that improved on it), 528 pairs. Each pair is charged $\log_2(182\cdot181)=15.0$ bits. The bounds are therefore simultaneous over all 32{,}942 ordered pairs of public Verified submissions, including those that are not records and the 9 that we could not parse, and the choice of which pairs are records, which uses the same data, is covered. The bound is the discordant-pair bound of \cref{prop:t3}, whose size claim holds when tasks differ in difficulty. First to last (\texttt{20231010\_rag\_claude2}, 4.4\%, to \texttt{20251205\_sonar-foundation-agent\_claude-opus-4-5}, 79.2\%): $n_{10}=374$, $n_{01}=0$, gain 74.8, bound 61.9 points (65.2 at $b=8$ and 70.0 at $b=0$). With McNemar's bound, run at two thirds of the level so that its size claim holds (\cref{cor:mcnemargain}), the figures are 59.6, 63.4 and 68.9.

The longest chain in which each step is certified has 5 steps: \texttt{rag\_claude2} (4.4\%), \texttt{sweagent\_claude3opus} (15.8\%, 2 April 2024), \texttt{MASAI\_gpt4o} (32.6\%, 12 June 2024), \texttt{solver} (50.0\%, 28 October 2024), \texttt{openhands} (65.8\%, 15 April 2025) and \texttt{sonar-foundation-agent} (79.2\%, 5 December 2025). Because the bounds are simultaneous, the number of steps needs no further correction, unlike the greedy chain of \cref{tab:chain}. The largest gain between two records that is not certified is 14.6 points, and the smallest certified gain is 11.4; between them the outcome depends on the number of discordant tasks.

At the repository level the same first-to-last comparison has a repository-averaged gain of 70.0 points and 9.07 bits of product-bet evidence. With no assumption on losses its bound (\cref{thm:B1}(i)) is 31.5 points at $b=0$ and negative at $b=8$. Of the 528 pairs, 141 certify at $b=0$, the smallest with a repository-averaged gain of 29.3 points, and none at $b=8$. These repository-level statements are valid one pair at a time and not simultaneously. Script: \texttt{swebench\_audit/robustness/cumulative\_progress.py}.

\paragraph{Cumulative progress under a loss limit (exploratory).} If $D_j\ge-c$, the product bet of \cref{prop:bounded}(ii), applied to the null $\Denv\le\mu$ with factors $(c+D_j)/(c+\mu)$, gives the bound $\Denv\ge\big(\alpha\prod_j(c+D_j)\big)^{1/n}-c$. \cref{tab:cumbounded} applies it to the first-to-last comparison, in which $D_j$ ranges from 0.30 (\texttt{pylint}) to 1 (\texttt{flask}). The limit $c$ is an assumption about repositories that were not sampled. The data cannot confirm it, and it should be fixed before looking at them. We report five values for this reason. Merging the three repositories with fewer than 10 tasks ($n=10$) lowers every bound. Among all 528 pairs of records, a limit of 50 points leaves 520 pairs consistent with the assumption and certifies 28 of them at $b=8$; a limit of 25 points leaves 477 and certifies 137. Script: \texttt{swebench\_audit/robustness/cumulative\_bounded.py}.

\begin{table}[H]
\centering
\caption{Repository-level lower bounds (points) for the gain from the first to the last Verified record, whose average over repositories is 70.0 points (69.5 with the small repositories merged), under an assumed limit $c$ on the loss of any repository. Rounded down.}
\label{tab:cumbounded}
\small
\begin{tabular}{@{}lrrrrrr@{}}
\toprule
 & \multicolumn{3}{c}{12 repositories} & \multicolumn{3}{c}{small ones merged ($n=10$)} \\
\cmidrule(lr){2-4}\cmidrule(lr){5-7}
Assumption & $b=0$ & $b=8$ & $b=15.0$ & $b=0$ & $b=8$ & $b=15.0$ \\
\midrule
none ($c=1$) & +31.5 & $-$17.2 & $-$44.8 & +24.8 & $-$28.3 & $-$55.9 \\
$c=0.5$ & +42.1 & +8.0 & $-$11.3 & +37.4 & +0.2 & $-$19.1 \\
$c=0.25$ & +47.3 & +20.5 & +5.3 & +43.6 & +14.4 & $-$0.8 \\
$c=0.1$ & +50.2 & +27.9 & +15.3 & +47.1 & +22.8 & +10.1 \\
$c=0.05$ & +51.1 & +30.3 & +18.6 & +48.2 & +25.6 & +13.8 \\
$t$-test & +59.5 & +40.8 & +19.7 & +58.9 & +37.9 & +10.7 \\
\bottomrule
\end{tabular}
\end{table}

\paragraph{Repositories needed (exploratory).} By \cref{thm:hetero} a certificate charged $b$ bits needs about $(b+\log_2\frac1\delta)/\kappa$ repositories, where $\kappa=\max_\lambda\E\log_2(1+\lambda D)$. We plug in the observed differences. This is optimistic, because the stake is fitted to the same 12 values. For the first-to-last comparison $\kappa=0.756$, which gives 6, 17 and 26 repositories at $b=0$, 8 and 15.0. Over the 32 steps between records the median is 179, 509 and 799 repositories. The smallest requirement at $b=8$ is 66 (\texttt{sweagent\_claude3opus} over \texttt{rag\_claude3opus}). In 11 steps the average over repositories falls or stays put, so that $\kappa=0$ and no number of such repositories would do. Script: \texttt{swebench\_audit/robustness/repos\_needed.py}.

\paragraph{Larger charges and other families (exploratory).} The bound on the total rise depends only on $n_{10}=374$, $n_{01}=0$, $N=500$ and the charge: 70.0, 65.2, 61.9, 55.2, 45.0, 35.3, 28.5 and 13.3 points at $b=0$, 8, 15.0, 32, 64, 100, 128 and 200, and it is positive up to 274 bits. The family of the 32 adjacent steps costs 5 bits; at that charge the discordant-pair bound certifies 1 step and McNemar's bound, run at two thirds of the level, 3. As an alternative to Bonferroni we bootstrapped tasks 2{,}000 times and took the 95\% quantile of the largest $|z|$ over all pairs of the 173 parsed submissions with at least 10 discordant tasks. The critical value is 4.47, against 4.67 for Bonferroni with normal tails. The resulting bounds assume i.i.d.\ tasks and hold asymptotically. They certify 407 of the 528 pairs of records (discordant-pair bound: 346), 1 adjacent step and 66.1 points of the total rise; the smallest certified gain is 8.2 points and the largest uncertified one 9.4. Most of the difference from the discordant-pair bound is therefore due to that bound's conservatism and not to Bonferroni. Script: \texttt{swebench\_audit/robustness/family\_and\_charge.py}.

\paragraph{Curation and exchangeability.} Benchmark tasks and repositories are curated rather than sampled, so Models~T and~C are idealizations. This affects our negative and positive conclusions differently.
Let $\mathcal M_C$ be the set of distributions allowed by Model~C, and let $\mathcal M'\supseteq\mathcal M_C$ be any larger class that also allows curation, for example dependent or selected repositories.
A certificate that is valid at level $\alpha$ over $\mathcal M'$ is also valid over $\mathcal M_C$.
Hence the largest valid lower bound at any observation can only decrease when the class grows, and \cref{prop:imposs} and \cref{thm:B1} carry over to every class that contains Model~C.
The repository-level negatives are therefore exact a fortiori: at $b\ge8$ they hold whatever the data, and whatever the curation, on 12 repositories.
For the task-level negatives, the same argument shows that robustness to curation can only be obtained by giving up power. It cannot turn a non-certifiable jump into a certifiable one.
A positive repository-level claim needs more. The repositories must be exchangeable draws from the population the claim is about, and they must be chosen independently of the systems compared. The comparison and any test-time selection must be charged in $b$. And there must be enough repositories: with a constant per-repository gain $\varepsilon$, at least $(b+\log_2(1/\delta))/\log_2(1+\varepsilon)$ of them, which at $\delta=0.05$ means 62 repositories for $\varepsilon=0.05$ at $b=0$ and 176 at $b=8$ (\cref{thm:B1}).
SWE-bench Verified satisfies none of these requirements, and heterogeneity across its repositories is large.
In 11 of the 32 record jumps, the new record has a lower mean success over repositories than the record it replaced. In 31 of the 32, it is worse on at least one repository (median 3 of 12). No jump improves on every repository.
The largest product-certificate capital among the jumps is $2.24$ bits, short of the $\log_2 20=4.32$ bits needed at $b=0$.
The task-level audit is stable when any single repository is left out. Over the 12 omissions, 3 of the jumps are certifiable at $b=0$ in 11 cases, and 1 when django (231 tasks) is removed. At $b=8$ the count is 0 or 1, at $b\ge16$ it is 0, and no jump is certifiable at the repository level in any omission (\cref{tab:swebench-robustness}).

\paragraph{Curation: formal statement.}
For a model class $\mathcal M$, an observation $o$ and a level $\alpha$, let $L^\star_{\mathcal M}(o)=\sup\{L(o): L\text{ is a level-}\alpha\text{ lower confidence bound for }\Denv\text{ over }\mathcal M\}$.
If $\mathcal M\subseteq\mathcal M'$, then every bound that is valid over $\mathcal M'$ is valid over $\mathcal M$, so $L^\star_{\mathcal M'}(o)\le L^\star_{\mathcal M}(o)$ for every $o$.
The converse in \cref{thm:B1}(iii) is proved by exhibiting a single null distribution in $\mathcal M_C$ (the two-point instance). It therefore applies unchanged to any $\mathcal M'\supseteq\mathcal M_C$. Curated benchmarks, which are modeled by enlarging the class (allowing dependence between repositories, selection on difficulty, or filtering by model behavior), cannot raise the repository-level bit limit $n\log_2(1+\varepsilon)-\log_2(1/\delta)$.
The statement is one-directional. A curated benchmark can also violate Model~C in a way that makes a Model-C certificate \emph{anticonservative}, for example if the retained repositories are those on which a particular system family does well. In that case a positive Model-C certificate overstates what is known, and a negative one remains negative.
Positive claims about $\muenv$ therefore need the design conditions stated in the main text. Positive task-level claims refer to $\mutask$ for the curated task distribution (Model~T), not to an external population of issues.

\paragraph{Repository heterogeneity on SWE-bench Verified (32 record jumps, 173 submissions).}
\begin{itemize}
\item \emph{Sign consistency.} The number of repositories (out of 12) on which the new record is worse than the previous one ranges from 0 to 6, with a median of 3. Only one jump has no losing repository, and it ties on 3 repositories. No jump wins on more than 9 repositories.
\item \emph{Estimand disagreement.} In 11 of 32 jumps the repository-weighted mean difference $\widehat\Denv$ is negative or zero, although the task-weighted difference is positive by construction. Django's share of the net task-level gain has a median of $0.45$ (its share of tasks is $0.46$).
\item \emph{Product certificate.} The capital $\sum_j\log_2(1+D_j)$ of the certificate that attains \cref{prop:imposs} is at most $2.24$ bits over the 32 jumps. It is $-\infty$ for 2 jumps: on some repository the previous record solved every task and the new record solved none. Certification at $b=0$ needs $4.32$ bits.
\item \emph{Leave-one-repository-out.} The chain of point-estimate records and all certificates were recomputed 12 times, each time without one repository. Number of record jumps: 24--35. Certifiable at $b=0$ (exact paired bound): 3 in 11 cases, and 1 without django. At $b=8$: 1 in 7 cases and 0 in 5. At $b=16$: 0 in all cases. Greedy certified chain: 7--10, 4--6 and 3--5 steps at $b=0/8/16$ (full data: 9/6/4). Repository level: no certifiable jump and a one-step chain in every case.
\item \emph{Design effect of paired differences.} The cluster-robust variance of the task-level paired difference, divided by its i.i.d.\ variance, has median $0.91$ (range $0.34$--$2.53$) over the 32 jumps. Repository clustering therefore barely affects the \emph{precision} of task-level comparisons, unlike single-system rates, where the median design effect is $1.85$. What it changes is the \emph{estimand}.
\end{itemize}

\begin{table}[!ht]
\centering
\caption{mini-SWE-agent board on SWE-bench Verified (values in \%): the 6 point-estimate records (top) and the certified-chain steps whose baseline is the certified leader rather than the previous record (bottom). CP: exact discordant-pair lower bound. The chain at $b=0$ ends with the 17 February 2026 step from 70.6\% to 76.8\% (lower bound $+1.84$); that submission is not certifiable against the previous record (74.4\%). Re-admitting the excluded directories at their reported rates adds one record (Claude~3.7 Sonnet, 52.8\%, 20 July 2025); 2 of the resulting 7 records are certifiable at $b=0$ for every consistent joint outcome table (\cref{tab:swebench-robustness}).}
\label{tab:mini}
\scriptsize\setlength{\tabcolsep}{3pt}
\resizebox{\textwidth}{!}{\input{tables/tab_swebench_mini_board.tex}}
\end{table}

\begin{figure}[!ht]
\centering
\includegraphics[width=0.95\textwidth]{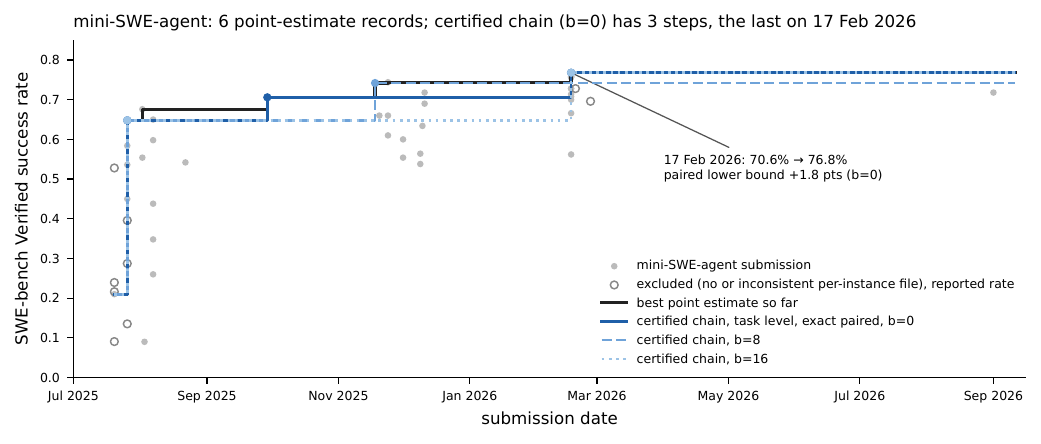}
\caption{mini-SWE-agent board (SWE-bench Verified, $\delta=0.05$): submissions (grey; open circles are directories excluded for missing or inconsistent per-instance files, plotted at their reported rate), running best point estimate, and greedy certified chains with the exact paired bound at $b=0,8,16$. The latest submission is from 1 September 2026.}
\label{fig:mini}
\end{figure}

\begin{table}[!ht]
\centering
\caption{Full sample versus pre-registered 50/50 holdout ($\delta=0.05$, Clopper--Pearson on both sides). ``500 random'': mean over 500 uniformly random partitions of the tasks, shared by all submissions (generator \texttt{numpy.random.default\_rng(20270122)}, one spawned child per split), with the central 95\% range over partitions in parentheses. ``SHA-256'': the single hash-based partition. $L_H$: holdout certificate at $b=0$; $L_F^{b=0}$: full-sample certificate at $b=0$; ``held-out easier'': percentage of submissions whose held-out success exceeds their full-sample success. Monte Carlo standard errors of the Verified means at $b=0/8/16$: $1.0$, $0.7$, $0.1$.}
\label{tab:holdout}
\scriptsize\setlength{\tabcolsep}{3pt}
\input{tables/tab_swebench_holdout_splits.tex}
\end{table}

\begin{figure}[!ht]
\centering
\includegraphics[width=0.95\textwidth]{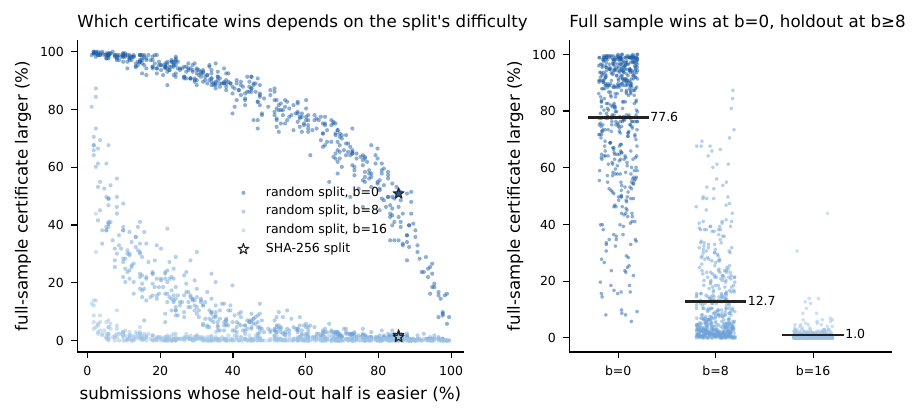}
\caption{Full sample versus 50/50 holdout over 500 random splits of SWE-bench Verified (173 submissions). Left: for each split, the percentage of submissions for which the full-sample certificate at $b\in\{0,8,16\}$ exceeds the holdout certificate, against the percentage whose held-out half is easier; stars mark the SHA-256 split. Right: the same percentages; bars mark means over splits (77.6, 12.7, 1.0).}
\label{fig:holdout}
\end{figure}

\begin{figure}[!ht]
\centering
\includegraphics[width=0.95\textwidth]{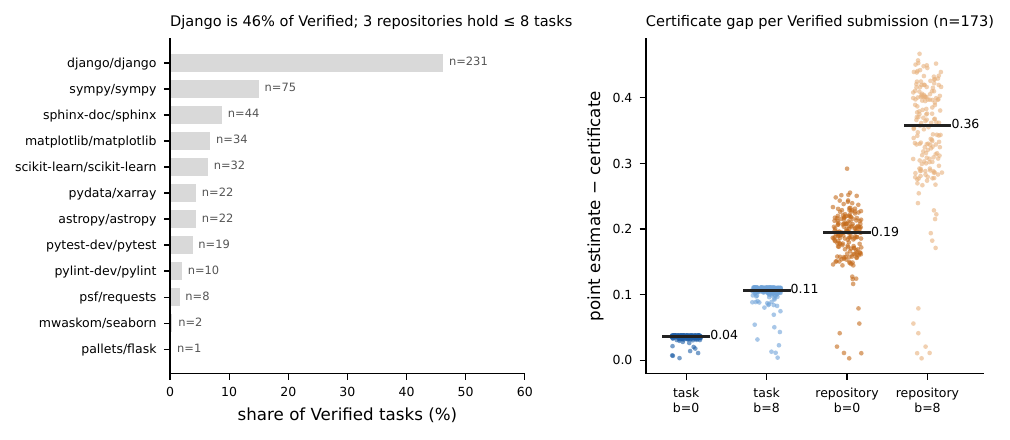}
\caption{Left: tasks per repository in SWE-bench Verified. Right: gap between point estimate and certificate for each of the 173 Verified submissions, at the task and repository levels and $b\in\{0,8\}$; bars mark medians.}
\label{fig:width}
\end{figure}

\clearpage
\section{ALFWorld scaffold-search case study: details}
\label{app:local}

\paragraph{Setup.} The agent, the proposer and the scoring model $M$ are the same model, Qwen2.5-7B-Instruct in the Q4\_0 GGUF quantization, run with llama.cpp on the 18 CPU cores of one workstation; GPU inference was not available in the sandbox. The agent uses greedy decoding in a ReAct-style loop with at most 40 commands; proposals are drawn by ancestral sampling at temperature 1. The task pool is a two-stage sample from the ALFWorld (TextWorld-PDDL) training split: all 108 scenes, then 3 games per scene at random, for 324 tasks. ``Fresh task'' therefore means a fresh game from these 108 scenes, and the scene-level estimand refers to the distribution of the training scenes. All 12 scaffolds were run on all 324 tasks (3{,}888 episodes). 144 episodes were run before an engine change that affects speed only (unified per-sequence KV cache), and 21 logged episodes on tasks outside the reduced pool are excluded. Batched CPU decoding is not guaranteed to be bit-for-bit deterministic across batch compositions.

\paragraph{Scaffolds.} \texttt{h000\_baseline}: a minimal instruction with no reasoning and no examples. \texttt{h001\_expert}: an expert-style ReAct strategy with two demonstrations, designed by the AI research assistant, which first wrote its text in the search driver script (the experiment logs file it as \texttt{h001\_human} with the origin tag \texttt{fixed\_human}, which marks the category of scaffolds fixed before the search, not human authorship). Both were fixed before any evaluation. \texttt{h002}--\texttt{h007} (round 1): six proposals sampled from a fixed meta-prompt before any evaluation. \texttt{h008}--\texttt{h011} (round 2): four proposals sampled from the meta-prompt plus success-rate feedback computed only on a development subset of 77 tasks.

\paragraph{Description lengths and bounds.} $b(h)=-\log_2P_M(\text{scaffold text}+\text{end token}\mid c_0)$, where $c_0$ is the fixed meta-prompt used for round 1. Success certificates use the kl-inverse Occam bound with complexity $(b\ln2+\ln(2\sqrt n/\delta))/n$ (\cref{thm:pacbayes} with a point mass), with $n=324$ tasks or $n=108$ scene means. Gains use the split-kl (McNemar-type) paired bound, which lower-bounds $\E[d^+]$ and upper-bounds $\E[d^-]$, each at level $\delta/2$ with the same $b$. The uniform prior over all 12 scaffolds is reported only as an invalid reference, because the round-2 candidates depend on the development data. In the data-conditioned variant, $\pi=\frac12$ uniform over the 8 pre-declared scaffolds $+\frac12P_M(\cdot\mid\text{feedback prompt})$, and certificates are computed on the 247 tasks outside the development subset; under the feedback prompt, the sampling cost of the round-2 scaffolds is much smaller. The column $b^*$ in \cref{tab:alfworld-scaffolds} is the largest description length at which the task-level gain of the scaffold over the baseline would still be certified positive.

\begin{figure}[!ht]
\centering
\includegraphics[width=0.95\textwidth]{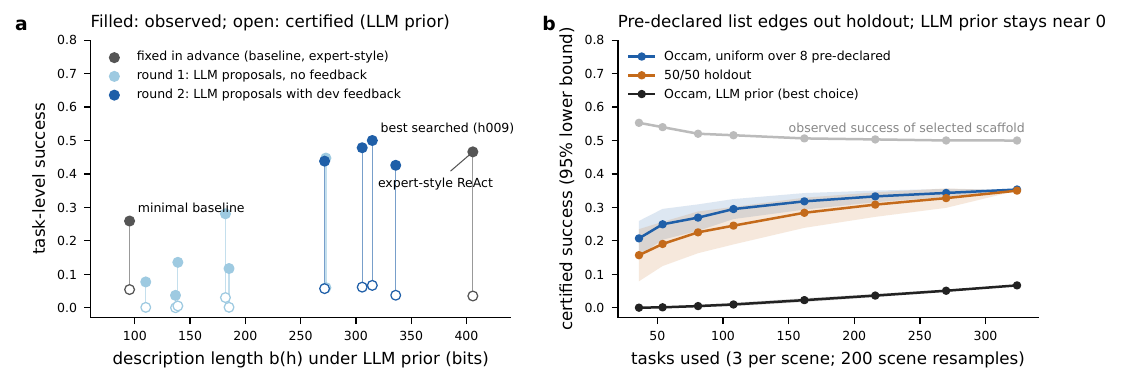}
\caption{ALFWorld case study. (a) Observed task-level success (filled) and certificate under the LLM-likelihood prior (open) against the measured description length of each of the 12 scaffolds. (b) Certified success of the selected scaffold as a function of the number of tasks, from 200 resamples of scenes (3 tasks per scene); bands are $\pm1$ standard deviation over resamples. The uniform prior over the 8 pre-declared scaffolds stays above the 50/50 holdout at every size, by $0.050$ at 36 tasks and $0.003$ at 324 tasks; the LLM-prior certificate (best choice under that prior) stays below $0.07$.}
\label{fig:alfworld}
\end{figure}

\begin{table}[!ht]
\centering
\caption{ALFWorld case study: certified gain over the minimal baseline ($\delta=0.05$; 324 tasks, 108 scenes). ``sel.'': selected scaffold; $b$: bits charged; ``scene'': certificate for the scene-level estimand over the 108 training scenes. The first row is not a selection.}
\label{tab:alfworld}
\small\setlength{\tabcolsep}{3.5pt}
\input{tables/tab_alfworld_main.tex}
\end{table}

\begin{table}[!ht]
\centering
\caption{Per-scaffold results (task level, $n=324$, $\delta=0.05$). ``LB fixed'': certificate if the scaffold had been fixed in advance; ``LB LLM'': certificate under the LLM-likelihood prior; $b^*$: largest budget at which the task-level gain over the baseline is certified positive (--- : never).}
\label{tab:alfworld-scaffolds}
\small
\input{tables/tab_alfworld_scaffolds.tex}
\end{table}

\begin{table}[!ht]
\centering
\caption{All certification methods ($\delta=0.05$). ``task'': $n=324$ tasks; ``cluster'': $n=108$ scenes. Rows marked invalid ignore selection and are shown for reference only.}
\label{tab:alfworld-full}
\scriptsize
\input{tables/tab_alfworld_full.tex}
\end{table}

\begin{table}[!ht]
\centering
\caption{Prior conditioned on development feedback, certified on the 247 non-development tasks ($\delta=0.05$).}
\label{tab:alfworld-devcond}
\small
\input{tables/tab_alfworld_devcond.tex}
\end{table}

\section{Pre-registered ALFWorld menu study}\label{app:a5}
This study is called A5 in the code release.

\paragraph{Pre-registration.} The protocol (\texttt{alfworld\_menu\_v5/prereg/preregistration\_a5.md}) was frozen on 14 December 2026 at 05:53 UTC, with sha256 hashes of the code, the pools, the demonstration bank and the protocol itself (\texttt{hashes\_a5.txt}). Before the freeze the only A5 model calls were a plumbing and timing pilot on 24 \texttt{valid\_unseen} games that are in no pool (four configurations, Qwen2.5-7B-Instruct): success 0.29 for the default and 0.42 to 0.67 for the other three, no context overflow, 5{,}860 episodes per hour on one H100. The pilot fixed nothing except the worker count; $M=6$ games per scene was the design value. The scene-subsampling (S6) and runner-up (S7) analyses and the list of design limitations were added after an internal review and before the freeze. The text prices were computed after the freeze, inside the 7B job before its first episode; they depend only on frozen texts.

\paragraph{Environments and pools.} The environments are the 108 ALFWorld training scenes (TextWorld-PDDL games of the \texttt{json\_2.1.2\_tw-pddl} release; \texttt{alfworld} 0.4.2, \texttt{textworld} 1.8.0). For seed $s\in\{0,1,2\}$ the scenes are ordered by $\mathrm{sha256}(\texttt{a5scene}|s|\text{scene})$; the first 72 are search scenes and the last 36 are sealed. In each scene, games not used by the first ALFWorld study come first, then used ones, each in $\mathrm{sha256}(\texttt{a5game}|s|\text{path})$ order, and the first six are kept (one scene has only four). Each seed has 646 tasks: 432, 432 and 430 search tasks, and 19 reused games. An outcome is \texttt{won} within 40 commands.

\paragraph{Agents and harness.} Qwen2.5-7B, 14B and 32B-Instruct in bf16 behind a vLLM server (prefix caching, context 32{,}768 tokens; 32B with tensor parallelism 2), greedy decoding, at most 160 new tokens per turn, manual ChatML, one command per turn, and the action parser of the first study unchanged. An episode whose prompt exceeds the context is a failure.

\paragraph{Menu and prices.} Four binary knobs give 16 configurations: two solved demonstrations of the same task type from \texttt{valid\_unseen} scenes (the bank of the first study); a ``Think:'' line before each action; the list of currently admissible commands appended to every observation; and a strategy text, either ``Complete the task.'' or the fixed expert paragraph of the first study. The default c00 has every knob off. The menu price is $b=4$ bits. The text price is $-\log_2$ of the probability that Qwen2.5-7B-Instruct writes the configuration's serialization (four fields and the strategy text) followed by the end-of-turn token, after a meta-prompt that describes ALFWorld and the format.

\paragraph{Certificates and selection.} For each run and configuration, $D_j$ is the difference between the configuration's and the default's mean success in search scene $j$. The primary certificate is the predictable plug-in betting bound on $\mathbb E[(D+1)/2]$ (200 fixed orderings) at level $\delta2^{-b}$, mapped back to $L_{\rm env}$; kl bounds (with the PAC-Bayes-kl complexity $\ln(2\sqrt n/\delta)$), empirical-Bernstein bounds and product-bet evidence are also reported. The selected configuration is the one of the 15 non-default configurations with the largest $L_{\rm env}$ at 4 bits (ties to the smaller index). The selection is written, with a UTC time and the hash of the episode file, before any sealed task is run, and the driver refuses to run sealed tasks otherwise.

\paragraph{Endpoints.} P1: $L_{\rm env}>0$ at 4 bits in at least 7 of 9 runs. S1: the task-level McNemar bound at 4 bits. S2: certificates at the text price; for configurations priced above $72-\log_2 20=67.68$ bits the kl and empirical-Bernstein certificates cannot certify (\cref{prop:imposs}; a check of the code), and we predicted that the betting certificate would not certify either. S3: the selected configuration and the default on the 36 sealed scenes. S4: tokens. S6: the selection rule re-applied on 50 random subsets of $n\in\{12,24,36,48\}$ search scenes per run, certified fraction by $n$ (prediction: increasing in $n$, and lower at $n=12$ than at $n=72$ for every agent). S7: selected against runner-up at 8 bits.

\paragraph{Limitations stated before the freeze.} The menu's demonstrations and strategy text come from the first ALFWorld study, which ran a 7B agent on the same scenes. (Afterwards: the 7B selections c13 use the expert strategy text, while the 14B selections (c06 in all three seeds) use neither the demonstrations nor that text, so they are the runs least affected by this reuse.) The default is weak by design. The 9 runs share the 108 scenes. The estimand is a fresh scene from the law of the training scenes, not the \texttt{valid\_unseen} scenes.

\paragraph{Operational deviations.} Two, both recorded in \texttt{prereg/deviations\_a5.md} before the affected runs finished. The first 32B job failed at the selection step because scipy was missing from the environment; the selection for seed 0 was run with the frozen code before any sealed task and the job was resubmitted. The first 7B and 14B jobs failed when TextWorld's PDDL loader filled \texttt{/tmp} with copies of a shared library; the driver now recycles pool workers after 10 episodes (a change to \texttt{run5.py}, whose new hash is recorded) and the jobs write temporary files to scratch storage. Decoding is greedy and episodes are written only when complete, so no episode changed.

\paragraph{Results.} \cref{tab:a5runs} gives every run. The primary endpoint was missed (6 of 9 runs certified; 7 were required). All 7B and 14B runs certified, with bounds of $+7.6$ to $+17.3$ points, and no 32B run did. The kl bound in its registered form (with $\ln(2\sqrt n/\delta)$) and the empirical-Bernstein bound certified no run: on these scenes they are 33 to 40 points below the betting bound, because a single scene can move $D_j$ anywhere in $[-1,1]$ and these bounds do not adapt to the small observed spread. The product bet, which certifies only the sign, reached the 8.32 bits a 4-bit claim needs in every 7B and 14B run and in 32B seeds 0 and 2 (10.0 and 8.4 bits). In seed 0 of the 7B agent the configuration with the highest search-scene success (c15) differs from the selected one (c13); in every other run they coincide.

\emph{S1 (task level).} The McNemar bound at 4 bits certified in every run, the 32B runs included. The mixture test of \cref{prop:heterotask}, which is valid when tasks differ in difficulty, also certifies the sign in every run (32B: 12.4 to 16.8 bits against 8.32 needed; \texttt{results/a5\_mixture\_bits.csv}).
\emph{S2 (text price).} The selected configurations cost 89 (c06) to 425 bits as text, and the 16 configurations cost 88.6 to 434.5; all are above the 67.68-bit limit of \cref{prop:imposs}. No run certified at the text price with any environment-level bound or with the task-level bound; the closest is 14B seed 0 at the task level ($-2.0$ points at 89 bits).
\emph{S3 (sealed scenes).} On the 36 sealed scenes the selected configuration's gain was at least its search-scene bound in every run, and its 0-bit environment-level bound was positive in 7 of 9 runs (all 7B and 14B runs and 32B seed 2).
\emph{S4 (tokens).} The selected configurations used 1.8 to 4.2 times the default's tokens per episode; no episode overflowed the context.
\emph{S6 (scene subsampling).} \cref{tab:a5sub} gives the certified fraction by $n$. As predicted, it increases with $n$ and is lower at $n=12$ than at $n=72$ for the 7B and 14B agents. For the 32B agent it is 0 at every $n$, so the prediction fails for that agent: nothing certifies at $n=72$ either.
\emph{S7 (runner-up).} The selected configuration beat the runner-up by $-0.5$ to $+2.1$ points, and no run certified the difference at 8 bits at either level.
\emph{S5 (registered as exploratory; coded after the runs in \texttt{harness/s5\_exploratory5.py}).} Selecting the configuration with the highest search success gives the registered selection in 8 of 9 runs; in 7B seed 0 it gives c15, with the same 4-bit bound ($+10.4$). A 36/36 holdout inside the search scenes, which selects by success on 36 scenes and certifies against c00 at 0 bits on the other 36, certified in all 7B and 14B runs ($+4.6$ to $+14.4$ points) and in no 32B run ($-4.1$ to $-3.7$). Knob main effects on the search scenes (points, mean over seeds; 7B, 14B, 32B): two demonstrations $+14.4$, $-35.9$, $+3.3$; the ``Think:'' line $-3.8$, $+9.9$, $+2.6$; the list of valid commands $+10.0$, $+23.2$, $+3.6$; the expert strategy text $+10.5$, $+9.1$, $+4.8$. The demonstrations, which come from the first study, help 7B and hurt 14B; no knob moves 32B by more than 5 points.

\emph{Exploratory: fixed number of tasks.} S6 keeps all six games of each sampled scene, so it changes $N$ with $n$. \cref{tab:a5fixN} holds $N=72$ and draws $n$ scenes with $72/n$ games each (50 draws per run; \texttt{harness/explore\_fixedN5.py}). The task-level certified fraction of the selected configuration does not depend on $n$ for the 7B and 14B agents, while the environment-level fraction rises from 0 at $n=12$ to 0.65 (7B) and 0.71 (14B) at $n=72$.

\emph{Exploratory: more scenes.} For the 32B runs we resampled the 72 search scenes with replacement to $n'$ scenes and re-applied the selection rule (30 resamples per $n'$ and seed; \texttt{harness/explore\_scenes\_needed5.py}). The selected bound was positive in 39\% of resamples at $n'=72$, 97\% at 144 and all at 216 and 288 (median bounds $-1.0$, $+3.6$, $+5.4$ and $+6.1$ points). The observed 72 scenes certified in none of the three runs, against 39\% of resamples of the same size, so the resampling is optimistic: duplicated scenes make the winner of 15 comparisons look better than it is. With that caveat, a gain of the 10 points that 32B shows needs about twice as many scenes as ALFWorld's training split leaves for search.

\begin{table*}[t]
\centering
\caption{ALFWorld study, every run (points; $\delta=0.05$; search scenes unless stated). Default: success of c00. Gain: environment-level gain of the selected configuration. $+/-$: scenes with $D_j>0$ and $D_j<0$. Bet, kl: environment-level bounds at 4 bits. Prod: product-bet evidence in bits (8.32 needed at 4 bits). $n_{10}/n_{01}$: discordant tasks. Task: McNemar bound at 4 bits. Text: price in bits and the betting bound at that price. Sealed: gain and 0-bit betting bound on the 36 sealed scenes. RU: runner-up, its gap to the selected configuration and the betting bound on that gap at 8 bits. Tok: mean tokens per episode, selected/default, in thousands.}
\label{tab:a5runs}
\scriptsize\setlength{\tabcolsep}{1.6pt}
\input{tables/table_a5_runs.tex}
\end{table*}

\begin{table}[t]
\centering
\caption{Exploratory: certified fraction at 4 bits with $N=72$ tasks drawn as $n$ scenes $\times$ $72/n$ games (50 draws per run, 3 runs per agent). Scene level: environment-level betting bound of the selected configuration positive. Task level: McNemar bound of the selected configuration positive.}
\label{tab:a5fixN}
\small
\input{tables/table_a5_fixedN.tex}
\end{table}

\begin{table}[t]
\centering
\caption{S6: fraction of the 50 random subsets of $n$ search scenes (per run; 150 per agent) in which the selection rule certified at 4 bits, and the median selected gain and bound (points).}
\label{tab:a5sub}
\small
\input{tables/table_a5_sub.tex}
\end{table}

\section{Coding pilot study (v2): details}
\label{app:positive}
\paragraph{Summary.} This pilot motivated the pre-registered replication of \cref{sec:positive} (\cref{app:positivev3}); the following paragraphs were the main-text account of the pilot in earlier drafts.

We pre-registered a structured scaffold space of $K=12$ configurations, namely reasoning on/off $\times$ two worked examples on/off $\times$ 0/1/2 repair rounds driven only by the examples in the problem statement, under a uniform prior ($b=\log_212=3.585$ bits), and compared it with free-text scaffold proposals priced by $-\log_2p_{\rm LM}$ under Qwen2.5-7B-Instruct, a fixed default, and a 50/50 holdout. The pool is $N=541$ HumanEval+/MBPP+ tasks \citep{chen2021codex,austin2021mbpp,liu2023evalplus}; the agents are 4-bit Qwen2.5-Coder-Instruct models \citep{hui2024qwen25coder} of 0.5B (3 seeds), 1.5B and 3B (1 seed each) on CPU, five model-seed runs in total. The knob space, harness and analysis were designed by the AI research assistant; the free-text proposals were written by the agent models.

\emph{The pre-registered primary endpoint was not met.} The certification-aware structured arm certified a positive task-level gain under the pre-registered discordant-pair certificate (\cref{prop:cpdisc}) in 1 of 5 runs (3B: gain $+3.0$ points, $L=+0.15$ points); the pre-registered criterion was at least 5 of 9 planned runs, unchanged by the amendment that reduced the study to five runs. Free-text arms certified 0 of 5, and all 20 free-text proposals (51.6--749.6 bits) lowered success. No environment-level certificate succeeded in any arm or run (13 topic families, 48 fine families), as \cref{prop:imposs} predicts.

\emph{Mechanism.} Structured search selected a repair configuration in every run (gain $+1.5$ to $+3.0$ points); repair acts only on visible failures, so discordance is almost one-sided ($n_{01}\le1$). With $n_{01}=0$, an exact conditional McNemar certificate is positive if and only if $n_{10}\ge\lceil b+\log_2(2/\delta)\rceil$, so each clean win buys one bit: 9 clean wins at 3.585 bits and 337 at 331 bits. Under this certificate, added after the 0.5B results were seen and hence exploratory, the selected configuration is certified in 4 of 5 runs at 3.585 bits. The \emph{same} configuration with the \emph{same} outcomes, priced as text under the LM prior at 331--337 bits, is certified in none. The certified magnitudes are tiny (at most $0.46$ points): what is certified is the sign of a small gain.

\paragraph{Pre-registration and amendment.} The protocol was frozen in a pre-registration file before any pool outcome was observed; the only runs before the freeze were plumbing checks on three hand-written pseudo-tasks outside the pool. It fixes the pool, the outcome, the environment families and splits, the knob space, the default, the priors, the certificates, the seven arms and the primary endpoint: arm~2 (structured, certification-aware) certifies $L>0$ in at least 5 of 9 model-seed runs and arm~5 (free text, certification-aware) in fewer. Amendment~1 was filed before any local-model call on a pool task. It replaced the pre-registered hosted agents by local models because a platform cap of 2.0M tokens per kernel was reached after 1,027 hosted calls, whose outcomes were never evaluated or inspected. Everything else is unchanged by the amendment. Only 5 of the 9 planned model-seed runs were completed, with 4 free-text proposals per run instead of 6 and at most 1,024 generated tokens instead of 3,000.

\paragraph{Setup.} Pool: HumanEval+ v0.1.10 and MBPP+ v0.2.0, $N=541$ tasks (HumanEval/32 is excluded because its canonical solution fails our evaluator). Outcome: the EvalPlus base and plus tests both pass, executed in forked, network-blocked subprocesses with time limits. Agents: Qwen2.5-Coder-Instruct 0.5B, 1.5B and 3B, \texttt{q4\_0} GGUF, llama.cpp on CPU, temperature 0.8, top-$k$ 100; 30,982 local calls. Knobs: reasoning $\{0,1\}$ $\times$ worked examples $\{0,2\}$ $\times$ visible-test repair rounds $\{0,1,2\}$, default $(0,0,0)$. Free-text proposals are written by the agent model (round~2 sees split-A pass rates) and priced by $-\log_2p$ under Qwen2.5-7B-Instruct with a fixed meta-prompt; the prices under a 3B scoring model correlate at $r=0.991$. Environments: 13 topic families (primary) and 48 fine families. All certificates use $\alpha=\delta2^{-b}$ with $\delta=0.05$.

\paragraph{Certificates.} The pre-registered certificate is the exact discordant-pair bound of \cref{prop:cpdisc}. It has a floor of about $\ln(2/\alpha)/N$ on the loss rate even when $n_{01}=0$, which makes it conservative for one-sided discordance. The exact conditional McNemar certificate was added post hoc. It combines, by a union bound, a Clopper--Pearson interval for the discordance rate and a conditional Clopper--Pearson bound on $\theta=p_{10}/(p_{10}+p_{01})$. Its sign claim is exact at level $\alpha$ and its size claim at $3\alpha/2$ (\cref{cor:mcnemargain}); a Monte Carlo check gave violation rates of the size claim at most $\alpha$ on the configurations we tried. With $n_{01}=0$ it certifies a positive gain if and only if $n_{10}\ge\lceil b+\log_2(2/\delta)\rceil$; a numerical search matches this closed form at every price (\cref{tab:cleanwins}). It must be pre-registered before any replication.

\begin{table}[!ht]
\centering
\caption{Minimum number of clean wins ($n_{10}$ with $n_{01}=0$) for a positive certified gain at $N=541$, $\delta=0.05$.}
\label{tab:cleanwins}
\small
\begin{tabular}{lrrrrrrr}
\toprule
bits $b$ & 0 & 3.585 & 4.585 & 39.9 & 51.6 & 138.2 & 331 \\
\midrule
exact McNemar (post hoc) & 6 & 9 & 10 & 46 & 57 & 144 & 337 \\
discordant pair (pre-registered) & 9 & 15 & 17 & 79 & 99 & 229 & 433 \\
\bottomrule
\end{tabular}
\end{table}

\paragraph{Further results.} The structured empirical-best arm selected the same configuration as arm~2 in all five runs. A mixture prior (4.585 bits) gives a positive McNemar certificate in 4 of 5 runs and a positive discordant-pair certificate in none. The 50/50 holdout (select on 273 tasks, certify on 268 at 0 bits) selected the repair configuration in every run; it certifies a positive gain in 0 of 5 runs with the discordant-pair bound and 3 of 5 with McNemar. For 3B, where the full-pool certificate succeeds, the holdout fails ($5/0$ on the certification half): on this pool, paying 3.6 bits costs less than paying half of the data. Pooling the three 0.5B seeds does not certify a gain (split-kl $L=-0.19$ points at 0 bits). At the environment level, even the default compared with itself has a Chernoff--kl lower bound of $-0.61$ at $n=13$, and betting on the 48 fine families gives $-0.17$ to $-0.18$ for the selected arm; certifying a family-level gain of 2--3 points would need hundreds of families. The free-text arm conflates the price of text with the quality of small proposers, which often drifted off task; the ``same configuration, LM price'' arm isolates the price. The LM-prior prices were recomputed with a CPU-only build and differ from the pre-registered values by less than 1\% (for example 336.1 versus 337.0 bits). The task-level estimand treats the 541 tasks as an i.i.d.\ sample.

\clearpage
\input{tables/table_positive.tex}

\begin{figure}[!ht]
\centering
\includegraphics[width=0.95\textwidth]{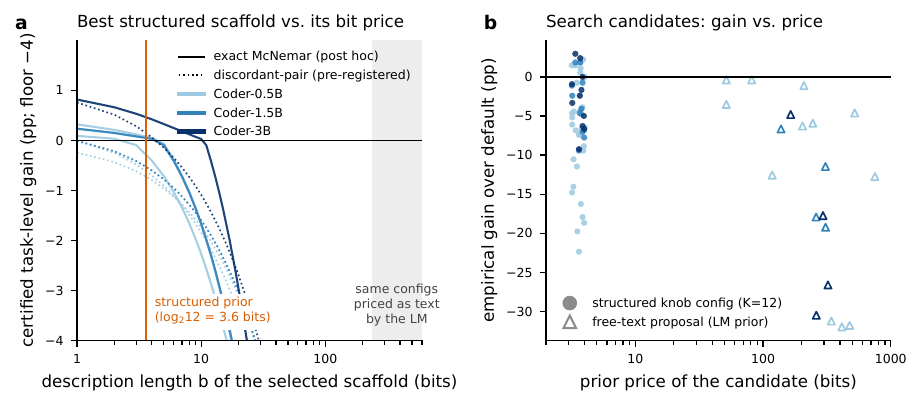}
\caption{Coding study. (a) Certified task-level gain of the best structured scaffold as a function of the bit price charged for it; the vertical line is the structured prior (3.585 bits) and the shaded band the LM-prior price of the same configurations. (b) Empirical gain over the default against the prior price of every candidate: structured configurations (circles) and free-text proposals (triangles).}
\label{fig:positive}
\end{figure}

\begin{figure}[!ht]
\centering
\includegraphics[width=0.95\textwidth]{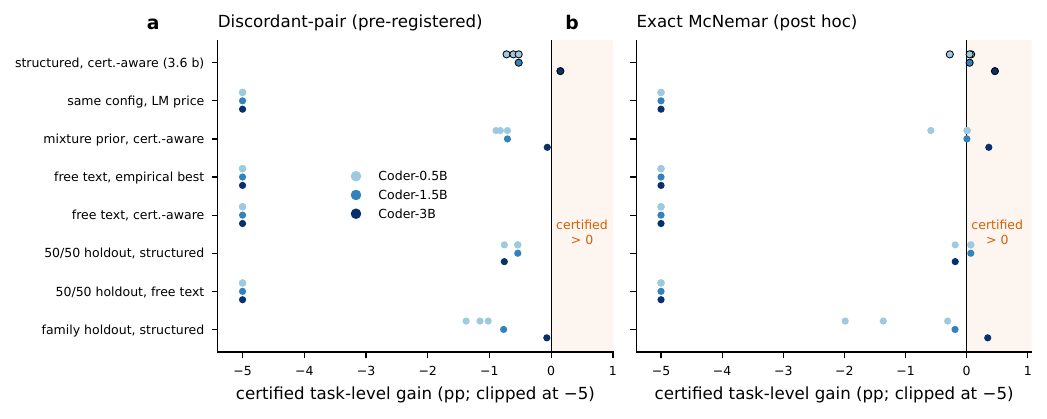}
\caption{Certified task-level gain by arm and run under (a) the pre-registered discordant-pair certificate and (b) the post hoc exact McNemar certificate (values clipped at $-5$ points).}
\label{fig:arms}
\end{figure}

\clearpage
\clearpage
\section{Pre-registered coding replication (v3): details}
\label{app:positivev3}
\paragraph{Protocol.} The pre-registration was written and frozen before any v3 agent call on a pool task (2 December 2026); before the freeze the only model calls were a plumbing pilot on three pseudo-tasks outside the pool, one discarded hosted call of the proposer, and the outcome-blind LM pricing of the 16 structured configurations. The pool is the 541 HumanEval+ (163) and MBPP+ (378) tasks of the pilot; the outcome is passing both the base and the plus tests. The sealed split (169 tasks) was formed within topic families by hashing task identifiers, and each run's sealed tasks were run only after its selections had been appended to the selection log. The agents are Qwen2.5-Coder-1.5B and 3B-Instruct (4-bit, llama.cpp, CPU; temperature 0.8, top-$k$ 100, at most 1{,}024 tokens; seeds 0, 1, 2), with 32{,}311 local agent calls in total. The free-text proposer was a hosted LLM (24 accepted proposals, 24 hosted calls, about 134k tokens; 2 proposals per round, round~2 seeing split-A pass rates), and proposals were priced by $-\log_2p_{\rm LM}$ under Qwen2.5-7B-Instruct (robustness: 3B) with the pilot's meta-prompt as context. Hosted agents were not used because of a per-kernel ceiling of 2.0M tokens, and 7B agents were not run because they did not fit the time budget. No task cut was needed; the six runs finished about 16.3 hours after the freeze.

\paragraph{Pre-registered endpoints.} Primary: arm~2 (certification-aware structured search, $b=4$, exact conditional McNemar) certifies $L>0$ in at least 5 of 6 runs; result 6 of 6. S1: median arm-2 bound at least 2 points; result $6.0$ (range $2.7$--$8.2$). S2: the arm-2 configuration at its LM price certifies in 0 runs, and certification-aware free text certifies in fewer runs than arm~2; results 0 of 6 and 0 of 6. S3: coverage of at least 95\% with no strict violation on the sealed tasks; result 29 of 30 ($96.7\%$), 0 strict violations. S4: arm~2 certifies in at least as many runs as the structured 50/50 holdout; result 6 versus 6. S5: no environment-level certificate (13 topic families, Chernoff-kl, $b=4$) was expected; result 0 of 6.

\begin{table*}[!ht]
\caption{Pre-registered coding replication (v3): $N=372$ search tasks per run, $\delta=0.05$, gains and bounds in percentage points
over the default (one call). Arm 2 selects, among $K=16$ structured configurations (mode/tests/extra attempts), the one with the
largest exact conditional McNemar lower bound $L$ at $b=4$ bits (primary certificate, bold when $L>0$); $L_{\rm dp}$ is the
discordant-pair bound (v2 primary). ``LM price'' certifies the same configuration and outcomes at its price as text under the
Qwen2.5-7B prior. Free text: best of 4 proposals by a hosted model (bits, empirical gain) and the certification-aware free-text
bound. Holdout: select on split A, certify on B ($N_B=181$) at 0 bits. Fresh: empirical gain of the arm-2 configuration on the 169
sealed tasks.}
\label{tab:v3}
\centering\scriptsize\setlength{\tabcolsep}{3pt}
\begin{tabular}{llllrrrrrrrr}
\toprule
Model & seed & arm 2 config & gain & $n_{10}/n_{01}$ & $L$ @4b & $L_{\rm dp}$ @4b & LM price (b, $L$) & best free text (b, gain) & free-text $L$ & holdout $L$ & fresh gain \\
\midrule
Coder-1.5B & 0 & resample/self/3 & +16.4 & 64/3 & \textbf{+8.2} & +8.6 & 483, $-$79.7 & 717, +3.2 & $-$90.5 & +8.1 & +9.5 \\
Coder-1.5B & 1 & resample/self/3 & +14.2 & 55/2 & \textbf{+6.7} & +7.0 & 483, $-$78.0 & 715, +0.0 & $-$90.0 & +5.4 & +11.2 \\
Coder-1.5B & 2 & resample/self/3 & +15.6 & 59/1 & \textbf{+8.0} & +8.4 & 483, $-$78.5 & 633, +2.4 & $-$87.9 & +6.7 & +9.5 \\
Coder-3B & 0 & resample/self/3 & +12.1 & 46/1 & \textbf{+5.3} & +5.5 & 483, $-$75.9 & 693, $-$0.5 & $-$88.6 & +4.2 & +8.9 \\
Coder-3B & 1 & resample/self/3 & +9.7 & 39/3 & \textbf{+3.3} & +3.0 & 483, $-$74.8 & 950, $-$1.6 & $-$83.7 & +3.0 & +7.1 \\
Coder-3B & 2 & resample/self/3 & +8.9 & 36/3 & \textbf{+2.7} & +2.4 & 483, $-$74.0 & 637, $-$3.5 & $-$86.7 & +3.1 & +10.1 \\
\bottomrule
\end{tabular}
\end{table*}

\paragraph{Further results.} Default success on the search tasks was $49.5$, $50.3$ and $51.3\%$ (1.5B) and $64.8$, $63.7$ and $66.1\%$ (3B). The empirically best configuration (arm~3) coincided with arm~2 in all runs, and a 5-bit mixture prior also certified 6 of 6 ($L$ from $+2.4$ to $+7.7$ points). Free-text arms certified 0 of 6 ($L$ between $-95$ and $-84$ points), as did the free-text holdout. The largest budget at which the selected configuration is still certified is 20--49 bits across runs, against 483 bits as text. With $n_{01}=0$ the McNemar bound is positive iff $n_{10}\ge\lceil b+\log_2(2/\delta)\rceil=10$ at 4 bits; at $n_{01}=3$ it needs 17, and the selected configuration had 36--64 wins. Every configuration triggered only by the problem-statement examples had $n_{01}=0$ in all runs; self-written tests added wins and at most 3 losses per configuration and run. Mean gains by configuration (1.5B/3B, over 3 seeds) were $+15.4/+10.2$ (resample, self-written tests, 3 attempts), $+13.0/+8.1$ (resample, examples, 3), $+2.5/+4.2$ (repair, self-written, 3) and $+2.3/+3.1$ points (repair, examples, 3): resampling dominates repair for these small models. The selected configuration used $4.04$ (1.5B) and $3.77$ (3B) calls per task against 1 for the default. Pooled over seeds, split-kl bounds at 4 bits on per-task means are $+7.0$ (1.5B) and $+3.0$ points (3B). At the environment level, Chernoff-kl bounds over 13 topic families were between $-0.71$ and $-0.68$, and betting bounds over 48 fine families between $-0.13$ and $-0.07$, although the per-family mean difference was $+0.09$ to $+0.17$.

\paragraph{Sealed-task validation.} The 30 pre-registered comparisons are the success of arms 1--3 and the gain of arms 2--3 in each run (18 distinct, since arms 2 and 3 coincide). The single miss is the 0-bit Clopper--Pearson bound on the default's success for Coder-3B seed~2: $61.9\%$, against $60.9\%$ on the sealed tasks, whose one-sided 95\% upper bound ($67.2\%$) lies above the bound, so it is not a strict violation; one miss in 30 is consistent with $\delta=0.05$ per comparison. The sealed-task gain of the selected configuration ($+7.1$ to $+11.2$ points) was below its search estimate in 5 of 6 runs, as expected after selection. Re-certifying the selected configuration on the sealed tasks alone at 0 bits gives McNemar bounds of $+1.1$ to $+3.7$ points (exploratory).

\paragraph{Holdout versus full sample (exploratory).} On the pre-registered A/B split the holdout bound was smaller than the full-sample 4-bit bound in 5 of 6 runs. Over 2{,}000 uniformly random 191/181 splits of the search tasks per run, with selection by empirical success on the first part as pre-registered, the full-sample bound was larger in $54$--$64\%$ of splits, and the median holdout bound was $0.0$--$0.4$ points below it. The observed loss counts ($n_{01}\le3$) put $b=4$ just below the exact break-even of $4.4$--$5.7$ bits (\cref{app:holdout}), so the full sample is only slightly more powerful here.

\paragraph{Caveats.} The pool is the pilot's, and the knob space was designed after the pilot's aggregate results, so the sealed split is sealed only relative to the v3 search (all v3 samples are new draws), and (A1) holds for the tasks only up to this design choice. Charging it is possible: the selected configuration stays certified up to 20--49 bits, so an extra charge of up to 16 bits leaves all six certificates positive. Each run had 4 free-text proposals. The comparison is not compute-matched. Only the task-level estimand is certified, with the 372 search tasks treated as an i.i.d.\ sample from the pool.

\begin{figure}[!ht]
\centering
\includegraphics[width=0.9\textwidth]{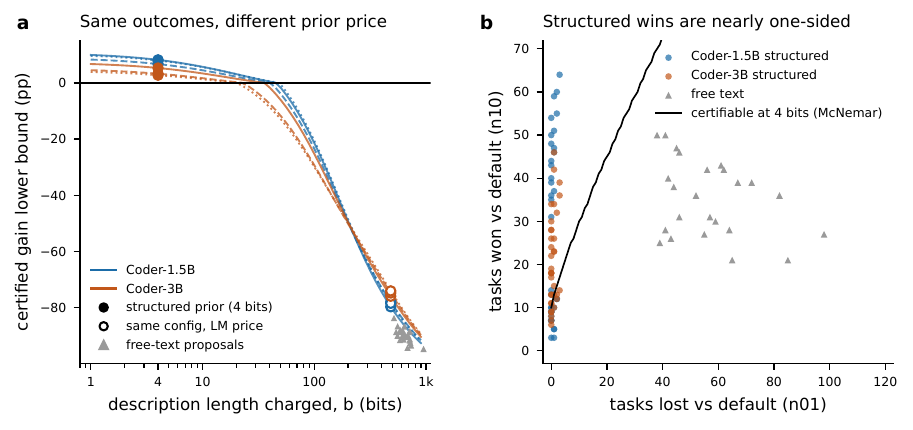}
\caption{Same outcomes, different price (v3 replication, 6 runs, $N=372$ search tasks, $\delta=0.05$).
(a) Exact McNemar lower bound on the gain of the selected configuration as a function of the bits charged (solid, dashed,
dotted: seeds 0, 1, 2); filled circles: uniform structured prior (4 bits); open circles: the same configuration priced as
text under the Qwen2.5-7B prior (483 bits); triangles: the 24 free-text proposals at their own prices.
(b) Wins ($n_{10}$) and losses ($n_{01}$) against the default for all 16 structured configurations in all runs and for the
free-text proposals; the line is the minimum $n_{10}$ that certifies at 4 bits.}
\label{fig:v3bitprice}
\end{figure}

\begin{figure}[!ht]
\centering
\includegraphics[width=0.9\textwidth]{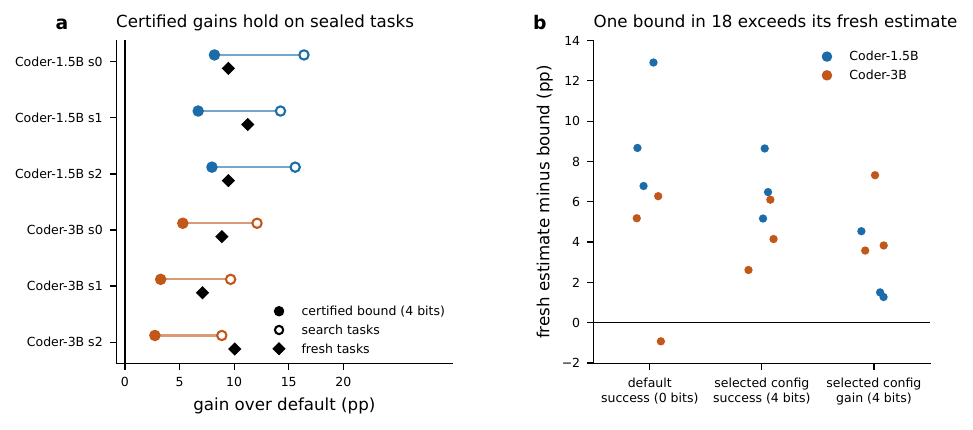}
\caption{Validation on 169 sealed tasks never used for selection. (a) Gain of the selected configuration: certified bound
(4 bits) and estimate on the search tasks, and estimate on the sealed tasks. (b) Sealed-task estimate minus certified bound for
the success of the default (0 bits), the success of the selected configuration and its gain (4 bits), one point per run;
negative values would indicate a bound above the sealed-task estimate.}
\label{fig:v3fresh}
\end{figure}

\section{Pre-registered coding study v4: larger agents, fresh tasks, compute-matched control}
\label{app:v4}
\cref{tab:codingmain} summarizes v3 (\cref{app:positivev3}) and v4 side by side.

\begin{table}[!ht]
\centering
\caption{Coding studies per agent (ranges over 3 seeds; points; $\delta=0.05$). $L$: exact McNemar bound on the gain over the one-call default (its sign is certified at the stated price, its size at 0.58 bits more; \cref{cor:mcnemargain}), at the menu price (4 bits); at the text price (v3: 483 bits; v4: 339--470) it is $-82.4$ to $-72.5$ in every run; CM: over a majority-vote default with as many calls; certified runs in parentheses; sealed: gain on sealed tasks. Full results in \cref{tab:v3,tab:v4}.}
\label{tab:codingmain}
\small\setlength{\tabcolsep}{4pt}
\begin{tabular}{@{}llrrrrr@{}}
\toprule
 & Agent & default & gain & $L$ @4b & CM $L$ & sealed \\
\midrule
v3 & 1.5B & 49--51 & 14.2--16.4 & +6.7--8.2 (3) & --- & 9.5--11.2 \\
v3 & 3B & 64--66 & 8.9--12.1 & +2.7--5.3 (3) & --- & 7.1--10.1 \\
v4 & 7B & 16--18 & 6.0--9.0 & +0.6--2.1 (3) & $-$5.9--+0.1 (1) & 5.7--7.6 \\
v4 & 14B & 23--24 & 5.1--6.4 & +0.3--0.8 (3) & $-$3.3--$-$0.1 (0) & 3.8--6.7 \\
v4 & 32B & 26--30 & 3.4--6.8 & $-$0.9--+1.0 (2) & $-$2.1--+0.4 (2) & 4.8--6.7 \\
\bottomrule
\end{tabular}
\end{table}

\paragraph{Protocol.} v4 answers the three limitations of v3 that matter most: small 4-bit agents, a task pool reused from the
pilot, and gains that were not compute-matched. The pre-registration, code, task list and outcome-blind prices were frozen with
sha256 hashes on 7 December 2026, before any v4 agent call on a pool task. Before the freeze the only model calls were a timing
pilot and a full-pipeline dry run on 20 LiveCodeBench problems outside the pool (outcomes seen, no setting changed), and the
pricing of the 16 structured configurations. \emph{Pool:} all 339 LiveCodeBench \citep{jain2024livecodebench} problems of
releases v5 and v6 with contest dates from 1 October 2024 (AtCoder 214 standard-input programs,
LeetCode 125 functions; 78 contests), none used in v2 or v3. The date filter was chosen as the release of Qwen2.5-Coder-7B-Instruct (September 2024); the pre-registration describes the pool as released after all three agents, which is incorrect: the 14B and 32B weights were published in November 2024 (repositories created 6 November), and 61 problems (42 search, 19 sealed) have earlier contest dates. A dated correction is filed with the pre-registration. Restricted to the 192 search problems dated 6 November 2024 or later, all eight certified runs still certify with no loss (exploratory). The outcome is passing all public and hidden tests under the
LiveCodeBench grading rules (6 s per test). Sealed split: 105 tasks, chosen within platform$\times$difficulty families by hashed
identifiers and run only after each run's selections were logged; search split: 234 (holdout halves 120/114).
\emph{Agents:} Qwen2.5-Coder-7B, 14B and 32B-Instruct \citep{hui2024qwen25coder} in bf16 (vLLM, one A100-80GB; temperature 0.8,
top-$k$ 100, at most 1{,}024 tokens; seeds 0, 1, 2; 9 runs). \emph{Hypothesis spaces:} the v3 knob space, unchanged up to task-format adaptations (self-written tests as input/output pairs or asserts; LiveCodeBench-style feedback messages) ($K=16$,
$b=4$ bits); free-text scaffolds, 4 per run, proposed by Qwen2.5-32B-Instruct (no hosted model was used) and priced by
$-\log_2p_{\rm LM}$ under Qwen2.5-7B-Instruct (bf16; robustness: 32B; exploratory: 7B with the knob menu in context,
\cref{app:menuprior}). \emph{Compute-matched control (arm 9):} for each task, 5 independent samples of the default message;
the compute-matched default with $k$ samples returns, among the first $k$, the program chosen by execution-based majority vote on
the public test \emph{inputs} only (expected outputs are never used). $k^*$ is the selected configuration's maximum number of
agent calls per task (capped at 5), which is at least its mean; arm 9 certifies the selected configuration's gain over this
control with the primary bound at 4 bits. \emph{Endpoints:} primary, arm 2 certifies $L>0$ (exact McNemar, $b=4$, $\delta=0.05$)
in at least 7 of 9 runs; S1, median arm-2 bound at least 2 points; S2, arm 7 (LM price) certifies in no run and arm 5 in fewer
runs than arm 2; S3, sealed-task coverage as in v3; S4, arm 2 certifies in at least as many runs as the holdout; S5, no
environment-level certificate over contests; S6, the number of runs in which arm 9 certifies, with no directional prediction.

\paragraph{Execution.} All 9 runs completed in one job on one A100-80GB (about 11.8 GPU-hours; 49{,}805 model requests, none failed or truncated by the context limit); no task cut was needed. All code, task and price hashes were re-verified after the runs. The runner appends each run's free-text prices to the file that holds the frozen structured prices; its frozen first 48 lines still match. Before the freeze, two pilot jobs on non-pool problems failed (a sampler that could not be compiled on the node, and a race in the evaluator's task table) and were fixed. The analysis re-run on a second machine from the copied episode files reproduced every reported number to within $2\times10^{-16}$.

\input{tables/table_v4.tex}

\begin{figure}[!ht]
\centering
\includegraphics[width=0.85\textwidth]{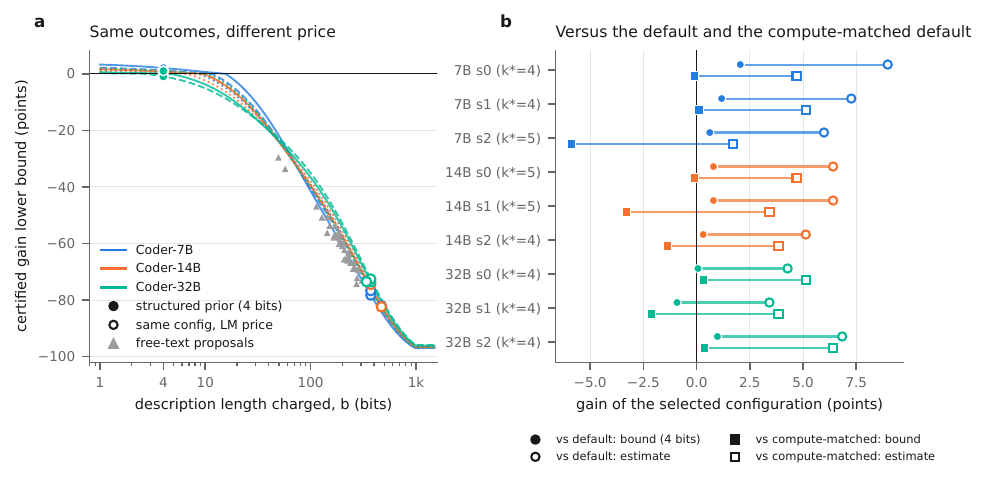}
\caption{v4 (9 runs, $N=234$ search tasks, $\delta=0.05$). (a) Exact McNemar lower bound on the gain of the selected configuration over the one-call default as a function of the bits charged (solid, dashed, dotted: seeds 0, 1, 2); filled circles: uniform structured prior (4 bits); open circles: the same configuration priced as text under the Qwen2.5-7B prior; triangles: the 36 free-text proposals at their own prices. (b) Gain (open) and 4-bit bound (filled) of the selected configuration over the default (circles) and over the compute-matched default with $k^*$ samples and majority vote (squares).}
\label{fig:v4bitprice}
\end{figure}

\begin{figure}[!ht]
\centering
\includegraphics[width=0.85\textwidth]{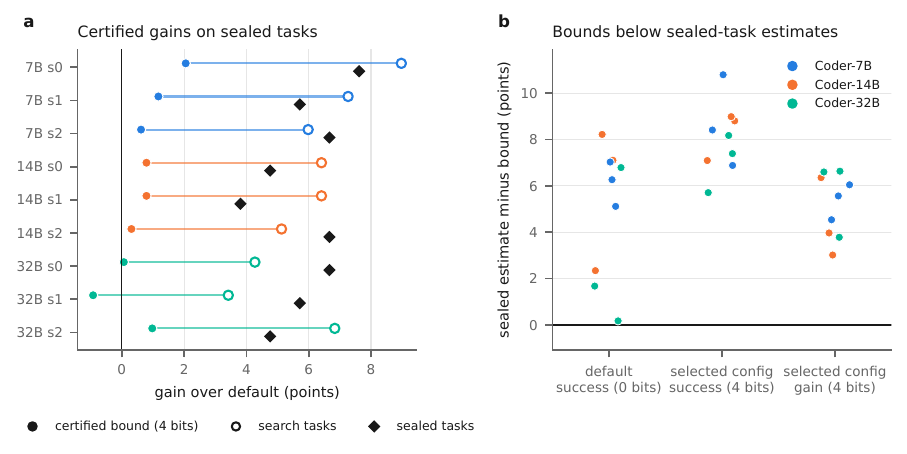}
\caption{v4 validation on 105 sealed tasks. (a) Gain of the selected configuration: certified bound (4 bits) and estimate on the search tasks, and estimate on the sealed tasks. (b) Sealed-task estimate minus certified bound for the 45 pre-registered comparisons (27 distinct points, since arm~3 coincides with arm~2 in every run); negative values would indicate a bound above the sealed-task estimate.}
\label{fig:v4fresh}
\end{figure}

\paragraph{Pre-registered endpoints.} \cref{tab:v4,fig:v4bitprice,fig:v4fresh} give the per-run results. Primary: 8 of 9 runs (threshold 7); the miss, Coder-32B seed~1, has 8 wins and no losses, two short of the 10 that certify at 4 bits. S1 (median arm-2 bound at least 2 points): not met, median $+0.79$ (range $-0.9$ to $+2.1$). S2: the arm-2 configuration at its LM price (339--470 bits under the 7B prior, 301--463 under 32B, 134--250 with the knob menu in context) certifies in 0 of 9 runs, and certification-aware free text in 0 of 9; met. S3: 45 of 45 pre-registered sealed-task comparisons covered, no strict violation; met. S4: arm~2 certifies in 8 runs and the structured 50/50 holdout (114 tasks, 0 bits) in 3; met. S5: no certificate over the 78 contests (Chernoff-kl between $-0.33$ and $-0.30$, betting between $-0.10$ and $-0.07$, against mean per-contest differences of $+0.04$ to $+0.08$), as expected. S6: the gain over the compute-matched default certifies in 3 of 9 runs (Coder-7B seed~1, $+0.1$; Coder-32B seeds 0 and 2, $+0.3$ and $+0.4$ points).

\paragraph{Compute matching.} Majority vote over $k$ default samples is a weak use of extra calls here: at $k^*$ it changes success by $-0.9$ to $+4.3$ points (certified over the one-call default in 3 of 9 runs at 0 bits, exploratory), while the pass@5 oracle (exploratory) is 25--36\% against 16--30\% for one sample. The selected configuration uses 2.6--4.7 calls per task on average and gains $+1.7$ to $+6.4$ points over majority vote at $k^*$ with 0--4 losses, and the three certified runs had 12, 13 and 17 wins against 0, 1 and 2 losses (12 wins with 1 loss did not certify). On the sealed tasks the gain over the compute-matched default is $-1.0$ to $+6.7$ points (positive in 8 of 9). In one of the three certified runs (Coder-7B seed~1) the sealed estimate ($-1.0$) is below the search bound ($+0.1$); this comparison was not pre-registered for coverage and is not a strict violation (one-sided 95\% upper bound $+6.6$). At the selected configuration's mean number of calls instead of its maximum, 3 of 9 runs also certify (exploratory), but a different set (Coder-7B seed~0, Coder-14B seed~2, Coder-32B seed~0; only the last certifies under both), because majority vote does not improve monotonically with the number of samples; the compute-matched verdict is therefore fragile. Two further caveats: the selected configurations use the expected outputs of the public examples while majority vote uses only their inputs, and the matching is by number of calls, not tokens.

\paragraph{Further results.} Exploratory unless stated: as in v3, resampling beats repair, but the advantage shrinks with model size: mean gains over seeds of resample/vis/3 versus repair/vis/3 are $+7.3$ versus $+2.7$ (7B), $+5.7$ versus $+3.8$ (14B) and $+4.7$ versus $+4.1$ points (32B). Self-written tests add nothing over the problem-statement examples for resampling (gains within 0.1 point, at 1.5--1.7 more calls per task) and lower the gain of repair by 0.6--1.1 points. Configurations triggered only by the examples cannot lose a task to the default: all configurations share the first sample, such a configuration returns it whenever it passes the statement's examples, and a task counts as solved only if those examples pass. In the data the two programs are identical in all 4{,}230 such cases. Six of the nine selected configurations are of this type (five of the eight certified ones), so for these runs $n_{01}=0$ and the sign of the gain are fixed by the design, and only the size of the gain is informative. Self-written tests caused at most 2 losses. The selected configuration stays certified up to 2.7--15.7 bits (v3: 20--49), because the fresh problems are harder (default success 16--30\% against 50--66\% in v3) and there are fewer search tasks. Pre-registered secondary results: pooled over seeds, split-kl bounds at 4 bits are $-0.04$, $-0.9$ and $-1.5$ points (7B, 14B, 32B); a 5-bit mixture prior certifies 7 of 9; and the free-text 50/50 holdout certifies 0 of 9. The 36 free-text proposals of Qwen2.5-32B-Instruct are rewordings of the default instruction that stress edge cases and efficiency; they cost 50--308 bits under the 7B prior and changed success by $-7.3$ to $+0.9$ points (33 negative). Priced by the proposer itself they cost 16--157 bits, but without a gain nothing is certifiable at any price.

\paragraph{Caveats.} One model family; 4 free-text proposals per run from an open-weight proposer; the problems postdate the 7B agent but 61 of them predate the 14B/32B weights, the agents' training data are not documented, and contamination is not otherwise controlled; the gains are certified over the one-call default and, in only 3 of 9 runs, over the compute-matched default. Only the task-level estimand is certified, with the 234 search tasks treated as an i.i.d.\ sample from the pool.

\section{Does the LM prior pay for the menu or for the wording? (pre-registered re-pricing)}
\label{app:menuprior}
The v3 configuration resample/self/3 costs 4 bits under the uniform structured prior and 483 bits as text. To separate the
cost of \emph{not knowing the hypothesis space} from the cost of \emph{wording}, we re-priced the 16 structured configurations
and the 24 free-text proposals of v3 under three contexts for the pricing model: the original meta-prompt (\texttt{uncond});
the meta-prompt followed by a plain-language description of the three knobs and their values (\texttt{menu}, primary); and the
meta-prompt followed by the 13 distinct rendered texts as numbered options and an instruction to copy one exactly
(\texttt{menu\_verbatim}). Six pricing models were
used (Qwen2.5-7B/14B/32B-Instruct and Qwen2.5-Coder-7B/14B/32B-Instruct, bf16). Only the price changes; the v3 outcomes are
those of \cref{tab:v3}. Contexts, models, scoring code and analysis were pre-registered and hash-frozen before any
menu-conditioned score was computed, and every verdict is reported.

\begin{table}[H]
\centering
\caption{Price of the v3 configuration resample/self/3 (bits) and number of v3 runs (of 6) in which it certifies $L>0$ at that
price (exact McNemar, $\delta=0.05$). The configuration's largest certifiable budget is 20--49 bits per run.}
\label{tab:menuprior}
\small\setlength{\tabcolsep}{5pt}
\begin{tabular}{lrrrc}
\toprule
Pricing model (bf16) & \texttt{uncond} & \texttt{menu} & \texttt{menu\_verbatim} & certified runs (uncond / menu / verbatim) \\
\midrule
Qwen2.5-7B-Instruct & 506.6 & 223.0 & 6.5 & 0 / 0 / 6 \\
Qwen2.5-14B-Instruct & 468.4 & 201.7 & 7.2 & 0 / 0 / 6 \\
Qwen2.5-32B-Instruct & 476.3 & 196.7 & 0.3 & 0 / 0 / 6 \\
Qwen2.5-Coder-7B-Instruct & 368.3 & 155.7 & 10.4 & 0 / 0 / 6 \\
Qwen2.5-Coder-14B-Instruct & 368.2 & 180.7 & 9.0 & 0 / 0 / 6 \\
Qwen2.5-Coder-32B-Instruct & 451.7 & 222.4 & 2.0 & 0 / 0 / 6 \\
\bottomrule
\end{tabular}
\end{table}

\paragraph{Results.} All three expectations stated in advance held for all six pricing models (\cref{tab:menuprior}).
Describing the menu halves the price (156--223 bits instead of 368--507), but the configuration still costs 3--11 times its
largest certifiable budget, so it certifies in 0 of 6 runs under every model. Listing the rendered texts verbatim lowers the
price to 0.3--10.4 bits, and the configuration certifies in 6 of 6 runs under every model ($L$ between $+1.2$ and $+10.4$
points). The 24 free-text proposals cost 366--942 bits under every model and context and certify in none. Charged its own LM
price, certification-aware search over the 16 configurations selects the default (0 of 6) under \texttt{uncond} and
\texttt{menu}, and resample/self/3 or /2 (6 of 6) under \texttt{menu\_verbatim}. The bf16 Qwen2.5-7B \texttt{uncond} prices
reproduce the paper's 4-bit-quantized prices with a median relative difference of $2.5\%$ (resample/self/3: 506.6 against
483 bits; the largest relative difference, $+10\%$, is for the shortest text, the default instruction).

\paragraph{Reading (exploratory).} Under \texttt{menu}, the price follows the length of the wording rather than the number of
choices: with Qwen2.5-7B the default text costs 36.6 bits, the six texts that use problem-statement tests 125--138 bits, and the
six that use self-written tests 223--233 bits, so a single binary knob adds about 90 bits through its paraphrase. Told what the knobs are, an LM prior still pays for every token that renders a choice as text; only with the rendered texts
themselves in its context does the price fall to a few bits. Even then the prior is far from uniform (0.3--71.9 bits across the
13 texts and six models, against $\log_2 13=3.7$ bits for a uniform choice), but the verdicts would be the same at a uniform
3.7 bits. Structured choices should therefore be priced with a structured
prior, and LM-likelihood priors reserved for changes that are genuinely free text (\cref{thm:bmsel}).

\section{SWE-bench Multilingual at the repository level}
\label{app:g3}
SWE-bench Multilingual has 300 instances in 41 repositories (1--17 per repository, median 7), so \cref{prop:imposs} allows up
to $41-\log_2 20=36.7$ bits and does not bind at small $b$. \paragraph{A study we did not run.} We asked, before running anything, whether a pre-registered
scaffold search with a fixed open-weight agent could reach a product certificate (\cref{thm:sharp}). It needs
$\sum_j\log_2(1+D_j)\ge b+\log_2(1/\delta)$, i.e.\ 6.3, 7.3 and 8.3 bits at $b=2,3,4$. A constant per-repository gain must be at
least 11.3, 13.2 and 15.1 points in \emph{every} repository. Under an instance-level model with the real repository sizes
(20{,}000 Monte Carlo draws), 80\% power requires a win probability of $0.16$, $0.18$ and $0.20$ per instance with no losses
($0.18$--$0.22$ with 2\% losses): the searched configuration must newly resolve about 48 of the 300 instances while breaking
almost none. On the public board, 16 of the 182 ordered pairs of the 14 Multilingual submissions have this capacity at $b=2$
(11 at $b=4$); every one is a change of model inside the mini-SWE-agent harness family (gains of 12--33 points; 13 of the 16 are against the same,
weakest model), and no pair changes the scaffold with the model fixed. We therefore did not run this study: the expected outcome was a non-certificate, and the benchmark's
container-based evaluation was not available on our cluster. This is a design calculation, not an empirical result.

\paragraph{Public submissions (exploratory).} The 14 public submissions give $14\cdot13=182$ ordered pairs, a charge of 7.51 bits, and 91 pairs in the direction of the larger average over repositories. A certificate needs 11.83 bits of evidence. The product bet with $c=1$ reaches this in 11 pairs (11.9 to 15.7 bits), and the bounds are simultaneous over all 182 ordered pairs. In each of the 11 pairs the lower-scoring system is GPT-5 mini (39.7\% of tasks). The higher-scoring ones are Gemini 3 Flash and Pro, Claude 4.5 and 4.6 Opus, Claude 4.5 Sonnet and Haiku, GLM-5, Kimi K2.5, GPT-5.2 (high), GPT-5.2 Codex and MiniMax M2.5. Average gains over repositories are 24.8 to 32.8 points. The other two pairs against GPT-5 mini gain 22.3 points (Gemini 3.5 Flash, 8.0 bits of evidence) and 16.4 points (DeepSeek 3.2, 7.9 bits), so every pair with an average gain of 25 points or more is certified and no pair has evidence between 8.32 and 11.83 bits. Among the 78 pairs that do not involve GPT-5 mini the largest average gain is 16.4 points (Claude 4.6 Opus over DeepSeek 3.2, 7.8 bits). A mixture over ten stakes certifies 4 pairs, the product bet under a loss limit of 50 points 12, and the $t$-test 16. At the task level the discordant-pair bound certifies 13 pairs. The pairs share one comparator, so they are not 11 independent confirmations. They show a difference between models and say nothing about scaffolds. Script: \texttt{swebench\_audit/robustness/family\_and\_charge.py}; \texttt{results/robustness/multilingual\_pairs.csv}.

\section{Bit accounting in practice}
\label{app:practice}

The certificates of the main text reduce to a simple bookkeeping rule for paired comparisons with pass/fail outcomes. Let $n_{10}$ and $n_{01}$ be the numbers of tasks solved only by the new system and only by the baseline. The \emph{task-level evidence} is $e_{\rm task}=-\log_2\Pr(\mathrm{Bin}(n_{10}+n_{01},\frac12)\ge n_{10})$, the surprisal of the exact one-sided sign-test $p$-value. By \cref{prop:mcnemar}, a comparison charged $b$ bits certifies $\Dtask>0$ at level $\delta$ if and only if $e_{\rm task}>b+\log_2(1/\delta)$; the sign test certifies the sign of the gain, not its size. The exact conditional McNemar bound of the coding studies, which also bounds the size, splits the level and needs one more bit, $e_{\rm task}>b+\log_2(2/\delta)$. At the repository level, the evidence of the product certificate of \cref{thm:sharp} is its log-capital $e_{\rm env}=\sum_j\log_2(1+D_j)$, and it certifies $\Denv>0$ if and only if $e_{\rm env}>b+\log_2(1/\delta)$. (At $\delta=0.05$ equality cannot occur at the task level, since $2^{-b}/20$ is not a binomial tail probability with denominator a power of two; rejecting at equality is also valid.) Because $D_j\le1$, the product bet earns at most one bit per repository, and by \cref{prop:imposs} no top-monotone certificate does better: no repository-level claim costing more than $n-\log_2(1/\delta)$ bits can be certified. None of this is new statistics. Evidence as the log of an e-value or of a betting capital is standard \citep{shafer2021testing,vovk2021evalues,waudbysmith2020betting}, and charging $b=-\log_2\pi(h)$ is a prior-weighted Bonferroni correction. We use bits because they put the price of selection, the evidence of the data and the limits of \cref{sec:theory} in one unit.

With $n_{01}=0$, $e_{\rm task}=n_{10}$, so each bit spent on selection costs exactly one more clean win. \Cref{tab:plan} gives the number of wins needed for other numbers of losses, and the smallest constant per-repository gain that the product certificate can certify. Two examples from the SWE-bench record show the gap between the two levels. The record jump with the most task-level evidence on Verified (SWE-agent with Claude~3 Opus over the RAG baseline with the same model, April 2024; $n_{10}=58$, $n_{01}=14$) has $e_{\rm task}=23.5$ bits, enough for about 19 bits of selection, but $e_{\rm env}=2.24$ bits, short of the $4.32$ bits needed at $b=0$, although it is better on 9 of the 12 repositories and worse on none. The most recent record (December 2025; $n_{10}=33$, $n_{01}=31$) has $e_{\rm task}=1.15$ and $e_{\rm env}=-0.77$ bits.

The code release (\url{https://github.com/ChatterjeeAyan/certifiable-agent-progress}) contains a command-line tool (\texttt{certify/}) that reads per-task outcomes of two systems, with optional repository identifiers, and reports both evidence values, the spendable budget, the McNemar and product lower bounds at a given $b$, and the planning tables below. Its tests reproduce all 15 primary bounds of the coding studies v3 and v4 and check the stored SWE-bench counts. It also prices a selection under a grid, LM or mixture prior. The code release lists both evidence values for each of the 268 parsed public submissions against the record holder at its date (\texttt{evidence\_bits\_submissions.csv}): 9 Verified, 7 Lite and 1 Multilingual submission beat the record of their day with more than $4.32$ bits of task-level evidence, and none has more than $3.4$ bits at the repository level.

\begin{table}[!ht]
\centering
\caption{Planning table ($\delta=0.05$). Left: clean wins $n_{10}$ needed to certify a positive task-level gain over the baseline, by number of losses $n_{01}$ and bits charged $b$ (exact sign test; in parentheses, the McNemar bound on the size of the gain). Right: smallest constant per-repository gain certifiable by the product certificate with $n$ repositories (--- : none), and the largest certifiable budget $n-\log_2(1/\delta)$.}
\label{tab:plan}
\small\setlength{\tabcolsep}{3.5pt}
\begin{tabular}{@{}rccccc@{}}
\toprule
$n_{01}$ & $b=0$ & $b=4$ & $b=8$ & $b=16$ & $b=32$ \\
\midrule
0 & 5 (6) & 9 (10) & 13 (14) & 21 (22) & 37 (38) \\
1 & 7 (8) & 12 (13) & 16 (17) & 25 (26) & 41 (42) \\
2 & 9 (10) & 14 (15) & 19 (20) & 28 (29) & 45 (46) \\
5 & 13 (15) & 20 (21) & 25 (26) & 35 (37) & 54 (55) \\
10 & 20 (23) & 28 (30) & 34 (36) & 46 (47) & 67 (68) \\
20 & 33 (36) & 43 (45) & 51 (53) & 65 (66) & 88 (90) \\
\bottomrule
\end{tabular}\hfill
\begin{tabular}{@{}rcccccc@{}}
\toprule
$n$ & $b=0$ & $b=4$ & $b=8$ & $b=16$ & $b=32$ & max $b$ \\
\midrule
12 & 0.284 & 0.617 & --- & --- & --- & 7.68 \\
20 & 0.162 & 0.334 & 0.533 & --- & --- & 15.68 \\
50 & 0.062 & 0.122 & 0.186 & 0.325 & 0.655 & 45.68 \\
100 & 0.030 & 0.059 & 0.089 & 0.151 & 0.286 & 95.68 \\
\bottomrule
\end{tabular}
\end{table}

\subsection{Exact sign test on the SWE-bench record (exploratory)}
\label{app:signtest}

\begin{figure}[H]
\centering
\includegraphics[width=0.5\textwidth]{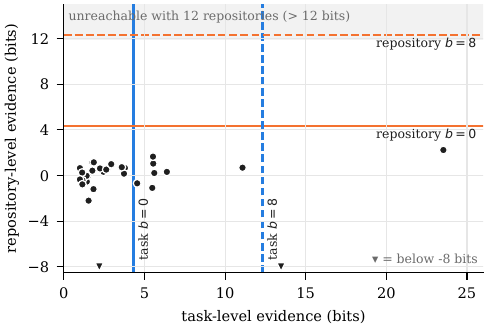}
\caption{Evidence in bits for the 32 record improvements on SWE-bench Verified. Horizontal: $-\log_2$ of the exact sign-test $p$-value over the previous record. Vertical: $\sum_j\log_2(1+D_j)$ over the 12 repositories, the log-capital of the product bet. A claim charged $b$ bits needs $b+4.32$ bits of evidence; McNemar's bound on the size of the gain needs one more.}
\label{fig:bits}
\end{figure}

\paragraph{Same-day records.} The record list orders submissions by date and then by directory name, so submissions with the same date can form consecutive records in alphabetical order. Three Verified records are dated 2 April 2024 (\texttt{rag\_claude3opus}, \texttt{sweagent\_claude3opus}, \texttt{sweagent\_gpt4}); they predate the release of Verified (August 2024) and were evaluated on it afterwards. The two records that certify at $b=8$ with the McNemar bound are steps among them (23.5 and 13.5 bits of sign-test evidence), and so is the one that the bounded-downside and random-effects analyses certify at $b=8$. No record after May 2024 has more than 11.1 bits, below the 12.3 bits that an 8-bit claim needs. Letting the best submission of each date stand for that date leaves 30 jumps; at $b=0$, 7 certify with the sign test, 6 with the McNemar bound and 2 with the mixture test, and at $b=8$ one with each, the step from 4.4\% to the best submission of 2 April 2024 (\texttt{robustness/records\_per\_date.py}).

Earlier versions of the retrospective used the exact discordant-pair bound and the betting bound, which bound the size of the gain; \cref{sec:retro} reports the discordant-pair counts, which are valid under Model~C, and gives the McNemar counts for comparison. The discordant-pair bound has a floor of about $\ln(2/\alpha)/N$ on the loss rate (\cref{app:positive}), so it is conservative when discordance is one-sided. To certify only the sign of a task-level gain, the exact sign test of \cref{prop:mcnemar} is more powerful. We added this analysis after the main retrospective, as a sensitivity check. It uses the stored discordance counts for the jump and pair sets, recomputes the chain and look-back from the per-task outcomes, and changes no other number. The gap between the discordant-pair count (3) and the McNemar count (8) at $b=0$ is the conservatism of the discordant-pair bound; the sign test adds one more. The 9 sign-certifiable jumps carry 61\% of the 74.8-point rise of the Verified record (the 3 discordant-pair-certifiable jumps carry 30\%). \Cref{tab:signtest} gives the counts. With the sign test, 9 of the 32 Verified record jumps are certifiable at $b=0$, 2 at $b=8$, 1 at $b=16$ and none at $b\ge32$; the greedy certified chain has 14, 8, 7, 4 and 3 steps at $b=0,8,16,32,64$ (discordant-pair bound: 9, 6, 4, 3, 2), and a certifiable comparison needs a look-back of a median of 2, 4 and 6 records at $b=0,8,16$ (discordant-pair bound: 3, 6, 8). The repository-level results do not change, because the sign test certifies only $\Pr(D>0)>\frac12$ there, which does not imply $\Denv>0$ (\cref{thm:sharp}). Under Model~C the sign test is proved valid only in the cases of \cref{prop:heterotask}(iii); the mixture test, valid under any heterogeneity, certifies 3, 1 and 0 jumps at $b=0,8,16$, the same as the discordant-pair bound (\cref{app:heterotask}). Code: \texttt{swebench\_audit/robustness/sign\_test\_counts.py}.

\begin{table}[!ht]
\centering
\caption{Certifiable task-level comparisons on SWE-bench at $b=0/8/16/32/64$ bits ($\delta=0.05$) under the exact discordant-pair bound (CP; valid under Model~C, \cref{prop:t3}), the exact conditional McNemar bound on the size of the gain (McNemar) and the exact sign test (sign). Exploratory.}
\label{tab:signtest}
\small\setlength{\tabcolsep}{4pt}
\begin{tabular}{@{}lrccc@{}}
\toprule
Comparison set & $n$ & CP & McNemar & sign \\
\midrule
Verified, record jumps & 32 & 3/1/0/0/0 & 8/2/1/0/0 & 9/2/1/0/0 \\
Verified, mini-SWE-agent record jumps & 6 & 1/1/1/1/1 & 2/1/1/1/1 & 2/1/1/1/1 \\
Lite, record jumps & 17 & 2/0/0/0/0 & 4/1/0/0/0 & 7/1/0/0/0 \\
Multilingual, record jumps & 3 & 0/0/0/0/0 & 1/0/0/0/0 & 1/0/0/0/0 \\
Verified, same-model pairs & 205 & 134/77/44/18/3 & 148/103/77/40/16 & 156/112/79/42/17 \\
Lite, same-model pairs & 192 & 89/45/14/2/0 & 111/70/45/11/0 & 121/76/46/11/1 \\
Verified, adjacent mini-SWE-agent pairs & 38 & 4/1/1/0/0 & 5/3/1/1/0 & 5/3/1/1/0 \\
\bottomrule
\end{tabular}
\end{table}

\section{Extended related work}
\label{app:related}

This appendix compares our results with the closest prior work, topic by topic.

\subsection{Adaptive data analysis, leaderboards and benchmark reuse}
\citet{hardt2014preventing} and \citet{steinke2015interactive} prove that no efficient mechanism can answer more than about $n^2$ adaptively chosen statistical queries accurately. Equivalently, $n=\tilde\Omega(\sqrt k)$ samples are needed for $k$ queries. Mechanisms based on differential privacy, description length and max-information achieve this rate \citep{dwork2015preserving,dwork2015generalization,dwork2015reusable,bassily2016algorithmic}. Information-theoretic bounds express the bias through mutual information \citep{russo2016controlling,xu2017information}. The Ladder \citep{blum2015ladder} bounds leaderboard error through the description length of the released score sequence. Large replication studies found less overfitting than the worst case predicts \citep{recht2019imagenet,roelofs2019meta}. That gap has been explained by model similarity \citep{mania2019model} and by the number of classes \citep{feldman2019advantages}.

\textbf{2026 developments.}
\citet{allouah2026reusable} prove that with $d$ criteria the worst-case test-set size for tracking the best of $k$ adaptively chosen models grows exponentially in $d$. It reaches the $\Theta(\sqrt k)$ cost of general adaptive queries once $d\ge C\log k$ for a constant $C$, that is, with only $O(\log k)$ criteria. They also attack multi-task LLM benchmarks with nondominated-profile feedback. Their nonadaptive Proposition C.1 already gives $N\ge\log k/(256\varepsilon^2)$ with an explicit constant; our lower bound is a different statement. It concerns \emph{certificates}: by \cref{thm:lb,cor:rate}, any procedure that is $\delta$-valid at the global null and certifies a gain $\varepsilon$ for one of $2^k$ candidates with average power $1-\beta>\delta$ needs $\varepsilon^2\ge p(1-p)\big(k\ln2-2\ln\frac1{2(1-\beta-\delta)}\big)/N$, and with outcomes constant within environments $N$ is replaced by $n$ (\cref{thm:lbclust}). The bound is stated in the description length that the Occam certificate pays for, so the upper and lower bounds use the same currency.

\citet{bertran2026fits} is the closest precedent for our use of a language model as a prior; they do not compare full-sample certification with a holdout. LLM research agents search for ML training strategies on 8 datasets. A reproducer agent recovers the explorer's performance from a 32- or 64-token prompt. A one-bit Ladder with $K_{\max}=7$ improvements and $T_{\max}=50$ queries gives simultaneous 95\% intervals with half-widths of about 0.6--2.5 points. Their output-compression bound uses a uniform prior over token strings, $(B+1)\ln|V|$. They note that replacing this term with $-\ln p_{\mathrm{LM}}(m)$ ``remains an open question'' for agent-written strategy prompts. Our work differs in four ways. (i) The hypothesis is an agent scaffold scored on multi-step episodes, not a training recipe scored on i.i.d.\ examples. (ii) We define an LLM-likelihood prior over scaffold programs (\cref{def:prior}); the retrospective analysis uses nominal budgets, and \cref{app:local} reports measured bit counts (95--406 bits) for an actual scaffold search. (iii) Samples are grouped into environments, so the certificate can target $\mu_{\mathrm{env}}$. (iv) We certify retrospectively, without control over the feedback channel. In \citet{bertran2026fits} the Ladder controls that channel by design.

\citet{sun2026reuse} (REUSE) certify every promotion in a recursive self-improvement loop. They allocate error over all promotion histories and use paired pass/fail lower bounds built from Clopper--Pearson \citep{clopper1934use} and empirical-Bernstein components. They report a minimum detectable improvement of order $\sqrt{2dL/n}$, where $L$ is the log of the inverse per-history error level and $d$ the disagreement rate. Their experiments evolve scikit-learn pipelines, and they report that false promotions fall from up to 20.7\% to 0\%. REUSE presents the union over histories as a multiple-comparison correction; we read it as a description-length argument in the spirit of the Ladder. REUSE needs an i.i.d.\ task model and control of the feedback channel. It does not cluster tasks, use an LLM prior, or analyse public leaderboards. Our lower bounds and the split rule are therefore closest to REUSE in mathematical form. REUSE also proves a first-order lower bound for a class of threshold gates (their Theorem~A1) and compares a running certificate with a direct certificate of total progress (their Proposition~A1). We differentiate by (a) proving a lower bound for every valid certifier rather than for a class of threshold gates, with explicit constants; (b) treating the clustered setting, including the repository-level impossibility result; (c) a split rule that corrects for the selection bias of the full-sample estimate (\cref{app:split}); and (d) addressing post-hoc certification of systems tuned outside any gate.

\subsection{Statistical evaluation of LLMs and agents}
\citet{miller2024adding} recommend clustered standard errors for grouped questions. They report clustered errors up to $3.05\times$ the naive ones on DROP. They also recommend inference on question-level paired differences. \citet{bowyer2025position} show that CLT intervals under-cover below a few hundred items. \citet{madaan2024quantifying} quantify seed and item variance. \citet{cameron2015practitioner} review cluster-robust inference in econometrics. Our environment-level certificate adopts the clustering idea but replaces asymptotic sandwich errors with finite-sample bounds on cluster means: kl-inverse via Maurer's lemma, with empirical Bernstein for comparison \citep{maurer2004note,maurer2009empirical}. This matters on SWE-bench, where the number of clusters is small (12 repositories in Verified).

Agent-specific work focuses on ranking reliability. \citet{hardy2026reliability} fit a Bayesian variance decomposition to 22 agent benchmarks. On the nine HAL benchmarks, fixed model--scaffold systems rank reliably (0.935--0.994), whereas underlying models rank less reliably (0.148--0.841). \citet{huang2026rank} label pairwise claims as unsupported, verifier-sensitive, underpowered, target-sensitive or stable, using bootstrap intervals. Among the 45 top-10 pairs on SWE-bench Verified, 39 are underpowered, and a simultaneous interval resolves none. They also use equal-repository weighting as an alternative target. \citet{huang2026howmany} replay partial runs to find the smallest task budget that reproduces full-benchmark pairwise decisions (90\% of SWE-bench Verified). They state that claims about future tasks need a different model. \citet{huang2026paircount} show that all-pairs comparisons have an effective sample size set by the number of configurations. \citet{liu2026converged} find that exact McNemar tests separate none of 29 adjacent top-30 SWE-bench Verified pairs. They also observe within-model scaffold ranges of up to 29.8 points. \citet{gao2026anytime} construct anytime-valid, FWER-controlled confidence graphs. Their estimand is mean performance on the fixed benchmark over run randomness, and they state that it does not cover unseen items. \citet{khosravi2026certified} attach anytime-valid corruption budgets to leaderboard claims.

\citet{xu2026sota} is the closest work to our SWE-bench audit. They correct rank-induced bias with an $m$-out-of-$N$ bootstrap over a fixed pool of 173 SWE-bench Verified entries. The tied leaders are adjusted down by 0.90 points, and 13 models fall in the leading tier. They note that 7 of the 13 increases in the 2025 top score were smaller than the estimated inflation. In an appendix robustness check, a repository-cluster multiplier scheme shrinks the Verified top tier from 13 to 4 models. Their target is selection bias among existing submissions under an i.i.d.-task model. They do not bound population success, price scaffold-tuning adaptivity, or use repositories as the unit of a certificate. Our audit adds three elements: population lower confidence bounds on $\mu_{\mathrm{task}}$ and $\mu_{\mathrm{env}}$ of each historical system and of each improvement; pricing of adaptivity in bits; and the repository-level impossibility result (\cref{prop:imposs}), which shows that with 12 repositories no top-monotone certificate can certify a comparison selected from the leaderboard at that level. \citet{yang2026hidden} and \citet{singh2025leaderboard} study undisclosed selection among private variants. That form of adaptivity is complementary to ours.

\subsection{Self-improving agents and harness evolution}
Automated scaffold design \citep{hu2025automated} and self-modifying coding agents evaluated on SWE-bench \citep{zhang2025darwin} make adaptive tuning on the evaluation benchmark routine. Several gates have been proposed to control this. SGM \citep{wu2025sgm} uses e-values and Hoeffding tests with a global error budget. PACE \citep{shawn2026pace} uses paired anytime-valid commit tests. SEA \citep{sengupta2026sea} uses anytime-valid gates around a frozen base model. TRUST \citep{gao2026trust} uses online multiple testing, SAGE \citep{wang2026sage} a statistical acceptance gate, and REUSE is discussed above. A theory of self-improvement under capacity constraints also exists \citep{wang2025statistical}. All of these act \emph{prospectively}: they decide whether to commit the next change. Our select-then-certify rule is a design rule: it decides whether a system should be certified on all $N$ episodes with an Occam penalty or on a pre-registered held-out split. At equal observed success and $\phi=\frac12$, the full-sample certificate wins only below about $2.4$--$2.7$ bits for exact binomial tails and $4.32$ bits for Chernoff--kl tails, and below $8.8$--$11$ bits only for the PAC-Bayes-kl form (\cref{prop:split}); selection optimism raises these break-evens (\cref{tab:sim3}).

Several studies measure how harness gains fail to transfer. \citet{ding2026harness} attribute an average of 54\% (overfitting) and 14\% (test-time scaling) of significant search-set gains across 21 settings, including SWE-bench Verified and ALFWorld; on ALFWorld, one evolved harness became a deterministic controller that makes no LLM calls. \citet{xia2026rrsi} regularise harness evolution (annealed edit budgets, evidence-aware credit assignment, conservative selection), and \citet{xia2026transharness} evolve intervention policies from same-task success--failure contrasts so that gains transfer beyond the evolution benchmark. In a 480-episode $\tau$-bench study, \citet{xu2026selection} find that the 3.75-point discovery-set gain of the selected workflow over ReAct is 0.0 points on separate confirmation tasks. \citet{hu2026winners} model keep-if-better self-improvement as selection under measurement noise; in their pre-registered instruction-rewriting loops, the final selection-set score exceeded held-out accuracy by 13--20 points with 16 selection items and by 1--5 points with 256. \citet{anon2027searchop} find that the apparent advantage of selected search operations in automatic agent design shrinks from 2.17 to 0.65 points on re-evaluation, which is the winner's curse at the level of individual search steps. \citet{shah2026holdout} show that a best-of-$N$ policy's value has an exactly unbiased estimate from a fixed score matrix if and only if selection uses fewer scores than observed ($J<K$), with unbiased minimax risk of order $\sigma^2/\sqrt K$ attained by a holdout; they study point estimation, whereas \cref{prop:split} compares lower confidence bounds. Given this body of evidence, our local scaffold-search experiment is not offered as a new demonstration of overfitting. It measures what certification costs: the description lengths of searched scaffolds under the LLM-likelihood prior, and which gains remain certifiable at the task and scene levels. It does not measure coverage on fresh environments.

\subsection{PAC-Bayes and compression certificates for LLMs}
PAC-Bayes \citep{mcallester1999pac,langford2005tutorial,dziugaite2017computing} and compression bounds are non-vacuous for neural networks \citep{lotfi2022pac} and for LLM pre-training at the document level \citep{lotfi2024nonvacuous} and the token level \citep{lotfi2024unlocking}. They also hold for RLVR-tuned LLMs with compressed adapters \citep{zhu2026nonvacuous} and for fine-tuned LLM judges \citep{lamb2026tight}. \citet{akinwande2024understanding} bound prompt-engineered classifiers using an LM prior over prompts. \citet{madras2025prompts} tighten such bounds with data-dependent perplexity priors. \citet{li2026anytime} give anytime-valid PAC-Bayes certificates for adaptive test-time scaling. Environment-level PAC-Bayes appears in robot control, where each sample is an environment \citep{majumdar2021pac}, and in lifelong learning \citep{pentina2014pac}. These are the nearest precedents for treating environments as the unit. None of these works certifies multi-step agent success on software or web environments, prices a scaffold program by its LLM likelihood, or certifies a public leaderboard retrospectively.

\subsection{Benchmark validity (scope)}
Our certificates take the benchmark's success labels as given. Weak or overspecified tests and solution leakage in SWE-bench \citep{aleithan2024swebench,wang2026solved,yu2026sweabs}, memorisation \citep{liang2025swebench}, and decontaminated or harder successors \citep{badertdinov2025swerebench,deng2025swebenchpro} all change what the empirical success estimates. They are complementary to our analysis. Agent-benchmark checklists \citep{kapoor2025agents,zhu2025establishing} and contamination audits \citep{yang2026measurement} address construct validity, which a statistical certificate cannot repair.

%% file: tables/tab_swebench_data.tex
\begin{tabular}{lrrrrrrrrrrrrr}
\toprule
& \multicolumn{6}{c}{data} & \multicolumn{4}{c}{task level (median, \%)} & \multicolumn{3}{c}{repository level (median, \%)} \\
\cmidrule(lr){2-7}\cmidrule(lr){8-11}\cmidrule(lr){12-14}
Split & subs. & parsed & tasks & repos & max share & deff & $\hat\mu$ & CP & kl $b{=}8$ & kl $b{=}64$ & $\hat\mu_{\rm env}$ & bet & bet $b{=}8$ \\
\midrule
Verified & 182 & 173 & 500 & 12 & 46\% & 1.85 & 56.6 & 52.8 & 45.5 & 34.4 & 53.5 & 32.8 & 17.0 \\
Lite & 84 & 84 & 300 & 12 & 38\% & 2.27 & 33.5 & 29.0 & 21.2 & 11.4 & 30.6 & 16.7 & 5.5 \\
Multilingual & 14 & 14 & 300 & 41 & 6\% & 1.12 & 67.2 & 62.4 & 53.2 & 38.3 & 68.7 & 58.7 & 49.2 \\
\bottomrule
\end{tabular}

%% file: tables/tab_swebench_certifiable_fraction.tex
\begin{tabular}{llrrrrrr}
\toprule
Comparison set & certificate & $n$ & $b{=}0$ & 8 & 16 & 32 & 64 \\
\midrule
SOTA jumps since 2024 (Verified) & task, exact paired (CP) & 32 & 9 & 3 & 0 & 0 & 0 \\
 & task, betting & 32 & 9 & 3 & 0 & 0 & 0 \\
 & task, kl & 32 & 0 & 0 & 0 & 0 & 0 \\
 & task, emp.\ Bernstein & 32 & 3 & 0 & 0 & 0 & 0 \\
 & repo, betting & 32 & 0 & 0 & 0 & 0 & 0 \\
 & repo, kl & 32 & 0 & 0 & 0 & 0 & 0 \\
 & repo, emp.\ Bernstein & 32 & 0 & 0 & 0 & 0 & 0 \\
\midrule
SOTA jumps since 2024 (Lite) & task, exact paired (CP) & 17 & 12 & 0 & 0 & 0 & 0 \\
 & task, betting & 17 & 18 & 0 & 0 & 0 & 0 \\
 & task, kl & 17 & 0 & 0 & 0 & 0 & 0 \\
 & task, emp.\ Bernstein & 17 & 0 & 0 & 0 & 0 & 0 \\
 & repo, betting & 17 & 0 & 0 & 0 & 0 & 0 \\
 & repo, kl & 17 & 0 & 0 & 0 & 0 & 0 \\
 & repo, emp.\ Bernstein & 17 & 0 & 0 & 0 & 0 & 0 \\
\midrule
SOTA jumps since 2024 (Multilingual) & task, exact paired (CP) & 3 & 0 & 0 & 0 & 0 & 0 \\
 & task, betting & 3 & 33 & 0 & 0 & 0 & 0 \\
 & task, kl & 3 & 0 & 0 & 0 & 0 & 0 \\
 & task, emp.\ Bernstein & 3 & 0 & 0 & 0 & 0 & 0 \\
 & repo, betting & 3 & 0 & 0 & 0 & 0 & 0 \\
 & repo, kl & 3 & 0 & 0 & 0 & 0 & 0 \\
 & repo, emp.\ Bernstein & 3 & 0 & 0 & 0 & 0 & 0 \\
\midrule
same model, diff.\ scaffold (Verified) & task, exact paired (CP) & 205 & 65 & 38 & 21 & 9 & 1 \\
 & task, kl & 205 & 14 & 5 & 3 & 0 & 0 \\
 & task, emp.\ Bernstein & 205 & 43 & 11 & 2 & 0 & 0 \\
 & repo, betting & 205 & 0 & 0 & 0 & 0 & 0 \\
 & repo, kl & 205 & 0 & 0 & 0 & 0 & 0 \\
 & repo, emp.\ Bernstein & 205 & 0 & 0 & 0 & 0 & 0 \\
\midrule
same model, diff.\ scaffold (Lite) & task, exact paired (CP) & 192 & 46 & 23 & 7 & 1 & 0 \\
 & task, kl & 192 & 4 & 1 & 0 & 0 & 0 \\
 & task, emp.\ Bernstein & 192 & 25 & 1 & 0 & 0 & 0 \\
 & repo, betting & 192 & 0 & 0 & 0 & 0 & 0 \\
 & repo, kl & 192 & 0 & 0 & 0 & 0 & 0 \\
 & repo, emp.\ Bernstein & 192 & 0 & 0 & 0 & 0 & 0 \\
\midrule
mini-SWE-agent, adjacent models (Verified) & task, exact paired (CP) & 38 & 11 & 3 & 3 & 0 & 0 \\
 & task, kl & 38 & 0 & 0 & 0 & 0 & 0 \\
 & task, emp.\ Bernstein & 38 & 3 & 0 & 0 & 0 & 0 \\
 & repo, betting & 38 & 0 & 0 & 0 & 0 & 0 \\
 & repo, kl & 38 & 0 & 0 & 0 & 0 & 0 \\
 & repo, emp.\ Bernstein & 38 & 0 & 0 & 0 & 0 & 0 \\
\bottomrule
\end{tabular}

%% file: tables/tab_swebench_certified_chain.tex
\begin{tabular}{lllrrrrr}
\toprule
Split & board & certificate & \multicolumn{5}{c}{certified SOTA steps at $b=$ 0 / 8 / 16 / 32 / 64} \\
\midrule
Lite & all & point estimate & \multicolumn{5}{c}{17} \\
 & & task, exact paired & 6 & 4 & 3 & 2 & 1 \\
 & & task, betting & 6 & 4 & 3 & 2 & 1 \\
 & & repo, betting & 1 & 0 & 0 & 0 & 0 \\
Multilingual & all & point estimate & \multicolumn{5}{c}{3} \\
 & & task, exact paired & 1 & 0 & 0 & 0 & 0 \\
 & & task, betting & 1 & 0 & 0 & 0 & 0 \\
 & & repo, betting & 0 & 0 & 0 & 0 & 0 \\
Verified & all & point estimate & \multicolumn{5}{c}{32} \\
 & & task, exact paired & 9 & 6 & 4 & 3 & 2 \\
 & & task, betting & 10 & 7 & 5 & 4 & 3 \\
 & & repo, betting & 1 & 0 & 0 & 0 & 0 \\
Verified & mini-SWE-agent & point estimate & \multicolumn{5}{c}{6} \\
 & & task, exact paired & 3 & 2 & 2 & 1 & 1 \\
 & & task, betting & 3 & 2 & 2 & 1 & 1 \\
 & & repo, betting & 1 & 0 & 0 & 0 & 0 \\
\bottomrule
\end{tabular}

%% file: tables/tab_swebench_verified_sota_jumps.tex
\begin{tabular}{llrrrrrrrr}
\toprule
date & new SOTA & $\hat\mu$ & $\Delta$ & $n_{10}/n_{01}$ & CP $b{=}0$ & CP $b{=}8$ & bet $b{=}0$ & $\Delta_{\rm env}$ & env bet $b{=}0$ \\
\midrule
2024-04-02 & \texttt{20240402\_rag\_claude3opus} & 7.0 & 2.6 & 24/11 & -0.8 & -3.8 & -0.4 & 1.5 & -26.4 \\
2024-04-02 & \texttt{20240402\_sweagent\_claude3opus} & 15.8 & 8.8 & 58/14 & 4.3 & 0.3 & 4.3 & 15.9 & -17.1 \\
2024-04-02 & \texttt{20240402\_sweagent\_gpt4} & 22.4 & 6.6 & 54/21 & 1.9 & -2.3 & 2.7 & -2.1 & -37.1 \\
2024-05-09 & \texttt{20240509\_amazon-q-developer-agent-202404...} & 25.6 & 3.2 & 61/45 & -2.4 & -7.3 & -2.9 & 7.3 & -24.2 \\
2024-06-12 & \texttt{20240612\_MASAI\_gpt4o} & 32.6 & 7.0 & 71/36 & 1.4 & -3.4 & 1.8 & 4.6 & -24.3 \\
2024-06-17 & \texttt{20240617\_factory\_code\_droid} & 37.0 & 4.4 & 65/43 & -1.2 & -6.1 & -0.6 & 7.2 & -22.7 \\
2024-06-28 & \texttt{20240628\_autocoderover-v20240620} & 38.4 & 1.4 & 56/49 & -4.2 & -9.0 & -4.3 & -3.4 & -31.5 \\
2024-07-21 & \texttt{20240721\_amazon-q-developer-agent-202407...} & 38.8 & 0.4 & 55/53 & -5.2 & -10.1 & -5.7 & 3.2 & -25.5 \\
2024-08-20 & \texttt{20240820\_honeycomb} & 40.6 & 1.8 & 57/48 & -3.8 & -8.6 & -4.0 & -5.5 & -39.7 \\
2024-08-24 & \texttt{20240824\_gru} & 45.2 & 4.6 & 71/48 & -1.3 & -6.4 & -1.6 & 12.6 & -19.8 \\
2024-09-24 & \texttt{20240924\_solver} & 45.4 & 0.2 & 46/45 & -5.0 & -9.6 & -4.6 & 4.9 & -24.5 \\
2024-10-22 & \texttt{20241022\_tools\_claude-3-5-sonnet-updated} & 49.0 & 3.6 & 58/40 & -1.8 & -6.5 & -0.8 & -2.0 & -29.8 \\
2024-10-28 & \texttt{20241028\_solver} & 50.0 & 1.0 & 57/52 & -4.7 & -9.6 & -5.4 & 0.3 & -27.4 \\
2024-10-29 & \texttt{20241029\_OpenHands-CodeAct-2.1-sonnet-20...} & 53.0 & 3.0 & 55/40 & -2.3 & -7.0 & -1.4 & 1.2 & -26.6 \\
2024-11-08 & \texttt{20241108\_devlo} & 54.2 & 1.2 & 45/39 & -3.9 & -8.3 & -4.3 & 2.9 & -25.5 \\
2024-12-02 & \texttt{20241202\_amazon-q-developer-agent-202412...} & 55.0 & 0.8 & 44/40 & -4.3 & -8.7 & -3.9 & -2.0 & -29.4 \\
2024-12-08 & \texttt{20241208\_gru} & 57.0 & 2.0 & 54/44 & -3.4 & -8.1 & -2.5 & 2.7 & -25.9 \\
2024-12-13 & \texttt{20241213\_devlo} & 58.2 & 1.2 & 45/39 & -3.9 & -8.3 & -3.5 & 7.7 & -22.3 \\
2024-12-21 & \texttt{20241221\_codestory\_midwit\_claude-3-5-s...} & 62.2 & 4.0 & 55/35 & -1.2 & -5.7 & -0.9 & -4.4 & -31.5 \\
2025-01-10 & \texttt{20250110\_blackboxai\_agent\_v1.1} & 62.8 & 0.6 & 49/46 & -4.7 & -9.4 & -4.5 & -0.3 & -27.8 \\
2025-01-17 & \texttt{20250117\_wandb\_programmer\_o1\_crossche...} & 64.6 & 1.8 & 54/45 & -3.6 & -8.4 & -3.2 & 4.0 & -24.7 \\
2025-03-16 & \texttt{20250316\_augment\_agent\_v0} & 65.4 & 0.8 & 46/42 & -4.4 & -8.8 & -4.2 & 0.4 & -27.4 \\
2025-04-15 & \texttt{20250415\_openhands} & 65.8 & 0.4 & 39/37 & -4.5 & -8.6 & -3.2 & 2.9 & -26.1 \\
2025-04-30 & \texttt{20250430\_zencoder\_ai} & 70.0 & 4.2 & 50/29 & -0.7 & -5.0 & 0.3 & 2.4 & -25.9 \\
2025-05-15 & \texttt{20250515\_Refact\_Agent} & 70.4 & 0.4 & 31/29 & -4.0 & -7.8 & -3.3 & -0.3 & -28.7 \\
2025-05-19 & \texttt{20250519\_trae} & 70.6 & 0.2 & 31/30 & -4.2 & -8.0 & -3.6 & -1.7 & -28.8 \\
2025-05-22 & \texttt{20250522\_tools\_claude-4-opus} & 73.2 & 2.6 & 44/31 & -2.2 & -6.4 & -2.0 & 5.1 & -24.1 \\
2025-06-03 & \texttt{20250603\_Refact\_Agent\_claude-4-sonnet} & 74.4 & 1.2 & 38/32 & -3.5 & -7.5 & -3.2 & 8.0 & -22.2 \\
2025-06-12 & \texttt{20250612\_trae} & 75.2 & 0.8 & 30/26 & -3.4 & -7.1 & -3.2 & -8.9 & -35.5 \\
2025-08-04 & \texttt{20250804\_epam-ai-run-claude-4-sonnet} & 76.8 & 1.6 & 29/21 & -2.4 & -5.9 & -1.8 & 3.5 & -25.1 \\
2025-09-28 & \texttt{20250928\_trae\_doubao\_seed\_code} & 78.8 & 2.0 & 37/27 & -2.5 & -6.4 & -2.9 & 6.3 & -23.0 \\
2025-12-05 & \texttt{20251205\_sonar-foundation-agent\_claude-...} & 79.2 & 0.4 & 33/31 & -4.1 & -8.0 & -3.5 & -3.9 & -30.5 \\
\bottomrule
\end{tabular}

%% file: tables/tab_swebench_mini_board.tex
\begin{tabular}{lllrrrrrl}
\toprule
date & new record & previous record & $\hat\mu$ & $\Delta$ & $n_{10}/n_{01}$ & CP $b{=}0$ & CP $b{=}8$ & in certified chain at $b=$ \\
\midrule
2025-07-26 & \texttt{mini-v1.0.0\_claude-sonnet-4-20250} & \texttt{mini-v0.0.0-Llama-4-Maverick-17B-I} & 64.8 & 43.8 & 228/9 & 37.8 & 32.2 & 0, 8, 16, 32, 64 \\
2025-08-02 & \texttt{mini-v1.0.0\_claude-4-opus-2025051} & \texttt{mini-v1.0.0\_claude-sonnet-4-20250} & 67.6 & 2.8 & 42/28 & -1.9 & -5.9 & -- \\
2025-09-29 & \texttt{mini-v1.13.3\_sonnet-4-5-20250929} & \texttt{mini-v1.0.0\_claude-4-opus-2025051} & 70.6 & 3.0 & 45/30 & -1.8 & -6.0 & 0 \\
2025-11-18 & \texttt{mini-v1.15.0\_gemini-3-pro-preview} & \texttt{mini-v1.13.3\_sonnet-4-5-20250929} & 74.2 & 3.6 & 44/26 & -1.1 & -5.1 & 8 \\
2025-11-24 & \texttt{mini-v1.16.0\_claude-opus-4-5-2025} & \texttt{mini-v1.15.0\_gemini-3-pro-preview} & 74.4 & 0.2 & 29/28 & -4.1 & -7.8 & -- \\
2026-02-17 & \texttt{mini-v2.0.0\_claude-4-5-opus-high} & \texttt{mini-v1.16.0\_claude-opus-4-5-2025} & 76.8 & 2.4 & 31/19 & -1.6 & -5.1 & 0, 16 \\
\midrule
\multicolumn{9}{l}{\emph{Certified-chain steps whose baseline is not the previous record:}} \\
2025-09-29 & \texttt{mini-v1.13.3\_sonnet-4-5-20250929} & \texttt{mini-v1.0.0\_claude-sonnet-4-20250} & 70.6 & 5.8 & \multicolumn{3}{l}{lower bound 0.93 at $b=0$} & 0 \\
2026-02-17 & \texttt{mini-v2.0.0\_claude-4-5-opus-high} & \texttt{mini-v1.13.3\_sonnet-4-5-20250929} & 76.8 & 6.2 & \multicolumn{3}{l}{lower bound 1.84 at $b=0$} & 0 \\
2025-11-18 & \texttt{mini-v1.15.0\_gemini-3-pro-preview} & \texttt{mini-v1.0.0\_claude-sonnet-4-20250} & 74.2 & 9.4 & \multicolumn{3}{l}{lower bound 0.05 at $b=8$} & 8 \\
2026-02-17 & \texttt{mini-v2.0.0\_claude-4-5-opus-high} & \texttt{mini-v1.0.0\_claude-sonnet-4-20250} & 76.8 & 12.0 & \multicolumn{3}{l}{lower bound 0.33 at $b=16$} & 16 \\
\bottomrule
\end{tabular}

%% file: tables/tab_swebench_holdout_splits.tex
\begin{tabular}{llrrrrrrr}
\toprule
Split & partition & $n_{\rm sub}$ & med.\ $L_H$ & med.\ $L_F^{b=0}$ & held-out easier & \multicolumn{3}{c}{full sample larger at $b=$ 0 / 8 / 16 (\%)} \\
\midrule
Verified & 500 random & 173 & 51.3 & 52.8 & 47 {\scriptsize(3--95)} & 77.6 {\scriptsize(18.5--99.4)} & 12.7 {\scriptsize(0.0--61.3)} & 1.0 {\scriptsize(0.0--6.1)} \\
 & SHA-256 & 173 & 52.9 & 52.8 & 86 & 50.9 & 1.7 & 1.2 \\
Lite & 500 random & 84 & 27.2 & 29.0 & 48 {\scriptsize(6--94)} & 76.2 {\scriptsize(20.2--99.4)} & 13.6 {\scriptsize(0.0--56.0)} & 1.8 {\scriptsize(0.0--9.5)} \\
 & SHA-256 & 84 & 25.5 & 29.0 & 23 & 95.2 & 11.9 & 1.2 \\
Multilingual & 500 random & 14 & 60.7 & 62.4 & 48 {\scriptsize(0--100)} & 77.2 {\scriptsize(21.4--100.0)} & 11.0 {\scriptsize(0.0--57.1)} & 0.4 {\scriptsize(0.0--7.1)} \\
 & SHA-256 & 14 & 57.2 & 62.4 & 0 & 100.0 & 50.0 & 7.1 \\
\bottomrule
\end{tabular}

%% file: tables/tab_alfworld_main.tex
\begin{tabular}{@{}lcrrr@{}}
\toprule
Prior / protocol & sel. & $b$ & task & scene \\
\midrule
Expert-style scaffold, fixed & expert & 0 & $+0.045$ & $-0.043$ \\
No charge (invalid) & h009 & 0 & $+0.075$ & $-0.012$ \\
LLM likelihood & h009 & 315 & $-0.633$ & $-0.909$ \\
Uniform, 8 pre-declared & expert & 3.00 & $+0.022$ & $-0.080$ \\
Index prior & expert & 2.58 & $+0.025$ & $-0.075$ \\
Mixture LLM/index & expert & 3.58 & $+0.018$ & $-0.087$ \\
50/50 holdout & h009 & 0 & $-0.017$ & $-0.091$ \\
\bottomrule
\end{tabular}

%% file: tables/tab_alfworld_scaffolds.tex
\begin{tabular}{@{}lcrrrrrr@{}}
\toprule
Scaffold & round & $b$ (bits) & tokens & success & LB fixed & LB LLM & $b^*$ (task) \\
\midrule
\texttt{h000\_baseline} & 0 & 95.3 & 20 & 0.259 & 0.178 & 0.054 & --- \\
\texttt{h001\_expert} & 0 & 405.8 & 129 & 0.466 & 0.367 & 0.035 & 6.4 \\
\texttt{h002\_r1} & 1 & 182.0 & 284 & 0.281 & 0.197 & 0.030 & --- \\
\texttt{h003\_r1} & 1 & 185.2 & 153 & 0.117 & 0.063 & 0.001 & --- \\
\texttt{h004\_r1} & 1 & 109.9 & 149 & 0.077 & 0.035 & 0.001 & --- \\
\texttt{h005\_r1} & 1 & 136.8 & 155 & 0.037 & 0.011 & 0.000 & --- \\
\texttt{h006\_r1} & 1 & 272.8 & 288 & 0.448 & 0.350 & 0.060 & 3.3 \\
\texttt{h007\_r1} & 1 & 138.9 & 200 & 0.136 & 0.077 & 0.005 & --- \\
\texttt{h008\_r2} & 2 & 271.7 & 293 & 0.438 & 0.341 & 0.057 & 2.1 \\
\texttt{h009\_r2} & 2 & 314.8 & 355 & 0.500 & 0.400 & 0.067 & 11.1 \\
\texttt{h010\_r2} & 2 & 336.0 & 317 & 0.426 & 0.329 & 0.037 & 0.3 \\
\texttt{h011\_r2} & 2 & 305.7 & 315 & 0.478 & 0.379 & 0.062 & 10.1 \\
\bottomrule
\end{tabular}

%% file: tables/tab_alfworld_full.tex
\begin{tabular}{@{}llrrrrrr@{}}
\toprule
Level & Method & Selected & $n$ & bits & cert.\ success & cert.\ gain & valid \\
\midrule
task & \texttt{fixed\_in\_advance:h000\_baseline} & \texttt{h000\_baseline} & 324 & 0.00 & 0.178 & --- & yes \\
task & \texttt{fixed\_in\_advance:h001\_expert} & \texttt{h001\_expert} & 324 & 0.00 & 0.367 & $+0.045$ & yes \\
task & \texttt{naive\_no\_correction} & \texttt{h009\_r2} & 324 & 0.00 & 0.400 & $+0.075$ & no \\
task & \texttt{occam\_llm\_prior(empirical-best)} & \texttt{h009\_r2} & 324 & 314.84 & 0.067 & $-0.633$ & yes \\
task & \texttt{uniform\_prior\_all\_K(empirical-best)} & \texttt{h009\_r2} & 324 & 3.58 & 0.383 & $+0.048$ & no \\
task & \texttt{uniform\_prior\_round1(empirical-best)} & \texttt{h001\_expert} & 324 & 3.00 & 0.353 & $+0.022$ & yes \\
task & \texttt{bound\_minimizing(llm\_prior)} & \texttt{h009\_r2} & 324 & 314.84 & 0.067 & $-0.633$ & yes \\
task & \texttt{gain\_bound\_maximizing(llm\_prior)} & \texttt{h002\_r1} & 324 & 181.98 & 0.030 & $-0.583$ & yes \\
task & \texttt{sample\_index\_prior(bound-max)} & \texttt{h001\_expert} & 324 & 2.58 & 0.355 & $+0.025$ & yes \\
task & \texttt{mixture\_prior(bound-max)} & \texttt{h001\_expert} & 324 & 3.58 & 0.351 & $+0.018$ & yes \\
task & \texttt{mixture\_prior(gain-bound-max)} & \texttt{h001\_expert} & 324 & 3.58 & 0.351 & $+0.018$ & yes \\
task & \texttt{dev\_search+uniform\_K\_on\_rest} & \texttt{h006\_r1} & 247 & 3.58 & 0.287 & $-0.070$ & yes \\
task & \texttt{holdout\_50\_50} & \texttt{h009\_r2} & 170 & 0.00 & 0.350 & $-0.017$ & yes \\
cluster & \texttt{fixed\_in\_advance:h000\_baseline} & \texttt{h000\_baseline} & 108 & 0.00 & 0.134 & --- & yes \\
cluster & \texttt{fixed\_in\_advance:h001\_expert} & \texttt{h001\_expert} & 108 & 0.00 & 0.306 & $-0.043$ & yes \\
cluster & \texttt{naive\_no\_correction} & \texttt{h009\_r2} & 108 & 0.00 & 0.337 & $-0.012$ & no \\
cluster & \texttt{occam\_llm\_prior(empirical-best)} & \texttt{h009\_r2} & 108 & 314.84 & 0.004 & $-0.909$ & yes \\
cluster & \texttt{uniform\_prior\_all\_K(empirical-best)} & \texttt{h009\_r2} & 108 & 3.58 & 0.309 & $-0.057$ & no \\
cluster & \texttt{uniform\_prior\_round1(empirical-best)} & \texttt{h001\_expert} & 108 & 3.00 & 0.283 & $-0.080$ & yes \\
cluster & \texttt{bound\_minimizing(llm\_prior)} & \texttt{h000\_baseline} & 108 & 95.25 & 0.009 & $-0.490$ & yes \\
cluster & \texttt{gain\_bound\_maximizing(llm\_prior)} & \texttt{h004\_r1} & 108 & 109.90 & 0.000 & $-0.790$ & yes \\
cluster & \texttt{sample\_index\_prior(bound-max)} & \texttt{h001\_expert} & 108 & 2.58 & 0.286 & $-0.075$ & yes \\
cluster & \texttt{mixture\_prior(bound-max)} & \texttt{h001\_expert} & 108 & 3.58 & 0.279 & $-0.087$ & yes \\
cluster & \texttt{mixture\_prior(gain-bound-max)} & \texttt{h001\_expert} & 108 & 3.58 & 0.279 & $-0.087$ & yes \\
cluster & \texttt{dev\_search+uniform\_K\_on\_rest} & \texttt{h009\_r2} & 54 & 3.58 & 0.235 & $-0.154$ & yes \\
cluster & \texttt{holdout\_50\_50} & \texttt{h009\_r2} & 54 & 0.00 & 0.272 & $-0.091$ & yes \\
\bottomrule
\end{tabular}

%% file: tables/tab_alfworld_devcond.tex
\begin{tabular}{@{}lrrrr@{}}
\toprule
Scaffold & bits & success (rest) & cert.\ success & cert.\ gain \\
\midrule
\texttt{h001\_expert} & 4.0 & 0.482 & 0.349 & $-0.009$ \\
\texttt{h006\_r1} & 4.0 & 0.413 & 0.285 & $-0.073$ \\
\texttt{h008\_r2} & 20.3 & 0.413 & 0.229 & $-0.172$ \\
\texttt{h011\_r2} & 43.0 & 0.470 & 0.223 & $-0.210$ \\
\texttt{h010\_r2} & 44.3 & 0.417 & 0.181 & $-0.277$ \\
\texttt{h000\_baseline} & 4.0 & 0.267 & 0.160 & --- \\
\texttt{h002\_r1} & 4.0 & 0.259 & 0.153 & $-0.216$ \\
\texttt{h009\_r2} & 155.1 & 0.490 & 0.107 & $-0.517$ \\
\texttt{h007\_r1} & 4.0 & 0.121 & 0.051 & $-0.330$ \\
\texttt{h003\_r1} & 4.0 & 0.105 & 0.041 & $-0.343$ \\
\texttt{h004\_r1} & 4.0 & 0.077 & 0.024 & $-0.362$ \\
\texttt{h005\_r1} & 4.0 & 0.032 & 0.004 & $-0.392$ \\
\bottomrule
\end{tabular}

%% file: tables/table_a5_runs.tex
\begin{tabular}{@{}llcrrcrrrcrrrrrcrrc@{}}
\toprule
Agent & s & sel. & default & gain & $+/-$ & bet & kl & prod & $n_{10}/n_{01}$ & task & text & bet@text & sealed & sealed $L$ & RU & gap & $L$@8 & tok \\
\midrule
7B & 0 & c13 & 33.3 & +25.2 & 51/6 & +10.4 & $-$23.2 & 20.4 & 152/43 & +13.8 & 422 & $-$100.0 & +31.9 & +15.8 & c15 & $-$0.5 & $-$16.4 & 109/26 \\
7B & 1 & c13 & 30.8 & +25.9 & 54/5 & +11.7 & $-$22.5 & 21.9 & 150/38 & +14.6 & 422 & $-$100.0 & +23.6 & +8.9 & c15 & +0.9 & $-$16.0 & 107/26 \\
7B & 2 & c13 & 30.0 & +27.3 & 54/9 & +12.5 & $-$21.2 & 22.5 & 144/26 & +16.3 & 422 & $-$100.0 & +27.3 & +12.1 & c15 & +1.7 & $-$15.4 & 106/26 \\
14B & 0 & c06 & 42.6 & +32.2 & 59/3 & +17.3 & $-$16.4 & 27.0 & 162/23 & +20.7 & 89 & $-$55.6 & +26.9 & +12.1 & c14 & +0.7 & $-$15.1 & 81/31 \\
14B & 1 & c06 & 47.2 & +27.5 & 55/7 & +12.3 & $-$20.9 & 22.1 & 142/23 & +16.6 & 89 & $-$57.5 & +20.1 & +5.6 & c14 & +2.1 & $-$13.8 & 81/30 \\
14B & 2 & c06 & 48.6 & +21.9 & 51/8 & +7.6 & $-$26.4 & 17.8 & 131/36 & +11.4 & 89 & $-$59.3 & +23.1 & +8.3 & c14 & +1.5 & $-$14.4 & 87/29 \\
32B & 0 & c11 & 73.6 & +12.7 & 38/15 & $-$0.3 & $-$34.9 & 10.0 & 87/32 & +4.2 & 425 & $-$100.0 & +0.0 & $-$12.3 & c15 & +0.2 & $-$14.9 & 34/19 \\
32B & 1 & c14 & 78.2 & +9.5 & 33/11 & $-$2.4 & $-$37.8 & 8.0 & 64/23 & +2.3 & 411 & $-$100.0 & +6.0 & $-$6.4 & c06 & +2.1 & $-$13.0 & 64/17 \\
32B & 2 & c15 & 74.7 & +11.1 & 39/14 & $-$1.9 & $-$36.4 & 8.4 & 79/31 & +3.0 & 412 & $-$100.0 & +14.4 & +1.0 & c07 & +0.5 & $-$14.5 & 77/18 \\
\bottomrule
\end{tabular}

%% file: tables/table_a5_fixedN.tex
\begin{tabular}{@{}llrrrr@{}}
\toprule
Agent & & 12$\times$6 & 24$\times$3 & 36$\times$2 & 72$\times$1 \\
\midrule
7B & scene level & 0.00 & 0.02 & 0.35 & 0.65 \\
 & task level & 0.81 & 0.72 & 0.79 & 0.82 \\
14B & scene level & 0.00 & 0.06 & 0.48 & 0.71 \\
 & task level & 0.74 & 0.88 & 0.82 & 0.81 \\
32B & scene level & 0.00 & 0.00 & 0.00 & 0.06 \\
 & task level & 0.23 & 0.16 & 0.12 & 0.15 \\
\bottomrule
\end{tabular}

%% file: tables/table_a5_sub.tex
\begin{tabular}{@{}llrrrrr@{}}
\toprule
Agent & & $n=12$ & $n=24$ & $n=36$ & $n=48$ & $n=72$ \\
\midrule
7B & certified & 0.00 & 0.01 & 0.68 & 1.00 & 1.00 \\
 & gain & 30.6 & 27.8 & 27.3 & 27.1 & 25.9 \\
 & $L_{\rm env}$ & $-$29.9 & $-$8.2 & +1.5 & +6.6 & +11.7 \\
14B & certified & 0.00 & 0.03 & 0.64 & 0.97 & 1.00 \\
 & gain & 29.2 & 29.2 & 27.5 & 27.8 & 27.5 \\
 & $L_{\rm env}$ & $-$29.9 & $-$6.9 & +1.4 & +6.7 & +12.2 \\
32B & certified & 0.00 & 0.00 & 0.00 & 0.00 & 0.00 \\
 & gain & 12.5 & 12.5 & 11.6 & 11.1 & 11.1 \\
 & $L_{\rm env}$ & $-$39.1 & $-$18.5 & $-$10.6 & $-$6.4 & $-$1.9 \\
\bottomrule
\end{tabular}

%% file: tables/table_positive.tex
\begin{table}[!ht]
\centering\footnotesize
\setlength{\tabcolsep}{3.5pt}
\caption{Certified scaffold-search gains on HumanEval+/MBPP+ ($N=541$ tasks, $\delta=0.05$). Gain = paired task-level gain over the default scaffold (percentage points); $L_{\mathrm{dp}}$ = pre-registered discordant-pair certificate; $L_{\mathrm{Mc}}$ = exact conditional McNemar certificate (post hoc). Bold = certified $>0$. Bits = prior description length of the selected scaffold. Holdout rows select on split A and certify on split B at 0 bits.}
\label{tab:positive}
\begin{tabular}{llrrrrr}
\toprule
Model & Arm & bits & gain & $n_{10}/n_{01}$ & $L_{\mathrm{dp}}$ & $L_{\mathrm{Mc}}$ \\
\midrule
Coder-0.5B s0 & Structured (cert.-aware) & 3.6 & +1.5 & 8/0 & -0.72 & -0.28 \\
 & \quad same, LM price & 331.0 & +1.5 & 8/0 & -35.01 & -39.22 \\
 & Free text (emp.\ best) & 81.5 & -0.4 & 48/50 & -26.71 & -33.17 \\
 & Free text (cert.-aware) & 51.6 & -0.4 & 62/64 & -23.76 & -27.62 \\
 & Holdout, structured & 0.0 & +2.2 & 6/0 & -0.54 & \textbf{+0.07} \\
 & Holdout, free text & 0.0 & -1.9 & 18/23 & -8.57 & -8.69 \\
\addlinespace[2pt]
Coder-0.5B s1 & Structured (cert.-aware) & 3.6 & +2.2 & 13/1 & -0.61 & \textbf{+0.07} \\
 & \quad same, LM price & 331.0 & +2.2 & 13/1 & -35.69 & -41.62 \\
 & Free text (emp.\ best) & 749.6 & -12.8 & 32/101 & -82.26 & -85.99 \\
 & Free text (cert.-aware) & 342.1 & -31.2 & 12/181 & -77.45 & -79.11 \\
 & Holdout, structured & 0.0 & +2.2 & 6/0 & -0.54 & \textbf{+0.07} \\
 & Holdout, free text & 0.0 & -13.8 & 18/55 & -21.83 & -22.88 \\
\addlinespace[2pt]
Coder-0.5B s2 & Structured (cert.-aware) & 3.6 & +1.8 & 10/0 & -0.53 & \textbf{+0.05} \\
 & \quad same, LM price & 331.0 & +1.8 & 10/0 & -35.01 & -40.06 \\
 & Free text (emp.\ best) & 521.3 & -4.6 & 56/81 & -70.54 & -79.25 \\
 & Free text (cert.-aware) & 118.0 & -12.6 & 39/107 & -45.86 & -52.70 \\
 & Holdout, structured & 0.0 & +1.9 & 5/0 & -0.76 & -0.19 \\
 & Holdout, free text & 0.0 & -6.0 & 26/42 & -14.15 & -14.45 \\
\addlinespace[2pt]
Coder-1.5B s0 & Structured (cert.-aware) & 3.6 & +1.8 & 10/0 & -0.53 & \textbf{+0.05} \\
 & \quad same, LM price & 337.0 & +1.8 & 10/0 & -35.51 & -40.54 \\
 & Free text (emp.\ best) & 138.2 & -6.7 & 46/82 & -42.53 & -50.76 \\
 & Free text (cert.-aware) & 138.2 & -6.7 & 46/82 & -42.53 & -50.76 \\
 & Holdout, structured & 0.0 & +2.2 & 6/0 & -0.54 & \textbf{+0.07} \\
 & Holdout, free text & 0.0 & -6.3 & 27/44 & -14.66 & -14.97 \\
\addlinespace[2pt]
Coder-3B s0 & Structured (cert.-aware) & 3.6 & +3.0 & 16/0 & \textbf{+0.15} & \textbf{+0.46} \\
 & \quad same, LM price & 331.0 & +3.0 & 16/0 & -35.01 & -42.36 \\
 & Free text (emp.\ best) & 164.6 & -4.8 & 45/71 & -42.93 & -51.72 \\
 & Free text (cert.-aware) & 164.6 & -4.8 & 45/71 & -42.93 & -51.72 \\
 & Holdout, structured & 0.0 & +1.9 & 5/0 & -0.76 & -0.19 \\
 & Holdout, free text & 0.0 & -6.7 & 20/38 & -14.32 & -14.89 \\
\bottomrule
\end{tabular}
\end{table}

%% file: tables/table_v4.tex
\begin{table*}[!ht]
\caption{Pre-registered coding study v4 on fresh LiveCodeBench problems: $N=234$ search tasks per run, $\delta=0.05$, success,
gains and bounds in percentage points. Arm 2 selects, among the same $K=16$ structured configurations as v3, the one with the
largest exact conditional McNemar lower bound $L$ at $b=4$ bits (primary certificate, bold when $L>0$). ``LM price'' certifies
the same configuration and outcomes at its price as text under the Qwen2.5-7B-Instruct prior. Free text: best of 4 proposals by
Qwen2.5-32B-Instruct (bits, empirical gain) and the certification-aware free-text bound. Holdout: select on split A, certify on B
at 0 bits. Compute-matched: gain of the arm-2 configuration over the default with $k^*$ samples and execution-based majority vote
($k^*$: gain, $L$ at 4 bits). Fresh: empirical gain over the default on the 105 sealed tasks.}
\label{tab:v4}
\centering\scriptsize\setlength{\tabcolsep}{2.6pt}
\begin{tabular}{llrlrrrrrrrrr}
\toprule
Model & seed & default & arm 2 config & gain & $n_{10}/n_{01}$ & $L$ @4b & LM price (b, $L$) & best free text (b, gain) & free-text $L$ & holdout $L$ & compute-matched & fresh gain \\
\midrule
Coder-7B & 0 & 16.7 & resample/vis/3 & +9.0 & 21/0 & \textbf{+2.1} & 372, $-$78.2 & 172, $-$0.9 & $-$57.5 & +1.6 & 4: +4.7, $-$0.1 & +7.6 \\
Coder-7B & 1 & 17.9 & resample/vis/3 & +7.3 & 17/0 & \textbf{+1.2} & 372, $-$76.7 & 255, $-$2.1 & $-$50.7 & $-$0.4 & 4: +5.1, \textbf{+0.1} & +5.7 \\
Coder-7B & 2 & 15.8 & resample/self/3 & +6.0 & 14/0 & \textbf{+0.6} & 470, $-$82.0 & 143, +0.9 & $-$55.8 & $-$0.4 & 5: +1.7, $-$5.9 & +6.7 \\
Coder-14B & 0 & 23.1 & resample/self/3 & +6.4 & 15/0 & \textbf{+0.8} & 470, $-$82.4 & 230, +0.9 & $-$33.6 & +0.5 & 5: +4.7, $-$0.1 & +4.8 \\
Coder-14B & 1 & 23.9 & resample/self/3 & +6.4 & 15/0 & \textbf{+0.8} & 470, $-$82.4 & 169, +0.0 & $-$29.5 & $-$0.4 & 5: +3.4, $-$3.3 & +3.8 \\
Coder-14B & 2 & 23.1 & resample/vis/3 & +5.1 & 12/0 & \textbf{+0.3} & 372, $-$74.5 & 189, $-$0.4 & $-$50.8 & $-$0.4 & 4: +3.8, $-$1.4 & +6.7 \\
Coder-32B & 0 & 29.9 & resample/vis/3 & +4.3 & 10/0 & \textbf{+0.1} & 372, $-$73.6 & 204, $-$6.0 & $-$57.3 & $-$3.1 & 4: +5.1, \textbf{+0.3} & +6.7 \\
Coder-32B & 1 & 29.5 & resample/vis/3 & +3.4 & 8/0 & $-$0.9 & 372, $-$72.5 & 152, $-$3.8 & $-$53.7 & $-$3.1 & 4: +3.8, $-$2.1 & +5.7 \\
Coder-32B & 2 & 26.5 & repair/vis/3 & +6.8 & 16/0 & \textbf{+1.0} & 339, $-$73.5 & 186, $-$0.4 & $-$53.7 & +0.8 & 4: +6.4, \textbf{+0.4} & +4.8 \\
\bottomrule
\end{tabular}
\end{table*}